\PassOptionsToPackage{table}{xcolor}
\documentclass[letterpaper]{article}

\usepackage{aaai2027}
\usepackage[hyphens]{url}
\usepackage{graphicx}
\usepackage{natbib}
\usepackage{caption}
\usepackage{booktabs}
\usepackage{multirow}
\usepackage{amsmath,amssymb}
\newcommand{\Rk}{\mathcal{R}}
\newcommand{\RAIS}{\mathrm{RAIS}}

\usepackage{amsmath,amsfonts,bm}

\def\eqref#1{equation~\ref{#1}}

\def\1{\bm{1}}

\DeclareMathAlphabet{\mathsfit}{\encodingdefault}{\sfdefault}{m}{sl}
\SetMathAlphabet{\mathsfit}{bold}{\encodingdefault}{\sfdefault}{bx}{n}

\usepackage{amsthm}
\usepackage{enumitem}
\usepackage{xcolor}
\usepackage{placeins}
\usepackage{float}
\newtheorem{definition}{Definition}
\newtheorem{proposition}{Proposition}
\newtheorem{remark}{Remark}
\newcommand{\unsure}[1]{#1}
\newcommand{\rebuttal}[1]{#1}

\usepackage{docmute}
\NewCommandCopy{\arxivOrigLabel}{\label}
\NewCommandCopy{\arxivOrigRef}{\ref}
\NewCommandCopy{\arxivOrigPageref}{\pageref}
\def\arxivLabelPrefix{}
\makeatletter
\DeclareRobustCommand{\label}[1]{\arxivOrigLabel{\arxivLabelPrefix#1}}
\DeclareRobustCommand{\ref}[1]{\@ifundefined{r@\arxivLabelPrefix#1}{\arxivOrigRef{#1}}{\arxivOrigRef{\arxivLabelPrefix#1}}}
\DeclareRobustCommand{\pageref}[1]{\@ifundefined{r@\arxivLabelPrefix#1}{\arxivOrigPageref{#1}}{\arxivOrigPageref{\arxivLabelPrefix#1}}}
\makeatother

\title{Is One Direction Enough? Visual Embedding Rankability\\for Image Quality Assessment}
\author{
    Arpita Nema\textsuperscript{\rm 1},
    Rajesh Sureddi\textsuperscript{\rm 2},
    Weisi Lin\textsuperscript{\rm 1},
    Alan C. Bovik\textsuperscript{\rm 3}
}
\affiliations{
    \textsuperscript{\rm 1}Nanyang Technological University, Singapore
    \textsuperscript{\rm 2}The University of Texas at Austin
    \textsuperscript{\rm 3}University of Colorado Boulder\\
    arpita004@e.ntu.edu.sg, WSLin@ntu.edu.sg, rajesh.sureddi@utexas.edu, Alan.Bovik@colorado.edu
}

\begin{document}


\maketitle

\begin{abstract}
Image quality assessment (IQA) models are evaluated by how well their predicted scores correlate with human mean
opinion scores (MOS). This evaluation does not quantify the extent to which their hidden representations are ordered by quality
scores. We estimate a single linear direction in frozen IQA representations, the \emph{rank-axis}, and measure how well
the projections of images onto it are ordered by quality scores (\emph{rankability}). We further propose the Rank-Axis
Isometry Score (RAIS) for spacing along the axis, and quality-embedding alignment (QEA) measures for the native
feature geometry. Across nine IQA models, three layer depths and eight benchmarks, a rank-axis outperforms the model's
own fine-tuned head in 52 of 70 encoder-dataset pairs and retains $97.8\%$ of the performance of a nonlinear upper
bound. The native latent space is only weakly ordered by quality scores (mean Anchor-QEA: $0.35$). Our findings demonstrate that a single linear direction effectively captures perceptual quality ordering in IQA representations, even when such ordering is not explicit in their latent-space geometry.
\end{abstract}

\section{Introduction}

\begin{figure}[t]
\centering
\includegraphics[width=0.92\columnwidth]{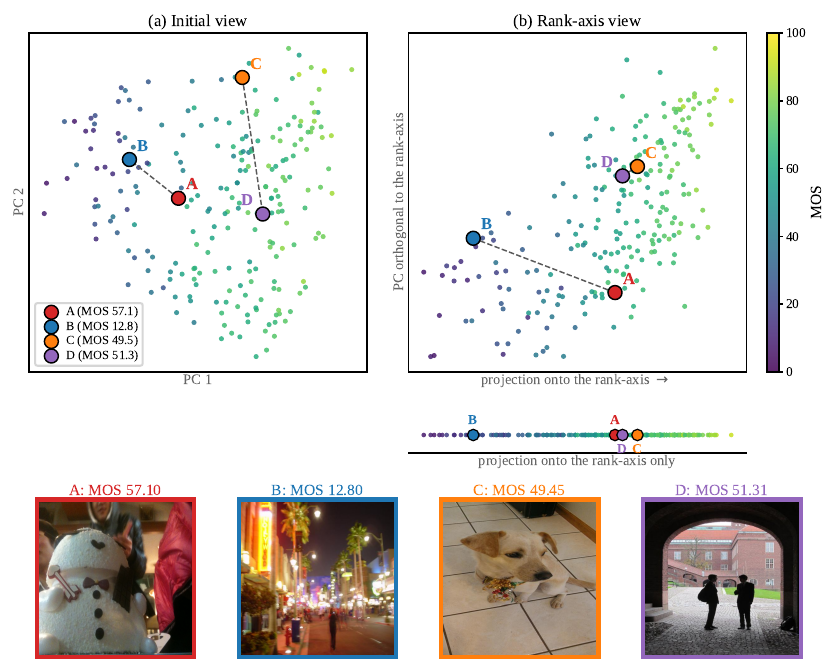}
\caption{Test images of LIVEC in the $\ell_{\text{last}}$ embedding of LIQE, coloured by MOS. (a) First two principal
components (PCs). (b) Projection onto the rank-axis against the leading PC orthogonal to it. A, B and C, D mark two
image pairs.}
\label{fig:intro}
\vspace{-5mm}
\end{figure}

IQA metrics have moved from natural-scene statistics~\citep{mittal2012brisque} to deep networks, CLIP-based models and
multimodal large language models (MLLMs)~\citep{liqe,qalign}. These models are compared almost exclusively by the
correlation between their predicted scores and MOS, which does not reveal whether their hidden representations are
ordered by quality scores. This work asks: \emph{do frozen IQA representations order images by perceptual quality
scores, either in their original embedding space or along a single linear direction?} Following
\citet{sonthalia2025rankability}, we estimate one such direction, the \emph{rank-axis}, and measure its
\emph{rankability}. We further explore whether distances along the axis reflect quality score differences, and whether the
embedding itself is ordered by quality scores. Figure~\ref{fig:intro} shows that the rank-axis pushes apart images with
different quality scores and brings together images with similar quality scores.

\begin{figure*}[t]
\centering
\includegraphics[width=0.68\textwidth]{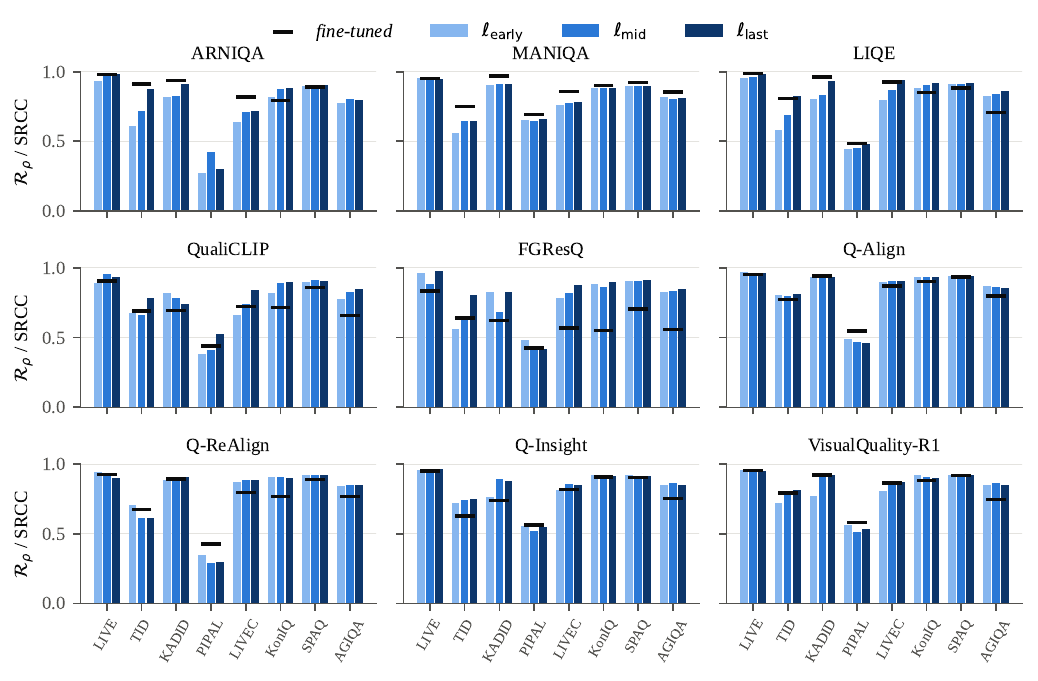}
\caption{In-dataset rankability $\Rk_\rho$ of the rank-axis at $\ell_{\text{early}}$, $\ell_{\text{mid}}$ and
$\ell_{\text{last}}$. The black tick is the SRCC of the encoder's fine-tuned head.}
\label{fig:layerwise}
\vspace{-4mm}
\end{figure*}

\section{Method}

Let $\mathbf{x}=f(I)\in\mathbb{R}^d$ be the features of image $I$ at a fixed layer of a frozen encoder $f$, and $y$
its quality score (MOS). The rank-axis $\hat{\mathbf{w}}$ is the normalised ridge-regression
direction~\citep{ridge} fit on the training split of a dataset, and the projection score is
$s=\mathbf{x}^\top\hat{\mathbf{w}}$. The \textbf{rankability} of the axis is the Spearman correlation $\rho_S$ between
projection scores and quality scores on the test split,
\begin{equation}
\Rk_\rho=\rho_S\big(\mathbf{X}^{\text{te}}\hat{\mathbf{w}},\;\mathbf{y}^{\text{te}}\big).
\end{equation}

\noindent
\textbf{Spacing (RAIS).} Rankability ignores distances along the axis. For two test images, let $\delta=|s-s'|$ be
their distance along the axis and $\Delta=|y-y'|$ their quality score gap. 
\begin{equation}
\RAIS=\rho_S\big(\delta,\;\Delta\big).
\end{equation}
If $s=g(y)$ with $g$ continuous and strictly monotone, then $\RAIS=1$ if and only if $g$ is affine. RAIS is therefore
maximal exactly when distances along the axis are proportional to quality score gaps (proof in the supplementary
material).

\noindent
\textbf{Geometry (QEA).} To quantify the ordering in feature space without any projection, let
$D_{ij}=\|\mathbf{x}_i-\mathbf{x}_j\|_2$ and $\Delta_{ij}=|y_i-y_j|$. For a set $\mathcal{A}$ of anchor images and a
set $\mathcal{N}_i$ of other images per anchor,
\begin{equation}
\text{Anchor-QEA}=\frac{1}{|\mathcal{A}|}\sum_{i\in\mathcal{A}}
\rho_S\big(\{D_{ij}\}_{j\in\mathcal{N}_i},\{\Delta_{ij}\}_{j\in\mathcal{N}_i}\big).
\end{equation}
For triplets $(i,j,k)\in\mathcal{T}$ with $\Delta_{ij}<\Delta_{ik}$, the ordering rate counts how often the image
closer in quality score is also closer in the embedding:
\begin{equation}
\mathrm{OR}=\tfrac{1}{|\mathcal{T}|}\textstyle\sum_{\mathcal{T}}
\big(\mathbf{1}[D_{ij}<D_{ik}]+\tfrac{1}{2}\mathbf{1}[D_{ij}=D_{ik}]\big).
\end{equation}

\section{Experiments}

We evaluate nine IQA models (two CNNs~\cite{yang2022maniqa,arniqa}, three CLIP-based models~\cite{liqe,agnolucci2024qualiclip,fgresq} and four MLLMs~\cite{qalign,qrealign,qinsight,visualqualityr1}) at three depths
($\ell_{\text{early}},\ell_{\text{mid}},\ell_{\text{last}}$) on eight benchmarks with synthetic, restoration,
authentic and AI-generated distortions. Two generic encoders, CLIP ViT-B/16~\citep{radford2021clip} and DINOv2
ViT-B/14~\citep{oquab2024dinov2}, and a two-layer MLP trained on the same features serve as baselines. Datasets,
encoders, splits and estimation details are given in the supplementary material.

\noindent
\textbf{Rank-axes often beat the fine-tuned head.} Mean $\Rk_\rho$ over encoders at $\ell_{\text{last}}$ ranges from
$0.841$ (AGIQA-3K) to $0.956$ (LIVE) on six datasets (Figure~\ref{fig:layerwise}). The rank-axis of at least one layer
beats the encoder's own head in \textbf{52 of the 70} encoder-dataset pairs, including 39 of the 44 pairs where head
was not trained on the target dataset. The MLLMs reach $0.822$ at $\ell_{\text{early}}$, above their fine-tuned heads ($0.807$); for Q-Insight and
VisualQuality-R1, this layer needs about $10\%$ of the FLOPs of the full scoring pass.

\noindent
\textbf{Nonlinear baseline.} The MLP exceeds the rank-axis by only $0.015$ SRCC on average ($0.841$ vs.\ $0.826$).
The rank-axis retains $97.8\%$ of the nonlinear SRCC.

\begin{table}[t]
\centering
\small
\setlength{\tabcolsep}{4pt}
\renewcommand{\arraystretch}{0.92}
\begin{tabular}{llcccc}
\toprule
 & Encoder & $\Rk_\rho$ & RAIS & A-QEA & OR \\
\midrule
\multirow{3}{*}{$\ell_{\text{early}}$} & IQA & 0.814 & 0.612 & 0.264 & 0.594 \\
 & CLIP & 0.810 & 0.594 & 0.128 & 0.544 \\
 & DINOv2 & 0.807 & 0.592 & 0.132 & 0.546 \\
\midrule
\multirow{3}{*}{$\ell_{\text{mid}}$} & IQA & 0.825 & 0.636 & 0.382 & 0.639 \\
 & CLIP & 0.766 & 0.516 & 0.062 & 0.521 \\
 & DINOv2 & 0.740 & 0.505 & 0.093 & 0.532 \\
\midrule
\multirow{3}{*}{$\ell_{\text{last}}$} & IQA & 0.841 & 0.666 & 0.453 & 0.665 \\
 & CLIP & 0.779 & 0.535 & 0.092 & 0.531 \\
 & DINOv2 & 0.626 & 0.381 & 0.050 & 0.517 \\
\bottomrule
\end{tabular}
\caption{Order, spacing and geometry (in-dataset, mean over datasets weighted by the number of test images). IQA: mean
over the nine IQA encoders. CLIP: CLIP ViT-B/16. DINOv2: DINOv2 ViT-B/14. A-QEA: Anchor-QEA. OR: ordering rate.}
\label{tab:structure}
\vspace{-5mm}
\end{table}

\noindent
\textbf{Order without geometry.} RAIS is lower than $\Rk_\rho$ (Table~\ref{tab:structure}) but almost perfectly
rank-correlated with it (Spearman $0.976$): spacing follows order. The native space, in contrast, is only weakly
ordered by quality scores. Anchor-QEA averages $0.350$ over 240 in-dataset results, and 97 of 166 results with
$\Rk_\rho\ge0.80$ have Anchor-QEA below $0.5$.

\noindent
\textbf{Generic encoders.} CLIP and DINOv2 are as rankable as the IQA encoders at $\ell_{\text{early}}$, but their
rankability decreases with depth, while that of the IQA encoders increases (Table~\ref{tab:structure}). Anchor-QEA of
the generic encoders stays at or below $0.13$ at every layer, against $0.45$ for the IQA encoders at
$\ell_{\text{last}}$. This highlights Anchor-QEA's ability to capture quality-score-ordered structure in the native feature-space geometry.

\section{Conclusion}

A single rank-axis over frozen IQA representations recovers much of the ordering by quality scores and 
outperforms the model's own fine-tuned head in 52 out of 70 configurations. Rank-axes from early layers are already competitive, suggesting efficient quality score prediction
without a full forward pass. These results suggest that IQA models should be evaluated beyond the correlation between
their predicted scores and MOS. RAIS, Anchor-QEA and the ordering rate offer a complementary representation-level evaluation view.


\bibliography{references,references_additions}

\clearpage
\onecolumn
\FloatBarrier

\setlength{\emergencystretch}{1em}
\raggedbottom
\setcounter{secnumdepth}{3}
\setcounter{section}{0}
\setcounter{table}{0}
\setcounter{figure}{0}
\setcounter{equation}{0}
\renewcommand{\thesection}{S\arabic{section}}
\renewcommand{\thetable}{S\arabic{table}}
\renewcommand{\thefigure}{S\arabic{figure}}
\renewcommand{\theequation}{S\arabic{equation}}
\makeatletter
\renewcommand\section{\@startsection{section}{1}{\z@}{-3.5ex \@plus -1ex \@minus -.2ex}{2.3ex \@plus.2ex}{\normalfont\Large\bfseries}}
\renewcommand\subsection{\@startsection{subsection}{2}{\z@}{-3.25ex\@plus -1ex \@minus -.2ex}{1.5ex \@plus .2ex}{\normalfont\large\bfseries}}
\renewcommand\subsubsection{\@startsection{subsubsection}{3}{\z@}{-3.25ex\@plus -1ex \@minus -.2ex}{1.5ex \@plus .2ex}{\normalfont\normalsize\bfseries}}
\renewcommand\paragraph{\@startsection{paragraph}{4}{\z@}{3.25ex \@plus1ex \@minus.2ex}{-1em}{\normalfont\normalsize\bfseries}}
\makeatother
\AddToHook{cmd/section/before}{\FloatBarrier}

\def\maketitle{%
  \begin{center}
    {\LARGE\bfseries Supplementary Material\par}
    \vspace{4pt}
    {\large Is One Direction Enough? Visual Embedding Rankability for Image Quality Assessment\par}
  \end{center}
  \vspace{1em}}
\renewcommand{\bibliographystyle}[1]{}
\renewcommand{\bibliography}[1]{}

\def\PassOptionsToPackage#1#2{}
\def\arxivLabelPrefix{supp:}

\maketitle

\noindent
Sections~\ref{sec:method}--\ref{sec:results}
give the full methodology (including the Global-QEA measure and the cross-dataset transfer analysis), the experimental
setup and the results. Sections~\ref{app:results}--\ref{app:related-work} contain all extended results,
proofs, experimental details, encoder descriptions and an extended review of related work. Numbers prefixed with
``S'' refer to this supplementary; Figure~1 refers to the main paper.

\providecommand{\Rk}{\mathcal{R}}
\providecommand{\RAIS}{\mathrm{RAIS}}
\providecommand{\QEA}{\mathrm{QEA}}

\section{Methodology}
\label{sec:method}

Evaluating an IQA model only through its final quality scores against human opinions does not reveal whether its hidden representations are also ordered by quality score. In this section, we study the representation space through four properties of increasing strength.
 \emph{Order}
asks whether a single linear direction sorts images by quality scores (Section~\ref{sec:method_axis}). \emph{Spacing} asks
whether distances along this direction grow with quality score differences (Section~\ref{sec:method_rais}).
\emph{Geometry} asks whether the embedding space itself, without any projection, is organised by quality scores
(Section~\ref{sec:method_qea}). \emph{Transfer} asks whether a direction found on one dataset orders the images of
another, and what property of the two directions determines this (Section~\ref{sec:method_transfer}).
Each property needs its own measure: an order along a
direction does not fix the spacing (Proposition~\ref{prop:rais}), and a direction that orders the images does not
make the embedding space itself ordered (Section~\ref{sec:method_qea}).

\subsection{Notation}
\label{sec:method_notation}

A \emph{representation} $f$ is a frozen encoder taken at a fixed layer, mapping an image $I$ to a feature vector
$\mathbf{x}=f(I)\in\mathbb{R}^d$. Each IQA dataset contains images with quality labels $y\in\mathbb{R}$ (MOS/DMOS) and is divided into disjoint training and test splits; for a dataset $a$, the stacked
features and labels are $\mathbf{X}_a^{\text{tr}}$, $\mathbf{y}_a^{\text{tr}}$ and $\mathbf{X}_a^{\text{te}}$,
$\mathbf{y}_a^{\text{te}}$. The letters $a$ and $b$ index \emph{datasets}: $a$ is the \emph{source}
dataset, whose training split is used to find a direction, and $b$ is the \emph{target} dataset, on whose test split
it is evaluated ($a=b$ in the in-dataset setting). $\rho_S$ and $\operatorname{corr}$ denote the Spearman and Pearson
correlations.

\subsection{Rank-axis and rankability}
\label{sec:method_axis}

Most applications of quality scores, such as comparing restoration methods or filtering image collections, depend on the order they induce over images. The simplest way a representation can encode this order is through a direction in its feature space: images become better as their projections along this direction increase. 

\begin{definition}[Rank-axis]
\label{def:rankaxis}
A unit vector $\mathbf{w}\in\mathbb{S}^{d-1}$ is a \emph{rank-axis} of the representation $f$ on a dataset if the
projection score $s(I)=\mathbf{w}^\top f(I)$ preserves the quality score order of its images: $y(I)>y(I')$ implies
$s(I)>s(I')$ for every pair of images $I,I'$. The representation is said to be \emph{rankable} with respect to the rank-axis $\mathbf{w}$ if $\mathbf{w}$ satisfies the above ordering condition.

\end{definition}

\noindent A rank-axis is a linear projection; it cannot introduce nonlinear interactions among features. Rankability therefore indicates that the representation's geometry already encodes the quality ordering. However, human quality scores are noisy, making exact order preservation an unrealistic criterion and limiting its direct verification on unseen images. We therefore estimate the rank-axis on the training split of a
source dataset and measure how well it orders held-out test images.

\paragraph{Estimating the rank-axis.}
Among all directions, we seek the one whose projections best predict quality. For a source dataset $a$, we take the
normalised ridge-regression direction~\citep{ridge}
\begin{equation}
(\mathbf{w}_a,\beta_a)=\arg\min_{\mathbf{w},\,\beta}\;\big\|\mathbf{y}_a^{\text{tr}}-\mathbf{X}_a^{\text{tr}}\mathbf{w}-\beta\mathbf{1}\big\|_2^2
+\alpha\|\mathbf{w}\|_2^2,
\qquad
\hat{\mathbf{w}}_a=\mathbf{w}_a/\|\mathbf{w}_a\|_2,
\label{eq:axis}
\end{equation}
where $\beta$ is an intercept and the penalty $\alpha$ stabilises the estimate when the feature dimension is large
relative to the number of training images. The projection score of an image is $s=\mathbf{x}^\top\hat{\mathbf{w}}_a$.
Every metric below is unchanged when $s$ is replaced by $\lambda s+c$ with $\lambda>0$; neither the intercept nor
the norm of $\mathbf{w}_a$ therefore affects any result. The visualizations of the rank-axis is provided in Section~\ref{app:sphere}.

\paragraph{Rankability.}
The \emph{rankability} of the source axis on a target dataset is the rank correlation between the projection scores
of the target's test images and their quality labels:
\begin{equation}
\Rk_\rho(a\!\to\!b)=\rho_S\big(\mathbf{X}_b^{\text{te}}\hat{\mathbf{w}}_a,\;\mathbf{y}_b^{\text{te}}\big).
\label{eq:rankability}
\end{equation}
For untied labels, $\Rk_\rho=1$ exactly when $\hat{\mathbf{w}}_a$ is a rank-axis of the target's test images according to Definition~\ref{def:rankaxis}. We also report the Pearson ($\Rk_r$) variant.
\emph{In-dataset} rankability is $\Rk(b,b)=\Rk(b\!\to\!b)$, and \emph{transfer} is $\Rk(a\!\to\!b)$ with $a\neq b$.

\subsection{Spacing along the axis: the Rank-Axis Isometry Score}
\label{sec:method_rais}

Rankability is invariant to any strictly increasing transformation of the projection scores. It certifies the
\emph{order} of images along the axis, but not whether distances along the axis reflect the size of quality
differences. Two axes can rank images equally well while one spaces them in proportion to their quality gaps and the
other compresses part of the quality range. To measure this spacing, we compare distances along the axis with quality
gaps. For two images $I,I'$ of the target test split, let $\delta=|s(I)-s(I')|$ be their distance along the rank-axis
and $\Delta=|y(I)-y(I')|$ their quality gap. The Rank-Axis Isometry Score is the rank correlation between the two over
pairs of images,
\begin{equation}
\RAIS(a\!\to\!b)=\rho_S\big(\delta,\;\Delta\big).
\label{eq:rais}
\end{equation}
RAIS is invariant to positive rescaling and shifts of both $s$ and $y$, and is therefore independent of the label
scale of a dataset. Because it uses absolute differences, it does not change when the axis is reversed; it is
therefore always reported together with $\Rk_\rho$, which carries the sign. Unlike $\Rk_\rho$, RAIS is not invariant
to nonlinear monotone transformations of $s$, and this is exactly what it measures:

\begin{proposition}[RAIS characterises affine rank-axes]
\label{prop:rais}
Suppose the quality labels have a continuous distribution supported on an interval $J$, and the projection is a
deterministic function of quality, $s=g(y)$, with $g$ continuous and strictly monotone on $J$ (so that
$|\Rk_\rho|=1$). Then $\RAIS=1$ if and only if $g$ is affine on $J$.
\end{proposition}

\noindent Among axes that order images perfectly, RAIS is maximal exactly for those whose spacing is proportional to
quality differences, that is, isometric up to a global scale (proof in Section~\ref{app:proofs}). RAIS decreases when
spacing along the axis is nonlinear in quality.

\subsection{Quality geometry of the embedding space}
\label{sec:method_qea}

Rankability and RAIS are computed from projections onto a fitted direction. They demonstrate that quality is \emph{linearly recoverable}, but not that the latent space itself is organised according to quality: images with substantially different quality levels may be mapped to nearby locations in the latent space while a direction still exists that separates them (Figure~1 of the main paper). To examine the latent-space geometry directly, we compare distances between feature vectors, without projection or any fitted component, against quality score differences.

Let $D_{ij}=\|\mathbf{x}_i-\mathbf{x}_j\|_2$ be the Euclidean
distance between the features of images $i$ and $j$, and $\Delta_{ij}=|y_i-y_j|$ their quality gap. We define three
measures of quality-embedding alignment (QEA) at different scales: from the viewpoint of each image, on single
comparisons, and over the whole space.

\paragraph{Anchor-QEA.}
Distances in an embedding need not share one scale across the space: some regions can be denser than others,
independently of quality. Comparing only distances that share an endpoint avoids mixing these scales. For a set
$\mathcal{A}$ of anchor images and, for each anchor $i$, a set $\mathcal{N}_i$ of other images,
\begin{equation}
\text{Anchor-QEA}=\frac{1}{|\mathcal{A}|}\sum_{i\in\mathcal{A}}
\rho_S\Big(\{D_{ij}\}_{j\in\mathcal{N}_i},\;\{\Delta_{ij}\}_{j\in\mathcal{N}_i}\Big).
\label{eq:qea}
\end{equation}
Anchor-QEA equals~1 when, from every anchor, the other images are ordered by their distances according to their quality score gaps. It corresponds to the retrieval question ``does image $j$ or image $k$ lie closer to image $i$ in quality score gap, or as reflected by their distances in the latent space?''. 

\paragraph{Ordering rate.}
Anchor-QEA summarises many comparisons in one correlation that is hard to interpret in absolute terms. The ordering
rate, inspired by the $\delta$-ordered embeddings of Rank-N-Contrast~\citep{zha2023ranknc}, counts single comparisons
instead, with a chance level of $0.5$. Let $\mathcal{T}$ be a set of triplets $(i,j,k)$ of distinct images, labelled so that $\Delta_{ij}<\Delta_{ik}$
(triplets with $\Delta_{ij}=\Delta_{ik}$ are discarded). The ordering rate is the fraction of triplets in which the
image closer in quality is also closer in the embedding, counting ties as $1/2$:
\begin{equation}
\mathrm{OR}=\frac{1}{|\mathcal{T}|}\sum_{(i,j,k)\in\mathcal{T}}
\Big(\mathbf{1}\big[D_{ij}<D_{ik}\big]+\tfrac{1}{2}\,\mathbf{1}\big[D_{ij}=D_{ik}\big]\Big).
\label{eq:or}
\end{equation}

\paragraph{Global-QEA.}
Anchor-QEA and the ordering rate only compare distances that share an endpoint. Global-QEA, inspired by
representational similarity analysis~\citep{kriegeskorte2008rsa}, pools pairs across all images and tests whether the
same quality gap corresponds to similar distances everywhere in the space. For a set $\mathcal{P}$ of pairs of
distinct images,
\begin{equation}
\text{Global-QEA}=\rho_S\Big(\{D_{ij}\}_{(i,j)\in\mathcal{P}},\;\{\Delta_{ij}\}_{(i,j)\in\mathcal{P}}\Big).
\label{eq:gqea}
\end{equation}
Because it ranks all distances jointly, Global-QEA is also sensitive to differences in scale and density across
regions of the space.

\begin{remark}[Relation to ordered embeddings]
\label{rem:rnc}
If an embedding is $\delta$-ordered as defined by~\citet{zha2023ranknc} and no anchor has tied quality gaps, then every
within-anchor correlation in Eq.~(\ref{eq:qea}) equals~1 and $\text{Anchor-QEA}=1$. The converse fails: local
ordering implies neither global alignment nor isometry. For example, labels $y=(0,1,5,7)$ embedded at $(0,10,21,23)$
are ordered from every anchor ($\text{Anchor-QEA}=1$, $\Rk_\rho=1$), yet $\text{Global-QEA}=\RAIS\approx0.886$.
\end{remark}

\noindent Section~\ref{app:sphere} visualises how the test embeddings are arranged around the rank-axis for every
encoder and dataset.

\subsection{Cross-dataset transfer and axis agreement}
\label{sec:method_transfer}

IQA datasets vary in content, distortion types, and rating protocols. If a representation encodes a single quality direction, rank-axes estimated across different datasets should align and transfer across datasets. Otherwise, if each dataset induces its own quality direction, such alignment and transfer should not hold. Transfer $\Rk(a\!\to\!b)$ in Eq.~(\ref{eq:rankability}) quantifies this outcome. To better understand this, we compare the source axis $\hat{\mathbf{w}}_a$ with the target's own axis
$\hat{\mathbf{w}}_b$. The raw angle between the two rank-axes is
\begin{equation}
\theta_{ab}=\arccos\big(\hat{\mathbf{w}}_a^\top\hat{\mathbf{w}}_b\big)\in[0^\circ,180^\circ].
\label{eq:angle}
\end{equation}
It captures whether the two datasets define the same quality direction in feature space: $\theta_{ab}=0^\circ$ for
identical axes, $90^\circ$ for axes with no common component, and more than $90^\circ$ for axes that point in
opposing directions. It is computed from the two weight vectors alone and treats all $d$ feature directions equally.

\paragraph{Covariance-weighted agreement.}
Most directions of a high-dimensional feature space carry little variation across real images. A component of a
rank-axis along such a direction changes the raw angle but hardly changes any projection score. Two axes can
therefore be nearly orthogonal and still order the same images almost identically. We measure the angle in the
geometry of the data instead. Let $\Sigma_b$ be the feature covariance of the target's test images, and define the
inner product $\langle\mathbf{u},\mathbf{v}\rangle_{\Sigma_b}=\mathbf{u}^\top\Sigma_b\mathbf{v}$, which weights each
feature direction by the variance of the images along it. The covariance-weighted agreement is the cosine of the angle
between the two axes under this inner product, which equals the correlation of their projection scores on the target
images:
\begin{equation}
c_\Sigma(a,b)=\frac{\hat{\mathbf{w}}_a^\top\Sigma_b\hat{\mathbf{w}}_b}
{\sqrt{\hat{\mathbf{w}}_a^\top\Sigma_b\hat{\mathbf{w}}_a\;\hat{\mathbf{w}}_b^\top\Sigma_b\hat{\mathbf{w}}_b}}
=\operatorname{corr}\!\big(\mathbf{X}_b^{\text{te}}\hat{\mathbf{w}}_a,\;\mathbf{X}_b^{\text{te}}\hat{\mathbf{w}}_b\big).
\label{eq:csigma_def}
\end{equation}
$c_\Sigma=1$ when the two axes order the target images identically, $0$ when their scores are uncorrelated, and
negative when they order them in opposite ways. Unlike $\theta_{ab}$, it ignores directions in which the target images
do not vary. 

\paragraph{Relating agreement to transfer.}
Since $c_\Sigma$ and transfer are correlations of projections on the same test images, their relation is partly expected by construction. We isolate the remaining empirical effect using the Pearson variant $\Rk_r$. Let $\hat{\mathbf{y}}_b=\mathbf{X}_b^{\text{te}}\mathbf{w}^\star_b$ be the least-squares predictor of $\mathbf{y}_b^{\text{te}}$. Since its residual is uncorrelated with every linear projection of $\mathbf{X}_b^{\text{te}}$,
\begin{equation}
\operatorname{corr}\!\big(\mathbf{X}_b^{\text{te}}\hat{\mathbf{w}}_a,\mathbf{y}_b^{\text{te}}\big)
=\operatorname{corr}\!\big(\mathbf{X}_b^{\text{te}}\hat{\mathbf{w}}_a,\hat{\mathbf{y}}_b\big)\cdot
\operatorname{corr}\!\big(\hat{\mathbf{y}}_b,\mathbf{y}_b^{\text{te}}\big).
\label{eq:identity}
\end{equation}
Replacing $\mathbf{w}^\star_b$ with the target's training-set rank-axis $\hat{\mathbf{w}}_b$ yields
\begin{equation}
\Rk_r(a\!\to\!b)\;\approx\;c_\Sigma(a,b)\,\Rk_r(b,b).
\label{eq:product}
\end{equation}
Thus, transfer is largely explained by axis agreement and target rankability; the residual captures information contributed by the foreign axis beyond the target's own axis. In particular, a positive residual indicates that the foreign axis captures quality information missed by $\hat{\mathbf{w}}_b$. We also report cases where foreign axes \emph{beat the target's own axis},
$\Rk_r(a\!\to\!b)>\Rk_r(b,b)$. Both factors of Eq.~(\ref{eq:product}) require the target's rank-axis. We therefore
use Eq.~(\ref{eq:product}) to interpret transfer, that is, to separate low agreement between the axes from a weak
target axis, and not to predict transfer to an unlabelled dataset.

\providecommand{\Rk}{\mathcal{R}}

\section{Experimental Setup}
\label{sec:setup}

\paragraph{Datasets.}
We use eight IQA benchmarks in four categories: synthetic distortions (LIVE~\citep{sheikh2006live},
TID2013~\citep{ponomarenko2013tid2013}, KADID-10k~\citep{lin2019kadid10k}), restoration and GAN outputs
(PIPAL~\citep{pipal}), authentic distortions (LIVEC~\citep{livec}, KonIQ-10k~\citep{hosu2020koniq10k},
SPAQ~\citep{fang2020spaq}) and AI-generated images (AGIQA-3K~\citep{li2023agiqa3k}). Each dataset has one fixed train/test split shared by all encoders. Repeated train/test splits also give consistent results (Section~\ref{app:splits}). Rank-axes are fit on the train split,
and all results are computed on the test split (Section~\ref{app:setup}), with results based on the no-reference image quality assessment (NR-IQA) setup.

\paragraph{Encoders and layers.}
We study nine publicly released IQA models spanning CNNs (ARNIQA~\citep{arniqa}, MANIQA~\citep{yang2022maniqa}),
CLIP-based models (LIQE~\citep{liqe}, QualiCLIP~\citep{agnolucci2024qualiclip}, FGResQ~\citep{fgresq}) and MLLMs
(Q-Align~\citep{qalign}, Q-ReAlign~\citep{qrealign}, Q-Insight~\citep{qinsight}, VisualQuality-R1~\citep{visualqualityr1}).
We extract $\ell_{\text{early}},\ell_{\text{mid}},\ell_{\text{last}}$ at roughly one-third, two-thirds and final
depth, plus the vision-tower output $\ell_{\text{vis}}$ for three MLLMs. Features are mean-pooled except for MLLM
language features, where we use the last prompt-token state. In-distribution datasets are marked $^\ast$ in
Tables~\ref{tab:rankability}--\ref{tab:rankability_mllm}; fine-tuned-head SRCC is reported as a reference. Further
details appear in Sections~\ref{app:setup}--\ref{app:encoders}.

\paragraph{Rank-axis and metrics.}
Each rank-axis is estimated with Eq.~(\ref{eq:axis}) on the train split of one dataset, with the penalty $\alpha$
chosen from 12 log-spaced values in $[10^{-1},10^{4}]$ by efficient leave-one-out cross-validation. The metrics use all test images, with
sampling limits on the three largest test sets (Section~\ref{app:setup}). Cross-dataset analyses exclude MANIQA, which has one checkpoint per dataset. This leaves 27 representations and
$1{,}512$ ordered transfer pairs (Section~\ref{app:setup}).

\providecommand{\Rk}{\mathcal{R}}

\section{Results Analysis}
\label{sec:results}

\subsection{Visual embeddings exhibit ordering along the rank axis}
\label{sec:res_rankability}

\begin{figure}[!htbp]
\centering
\includegraphics[width=\linewidth]{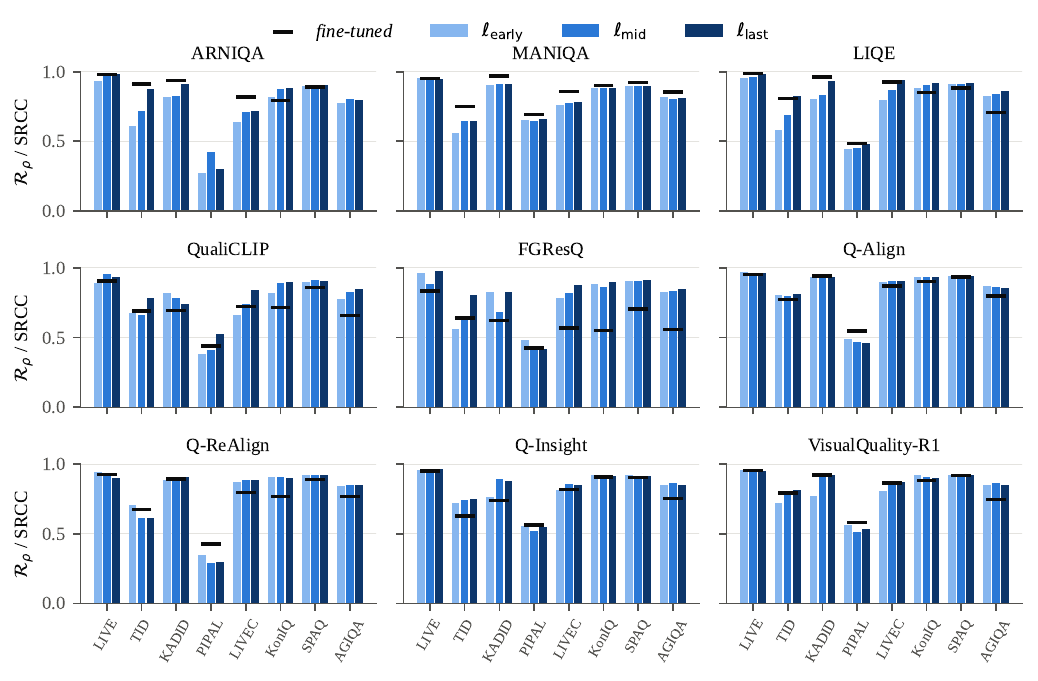}
\caption{\textbf{Rankability by depth.} Bars show in-dataset $\Rk_\rho$ of the rank-axis at $\ell_{\text{early}}$, $\ell_{\text{mid}}$ and
$\ell_{\text{last}}$. The black tick is the SRCC of the encoder's fine-tuned scoring head. For Q-Insight and
VisualQuality-R1, $\ell_{\text{early}}$ is vision block 15 and $\ell_{\text{mid}}$ is LLM layer 21.}
\label{fig:layerwise}
\end{figure}

Figure~\ref{fig:layerwise} reports in-dataset rankability at each depth; per-dataset values are given in
Tables~\ref{tab:rankability} and~\ref{tab:rankability_mllm} (Section~\ref{app:rankability}). On most datasets, a single
linear direction in a frozen representation already orders test images about as well as a trained IQA model.
Averaged over the nine encoders, $\Rk_\rho$ at $\ell_{\text{last}}$ ranges from $0.841$ (AGIQA-3K) to $0.956$ (LIVE)
on six datasets and drops to $0.769$ on TID2013 and $0.470$ on PIPAL. Performance is comparatively lower on PIPAL, suggesting that it is a more challenging benchmark; its best value ($0.660$) comes from MANIQA, whose checkpoint was specifically trained on PIPAL.

\textbf{The rank-axis often beats the model's own head.} For 52 of the 70 encoder-dataset pairs, the rank-axis beats
the fine-tuned head at least at one layer, and it wins by about twice the margin by which it loses (mean margin $+0.083$
in its wins, $-0.039$ in its losses). Against heads not trained on the target dataset, it is better in 39 of 44 pairs;
against heads trained on the target dataset, it is better in 13 of 26 pairs (Section~\ref{app:head},
Table~\ref{tab:head_margin}).

\rebuttal{\textbf{Nonlinear baseline.} A two-layer MLP trained on the same features, as in \citet{sonthalia2025rankability},
gives an upper bound that exceeds the rank-axis by $0.015$ SRCC on average, and the rank-axis retains $97.8\%$ of
the nonlinear baseline SRCC (Section~\ref{app:nonlinear}).}

\rebuttal{\textbf{Generic encoders.} To test whether rankability is specific to IQA training, the same analysis is applied to
two encoders not trained or fine-tuned for image quality: CLIP ViT-B/16~\citep{radford2021clip} and
DINOv2 ViT-B/14~\citep{oquab2024dinov2} (Table~\ref{tab:generic}). At $\ell_{\text{early}}$ both generic encoders
are as rankable as the IQA encoders ($\Rk_\rho = 0.807$ and $0.810$, against a mean of $0.814$). The two
groups separate with depth: the rankability of the IQA encoders increases to $0.841$ at $\ell_{\text{last}}$, while it
decreases to $0.779$ for CLIP and to $0.626$ for DINOv2. A quality direction is therefore not specific to IQA
encoders; what distinguishes them is that the direction persists in the deepest layers. The larger difference lies in
the geometry of the native space: Anchor-QEA stays at or below $0.13$ for the generic encoders at every layer, against
$0.45$ for the IQA encoders at $\ell_{\text{last}}$ (Section~\ref{app:generic})}.

\textbf{Depth.} For the CNN and CLIP encoders, rankability mostly increases with depth; LIQE's $\ell_{\text{last}}$ is
the best of its layers on all 8 datasets (mean $0.774$ at $\ell_{\text{early}}$, $0.857$ at $\ell_{\text{last}}$). For
the MLLMs, the language model is nearly flat with depth, and the vision tower that feeds it is less rankable than the
language-model layers (Section~\ref{app:rankability}). Averaged over the four MLLMs, $\ell_{\text{early}}$ comes
within $0.01$ of $\ell_{\text{last}}$ ($0.822$ vs.\ $0.830$) and exceeds the fine-tuned heads ($0.807$); for Q-Insight
and VisualQuality-R1 this layer lies inside the vision tower.
The score of a rank-axis is one inner product with the features of a single layer; an early layer can serve as a
fast quality predictor. For Q-Insight and VisualQuality-R1, $\ell_{\text{early}}$ lies in the vision tower and needs
about $10\%$ of the FLOPs of the full scoring pass ($7$--$9\times$ faster), with $\Rk_\rho$ above or within $0.03$ of
the fine-tuned head ($0.824$ vs.\ $0.799$; $0.826$ vs.\ $0.854$); for FGResQ, it needs $21\%$ of the FLOPs and exceeds
the head ($0.804$ vs.\ $0.605$) (Section~\ref{app:cost}).

\subsection{Order without geometry: spacing and local structure}
\label{sec:res_structure}

\begin{table}[!htbp]
\centering
\caption{\textbf{Rankability, spacing and embedding geometry at $\ell_{\text{last}}$} (in-dataset, averaged over the eight
datasets). $\mathcal{R}_\rho/\mathcal{R}_r$: Spearman/Pearson rankability. RAIS: Rank-Axis Isometry Score. A-QEA:
Anchor-QEA. The last three columns are means over the 56 ordered cross-dataset
pairs of the raw angle $\theta$ between rank-axes, the covariance-weighted agreement $c_\Sigma$ and the transfer
$\mathcal{R}_r$. MANIQA has no shared feature space (one checkpoint per dataset); these columns are therefore n/a.}
\label{tab:structure}
\scriptsize
\setlength{\tabcolsep}{3.5pt}
\begin{tabular}{lcccc|ccc}
\toprule
 & \multicolumn{4}{c|}{In-dataset metrics} & \multicolumn{3}{c}{Cross-dataset axis agreement} \\
Encoder & $\mathcal{R}_\rho$ & $\mathcal{R}_r$ & RAIS & A-QEA & $\bar\theta$ ($^\circ$) & $\bar c_\Sigma$ & $\bar{\mathcal{R}}_r^{\,\times}$ \\
\midrule
ARNIQA & 0.796 & 0.812 & 0.641 & 0.255 & 86.7 & 0.555 & 0.510 \\
MANIQA & 0.816 & 0.836 & 0.626 & 0.536 & n/a & n/a & n/a \\
LIQE & 0.857 & 0.867 & 0.702 & 0.418 & 80.3 & 0.805 & 0.748 \\
QualiCLIP & 0.811 & 0.814 & 0.595 & 0.182 & 83.9 & 0.693 & 0.643 \\
FGResQ & 0.820 & 0.834 & 0.641 & 0.416 & 84.0 & 0.705 & 0.667 \\
Q-Align & 0.852 & 0.864 & 0.700 & 0.621 & 89.1 & 0.747 & 0.715 \\
Q-ReAlign & 0.785 & 0.803 & 0.607 & 0.514 & 86.3 & 0.753 & 0.720 \\
Q-Insight & 0.835 & 0.854 & 0.662 & 0.416 & 87.3 & 0.811 & 0.749 \\
VisualQuality-R1 & 0.847 & 0.865 & 0.686 & 0.624 & 88.5 & 0.782 & 0.740 \\
\bottomrule
\end{tabular}
\end{table}

Rankability measures order along one direction. Table~\ref{tab:structure} asks whether the geometry around that
direction is also organised by quality. Per-dataset values, together with the ordering rate and Global-QEA, are given
in Section~\ref{app:structure}.

\textbf{Distances along the rank-axis largely follow order.} Across all representations and datasets, RAIS is strongly
rank-correlated with $\Rk_\rho$ (Spearman $0.976$): where images are well ordered along the rank-axis, image pairs with
larger quality score differences also tend to lie farther apart along it. However, RAIS ($0.60$--$0.70$ at
$\ell_{\text{last}}$) is lower than $\Rk_\rho$ in every in-dataset result, and equal rankability does not imply equal
RAIS: on TID2013 at $\ell_{\text{last}}$, Q-Align and VisualQuality-R1 have the same $\Rk_\rho$ ($0.816$) but different
RAIS ($0.561$ and $0.615$; Section~\ref{app:structure}). RAIS therefore adds information that rankability alone does not provide.

\textbf{The full space is only weakly quality-ordered.} Over all 240 in-dataset results, Anchor-QEA averages $0.350$,
and 97 of the 166 results with $\Rk_\rho\ge0.80$ have Anchor-QEA below $0.5$. Quality therefore occupies a direction, not the dominant geometry. The clearest case is
$\ell_{\text{early}}$ of Q-Insight and VisualQuality-R1, with $\Rk_\rho=0.81$ but Anchor-QEA $0.17$. Local structure also varies more across encoders than rankability does: at $\ell_{\text{last}}$,
Anchor-QEA ranges from $0.182$ (QualiCLIP) and $0.255$ (ARNIQA) to $0.621$ (Q-Align) and $0.624$ (VisualQuality-R1),
although the rankability of QualiCLIP and ARNIQA is similar ($0.811$ and $0.796$; Section~\ref{app:structure}).

\subsection{Cross-dataset transfer of the rank-axis}
\label{sec:res_transfer}

\begin{table}[!htbp]
\centering
\caption{\textbf{Cross-dataset transfer of the rank-axis.} Entry $(a,b)$ is $\mathcal{R}_\rho$ of the axis fit on
train dataset $a$ (row) and evaluated on the test split of $b$ (column), at $\ell_{\text{last}}$, averaged over the
eight encoders with a shared feature space (all except MANIQA). The diagonal (grey) is in-dataset. Bold marks the best
source axis for each target. \emph{Retention} is the mean off-diagonal value divided by the in-dataset value. Full per-encoder results are given in Section~\ref{app:transfer}.}
\label{tab:transfer_matrix}
\scriptsize
\setlength{\tabcolsep}{4pt}
\begin{tabular}{l*{8}{c}|c}
\toprule
Train $\downarrow$ / Test $\rightarrow$ & LIVE & TID & KADID & PIPAL & LIVEC & KonIQ & SPAQ & AGIQA & Mean \\
\midrule
LIVE & \cellcolor{gray!20}0.958 & \textbf{0.776} & \textbf{0.820} & 0.426 & 0.694 & 0.692 & 0.833 & 0.657 & 0.700 \\
TID & \textbf{0.904} & \cellcolor{gray!20}0.785 & 0.749 & 0.338 & 0.573 & 0.566 & 0.730 & 0.603 & 0.638 \\
KADID & 0.894 & 0.764 & \cellcolor{gray!20}0.882 & 0.431 & 0.684 & 0.680 & 0.809 & 0.657 & 0.703 \\
PIPAL & 0.645 & 0.504 & 0.420 & \cellcolor{gray!20}0.447 & 0.446 & 0.316 & 0.624 & 0.451 & 0.486 \\
LIVEC & 0.854 & 0.658 & 0.768 & 0.495 & \cellcolor{gray!20}0.862 & 0.803 & 0.885 & \textbf{0.705} & 0.738 \\
KonIQ & 0.799 & 0.606 & 0.742 & \textbf{0.516} & 0.795 & \cellcolor{gray!20}0.907 & \textbf{0.886} & 0.693 & 0.720 \\
SPAQ & 0.811 & 0.618 & 0.738 & 0.475 & \textbf{0.820} & \textbf{0.835} & \cellcolor{gray!20}0.918 & 0.692 & 0.712 \\
AGIQA & 0.865 & 0.564 & 0.639 & 0.396 & 0.628 & 0.617 & 0.758 & \cellcolor{gray!20}0.845 & 0.638 \\
\midrule
Mean (off-diag.) & 0.825 & 0.641 & 0.696 & 0.440 & 0.663 & 0.644 & 0.789 & 0.637 & 0.667 \\
Retention (\%) & 86.11 & 81.73 & 78.96 & 98.46 & 76.92 & 71.01 & 85.98 & 75.35 & n/a \\
\bottomrule
\end{tabular}
\end{table}

Table~\ref{tab:transfer_matrix} evaluates every rank-axis on every other dataset (heatmap in
Figure~\ref{fig:transfer_heatmap} and per-encoder results in Table~\ref{tab:transfer_encoder}, Section~\ref{app:transfer}).
On average an axis keeps $80\%$ of its in-dataset rankability on a new dataset (mean off-diagonal $0.667$ vs.\
diagonal $0.825$).

\textbf{Rank-axis transfer follows the IQA dataset category.} An axis keeps most of its rankability on a dataset of
the same category (Table~\ref{tab:datasets}): $91\%$ within the synthetic and $93\%$ within the authentic datasets,
against $57$-$80\%$ across categories, except when PIPAL is the target (Section~\ref{app:transfer_category}).
The three authentic datasets transfer well among themselves
($\Rk_\rho=0.80$-$0.89$). The synthetic datasets transfer well into LIVE (up to $0.904$) but less well into TID2013
(at most $0.776$). AGIQA-3K transfers well into LIVE ($0.865$) but poorly into TID2013 ($0.564$).

\textbf{Rank-axis transfer is asymmetric.} TID2013$\to$LIVE reaches $0.904$, but LIVE$\to$TID2013 only $0.776$. LIVE yields the highest mean target performance ($0.825$), whereas PIPAL has the lowest mean target performance ($0.440$) and the lowest source-side row mean ($0.486$). Even on
PIPAL, the KonIQ-10k axis ($0.516$) beats PIPAL's own axis ($0.447$), which is therefore poorly estimated despite 23k
training images.

\textbf{Two MLLMs transfer best in relative terms.} Q-ReAlign keeps $90\%$ of its in-dataset rankability and Q-Insight
$86\%$, whereas ARNIQA keeps only $61\%$ (Table~\ref{tab:transfer_encoder}, Section~\ref{app:transfer}).

\subsection{\rebuttal{When is rank-axis transfer most effective?} }
\label{sec:res_agreement}

\begin{figure}[!htbp]
\centering
\includegraphics[width=\linewidth]{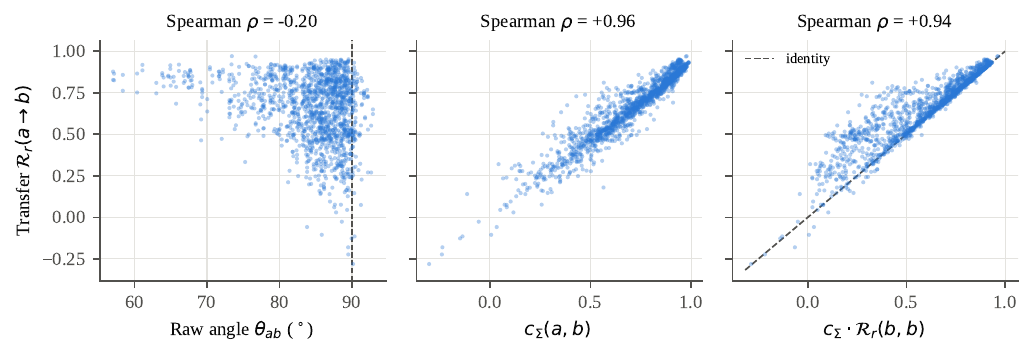}
\caption{\textbf{Raw angle vs.\ covariance-weighted agreement.} Each point is one of 1{,}512 (representation, train
$a$, test $b$) pairs. \emph{Left:} the raw angle between rank-axes barely relates to transfer, and pairs beyond
$90^\circ$ (dashed) still transfer positively. \emph{Middle:} $c_\Sigma$ (Eq.~(\ref{eq:csigma_def})) explains transfer
almost fully. \emph{Right:} the product model $c_\Sigma\,\Rk_r(b,b)$ lies on the identity line when the target's
own axis is strong. Points above the line are pairs where a foreign axis beats the target's own axis (mostly PIPAL and
TID2013).}
\label{fig:agreement}
\end{figure}

Rank-axes fit on different datasets appear nearly orthogonal: across 1{,}512 pairs, the median angle is $86.0^\circ$
(IQR $82.4^\circ$--$88.4^\circ$), including 98 \emph{obtuse} pairs. Yet these axes transfer well. We explain this
through the covariance-weighted agreement $c_\Sigma$ (Figure~\ref{fig:agreement}; Table~\ref{tab:agreement}).

\textbf{Raw angle explains little; $c_\Sigma$ explains nearly all.} Across representations, the raw angle has
Spearman $-0.20$ with transfer, versus $+0.96$ for $c_\Sigma$; within representations, the medians are $-0.56$ and
$+0.93$, respectively, with $c_\Sigma$ the stronger correlate for all 27 representations. The axes therefore differ mainly in
directions along which the target images barely vary, and they order these images almost identically.

\textbf{Obtuse is not opposite.} 96 of 98 obtuse pairs transfer positively, while the only two negative cases also
have negative $c_\Sigma$.

\textbf{The product model separates two causes of weak transfer.} Eq.~(\ref{eq:product}) achieves $R^2=0.848$
and MAE $=0.067$ (median $R^2=0.86$ across representations). Weak transfer therefore arises either from low agreement
$c_\Sigma$ or from a weak target axis. The mean residual is large only on PIPAL ($0.21$) and TID2013 ($0.15$), against at
most $0.07$ elsewhere, and 126 of 136 cases where a foreign axis beats the target's axis involve these datasets. On
these targets, the limitation lies in the target's own axis, not in the source axis.

\textbf{Agreement tracks local geometry.} Across 27 representations, mean $c_\Sigma$ follows mean transfer
(Pearson $0.988$) and correlates with Anchor-QEA (Spearman $0.76$). Raw angle is less informative: for example,
Q-Align at $\ell_{\text{last}}$ has $\bar\theta=89.1^\circ$ yet transfers at $0.715$. Further observations and evaluation caveats are given in Sections~\ref{app:observations} and~\ref{app:caveats}.

\section{Extended results}
\label{app:results}

This section gives the detailed results behind Section~\ref{sec:results}: a summary of all observations
(Section~\ref{app:observations}), per-dataset in-dataset rankability (Section~\ref{app:rankability}), the comparison
with fine-tuned heads (Section~\ref{app:head}), the full cross-dataset transfer results and their relation to axis
agreement (Section~\ref{app:transfer}), per-dataset spacing and embedding geometry (Section~\ref{app:structure}),
visualisations of the test embeddings around the rank-axis (Section~\ref{app:sphere}) and a comparison with
full-reference feature distances (Section~\ref{app:fr_distance}).

\providecommand{\Rk}{\mathcal{R}}

\FloatBarrier
\subsection{Summary of observations}
\label{app:observations}

The following list summarises the observations of Section~\ref{sec:results} and the appendices.

\begin{enumerate}[leftmargin=*,itemsep=2pt]
\item \textbf{Visual embeddings exhibit ordering along the rank axis, but the native latent space is only weakly ordered by quality scores.}
      Averaged over nine encoders, the rank-axis at $\ell_{\text{last}}$ reaches $\Rk_\rho\ge0.84$ on six of the
      eight datasets. TID2013 ($0.77$) and PIPAL ($0.47$) are the exceptions. The native latent space itself is only weakly ordered by quality scores (mean Anchor-QEA $0.35$,
      ordering rate $0.63$), and 97 of the 166 results with $\Rk_\rho\ge0.80$ have
      Anchor-QEA below $0.5$.
\item \textbf{A single linear direction captures nearly all of the nonlinear upper bound performance.} A two-layer MLP trained on the
      same extracted features from hidden layers of IQA models exceeds the rank-axis by only $0.015$ SRCC on average. The rank-axis retains $97.8\%$ of
      non-linear upper bound performance. The performance gap is largest on TID2013 ($+0.069$) and PIPAL ($+0.051$), and it shrinks with layer-depth.
      On the authentic and AI-generated datasets the rank-axis matches or exceeds the MLP (Section~\ref{app:nonlinear}).

\item \textbf{Depth helps CNN/CLIP encoders but not MLLMs.} LIQE is best at $\ell_{\text{last}}$ on every dataset.
      MLLMs performance do not vary considerably with depth, and their vision towers are less rankable than the LLM layers.
\item \textbf{IQA training preserves the quality direction with depth and partly organises the latent space.} Generic
      encoders not trained for quality assessment are as rankable as IQA encoders at $\ell_{\text{early}}$ (CLIP $0.810$, DINOv2 $0.807$
      vs. IQA encoders (mean)\ $0.814$), but they lose rankability in deeper layers.
      Their native latent space is not ordered by quality scores (Anchor-QEA $\le0.13$ at every layer), whereas the
      Anchor-QEA of the IQA encoders rises from $0.26$ at $\ell_{\text{early}}$ to $0.45$ at $\ell_{\text{last}}$
      (Section~\ref{app:generic}).
\item \textbf{Axes transfer well, and transfer follows the IQA dataset category.} An axis retains, on average, $80\%$ of its rankability when transferred to a new dataset. Authentic datasets exhibit relatively strong within-group transfer. However, transfer performance varies across datasets: LIVE achieves the highest mean performance as a target ($0.825$), whereas PIPAL has the lowest mean performance as a target ($0.440$) (Section~\ref{app:transfer}).
\item \textbf{Two MLLMs have the best generalization performance.} Under cross-dataset transfer, Q-ReAlign ($90\%$) and
      Q-Insight ($86\%$) retain the largest share of their in-dataset rankability, whereas ARNIQA ($61\%$) retains the least.
\item \textbf{Distances along the rank-axis reflect quality score differences.} Image pairs with larger quality score
      differences also lie farther apart along the rank-axis: RAIS is almost perfectly rank-correlated with $\Rk_\rho$
      (Spearman $0.98$), although the native latent space fails to capture this ordering (mean Anchor-QEA: $0.35$).
\item \textbf{The rank-axis outperforms feature-distance FR metrics.} Applied to the reference-distorted feature
      displacement, the rank-axis exceeds LPIPS, DISTS and DeepDC on LIVE, TID2013 and KADID-10k
      (SRCC $0.960$, $0.841$, $0.897$ vs.\ at most $0.955$, $0.731$, $0.834$) (Section~\ref{app:fr_distance}).

\item \textbf{Covariance-weighted agreement explains transfer.} $c_\Sigma$ has Spearman $+0.96$ with transfer, and
      $\Rk_r(a\!\to\!b)\approx c_\Sigma\,\Rk_r(b,b)$ holds with $R^2=0.85$. 
\item \textbf{Local structure tracks agreement.} Representations whose native latent space is more ordered by quality
      scores (higher Anchor-QEA) have rank-axes that agree more across datasets (Spearman $0.76$ with $c_\Sigma$), and
      these representations also transfer better. (Section~\ref{app:transfer}, Figure~\ref{fig:qea_agreement}).
\end{enumerate}
\FloatBarrier
\providecommand{\Rk}{\mathcal{R}}

\FloatBarrier
\subsection{Per-dataset in-dataset rankability}
\label{app:rankability}

Tables~\ref{tab:rankability} and~\ref{tab:rankability_mllm} give the in-dataset rankability of every extracted layer
on each dataset, together with the SRCC of the encoder's fine-tuned head, as summarised in Figure~\ref{fig:layerwise}
(Section~\ref{sec:res_rankability}).

\paragraph{Per-dataset averages.} Averaged over the nine encoders, $\Rk_\rho$ at $\ell_{\text{last}}$ is $0.956$ on
LIVE, $0.916$ on SPAQ, $0.904$ on KonIQ-10k, $0.885$ on KADID-10k, $0.852$ on LIVEC, $0.841$ on AGIQA-3K, $0.769$ on
TID2013 and $0.470$ on PIPAL.

\begin{table}[H]
\centering
\caption{\textbf{In-dataset rankability (a): classic deep neural networks and CLIP-based encoders.} $\mathcal{R}_\rho$: in-dataset
rankability (Spearman). \emph{fine-tuned} is the SRCC of the encoder's own fine-tuned scoring head:
the per-dataset checkpoint for ARNIQA and MANIQA (n/a where none exists), otherwise the single released checkpoint. Bold
marks the best value in each column within an encoder. $^{\ast}$ marks a dataset in the encoder's training data.
MANIQA uses a separate checkpoint, and hence feature space, per dataset; as every dataset is in its training
data, its values are unmarked.}
\label{tab:rankability}
\scriptsize
\setlength{\tabcolsep}{4pt}
\begin{tabular}{lcccccccc}
\toprule
 & LIVE & TID2013 & KADID-10k & PIPAL & LIVEC & KonIQ-10k & SPAQ & AGIQA-3K \\
\midrule
\rowcolor{gray!15}\multicolumn{9}{c}{\textbf{ARNIQA}} \\
$\mathcal{R}_\rho(\ell_{\text{early}})$ & 0.930 & 0.606 & 0.820 & 0.272 & 0.639 & 0.819 & 0.895 & 0.777 \\
$\mathcal{R}_\rho(\ell_{\text{mid}})$ & 0.977 & 0.716 & 0.827 & \textbf{0.421} & 0.708 & 0.878 & \textbf{0.906} & \textbf{0.807} \\
$\mathcal{R}_\rho(\ell_{\text{last}})$ & \textbf{0.981} & 0.874 & 0.909 & 0.302 & 0.718 & \textbf{0.882} & 0.906 & 0.797 \\
\emph{fine-tuned} & 0.980 & \textbf{0.913} & \textbf{0.937} & n/a & \textbf{0.817} & 0.795 & 0.891 & n/a \\
\rowcolor{gray!15}\multicolumn{9}{c}{\textbf{MANIQA}} \\
$\mathcal{R}_\rho(\ell_{\text{early}})$ & \textbf{0.951} & 0.560 & 0.903 & 0.652 & 0.762 & 0.884 & 0.898 & 0.815 \\
$\mathcal{R}_\rho(\ell_{\text{mid}})$ & 0.949 & 0.644 & 0.910 & 0.647 & 0.773 & 0.881 & 0.898 & 0.806 \\
$\mathcal{R}_\rho(\ell_{\text{last}})$ & 0.946 & 0.647 & 0.912 & 0.660 & 0.779 & 0.881 & 0.897 & 0.808 \\
\emph{fine-tuned} & 0.950 & \textbf{0.751} & \textbf{0.968} & \textbf{0.695} & \textbf{0.860} & \textbf{0.901} & \textbf{0.923} & \textbf{0.854} \\
\rowcolor{gray!15}\multicolumn{9}{c}{\textbf{LIQE}} \\
$\mathcal{R}_\rho(\ell_{\text{early}})$ & 0.953$^{\ast}$ & 0.583 & 0.806$^{\ast}$ & 0.442 & 0.795$^{\ast}$ & 0.882$^{\ast}$ & 0.908 & 0.824 \\
$\mathcal{R}_\rho(\ell_{\text{mid}})$ & 0.963$^{\ast}$ & 0.688 & 0.834$^{\ast}$ & 0.452 & 0.869$^{\ast}$ & 0.903$^{\ast}$ & 0.911 & 0.838 \\
$\mathcal{R}_\rho(\ell_{\text{last}})$ & 0.984$^{\ast}$ & \textbf{0.826} & 0.933$^{\ast}$ & 0.479 & \textbf{0.938}$^{\ast}$ & \textbf{0.921}$^{\ast}$ & \textbf{0.915} & \textbf{0.860} \\
\emph{fine-tuned} & \textbf{0.987}$^{\ast}$ & 0.807 & \textbf{0.963}$^{\ast}$ & \textbf{0.486} & 0.927$^{\ast}$ & 0.852$^{\ast}$ & 0.884 & 0.708 \\
\rowcolor{gray!15}\multicolumn{9}{c}{\textbf{QualiCLIP}} \\
$\mathcal{R}_\rho(\ell_{\text{early}})$ & 0.896 & 0.678 & \textbf{0.823} & 0.383 & 0.661 & 0.819 & 0.896 & 0.776 \\
$\mathcal{R}_\rho(\ell_{\text{mid}})$ & \textbf{0.954} & 0.663 & 0.781 & 0.414 & 0.743 & 0.891 & \textbf{0.914} & 0.825 \\
$\mathcal{R}_\rho(\ell_{\text{last}})$ & 0.937 & \textbf{0.781} & 0.738 & \textbf{0.525} & \textbf{0.843} & \textbf{0.903} & 0.910 & \textbf{0.848} \\
\emph{fine-tuned} & 0.906 & 0.691 & 0.697 & 0.441 & 0.723 & 0.715 & 0.858 & 0.658 \\
\rowcolor{gray!15}\multicolumn{9}{c}{\textbf{FGResQ}} \\
$\mathcal{R}_\rho(\ell_{\text{early}})$ & 0.962 & 0.563 & 0.824 & \textbf{0.482} & 0.783 & 0.882 & 0.907 & 0.828 \\
$\mathcal{R}_\rho(\ell_{\text{mid}})$ & 0.887 & 0.643 & 0.682 & 0.438 & 0.821 & 0.865 & 0.904 & 0.837 \\
$\mathcal{R}_\rho(\ell_{\text{last}})$ & \textbf{0.977} & \textbf{0.805} & \textbf{0.827} & 0.416 & \textbf{0.876} & \textbf{0.896} & \textbf{0.915} & \textbf{0.848} \\
\emph{fine-tuned} & 0.835 & 0.642 & 0.623 & 0.426 & 0.570 & 0.551 & 0.705 & 0.559 \\
\bottomrule
\end{tabular}
\end{table}

\paragraph{Depth.} FGResQ's $\ell_{\text{last}}$ is the best of its layers on 7 of the 8 datasets. For the MLLMs, the
language model is nearly flat with depth (Q-Align: $0.856/0.852/0.852$), and Q-ReAlign is best at its shallowest LLM
layer ($0.805$ vs.\ $0.785$). The vision tower that feeds the LLM is consistently less rankable than the LLM layers
(Q-Align $0.823$ vs.\ $0.852$, Q-Insight $0.796$ vs.\ $0.835$, VisualQuality-R1 $0.771$ vs.\ $0.847$). The language
model therefore adds quality-relevant structure on top of its visual input.

\begin{table}[H]
\centering
\caption{\textbf{In-dataset rankability (b): multimodal LLMs.} Rows and marks as in Table~\ref{tab:rankability};
$\ell_{\text{vis}}$ is the vision-tower output (Q-ReAlign has none).}
\label{tab:rankability_mllm}
\scriptsize
\setlength{\tabcolsep}{4pt}
\begin{tabular}{lcccccccc}
\toprule
 & LIVE & TID2013 & KADID-10k & PIPAL & LIVEC & KonIQ-10k & SPAQ & AGIQA-3K \\
\midrule
\rowcolor{gray!15}\multicolumn{9}{c}{\textbf{Q-Align}} \\
$\mathcal{R}_\rho(\ell_{\text{early}})$ & \textbf{0.969} & 0.807 & 0.934$^{\ast}$ & 0.491 & 0.903 & \textbf{0.935}$^{\ast}$ & 0.939$^{\ast}$ & \textbf{0.873} \\
$\mathcal{R}_\rho(\ell_{\text{mid}})$ & 0.967 & 0.799 & 0.938$^{\ast}$ & 0.466 & 0.904 & \textbf{0.935}$^{\ast}$ & \textbf{0.941}$^{\ast}$ & 0.863 \\
$\mathcal{R}_\rho(\ell_{\text{last}})$ & 0.964 & \textbf{0.816} & 0.939$^{\ast}$ & 0.460 & \textbf{0.906} & 0.934$^{\ast}$ & \textbf{0.941}$^{\ast}$ & 0.860 \\
$\mathcal{R}_\rho(\ell_{\text{vis}})$ & 0.922 & 0.664 & 0.868$^{\ast}$ & 0.511 & 0.891 & 0.923$^{\ast}$ & 0.933$^{\ast}$ & 0.871 \\
\emph{fine-tuned} & 0.952 & 0.775 & \textbf{0.942}$^{\ast}$ & \textbf{0.548} & 0.870 & 0.903$^{\ast}$ & 0.936$^{\ast}$ & 0.798 \\
\rowcolor{gray!15}\multicolumn{9}{c}{\textbf{Q-ReAlign}} \\
$\mathcal{R}_\rho(\ell_{\text{early}})$ & \textbf{0.946} & \textbf{0.710} & 0.885$^{\ast}$ & 0.348 & 0.872 & \textbf{0.906}$^{\ast}$ & \textbf{0.922}$^{\ast}$ & 0.847 \\
$\mathcal{R}_\rho(\ell_{\text{mid}})$ & 0.918 & 0.615 & 0.880$^{\ast}$ & 0.288 & 0.885 & 0.905$^{\ast}$ & 0.921$^{\ast}$ & \textbf{0.850} \\
$\mathcal{R}_\rho(\ell_{\text{last}})$ & 0.902 & 0.611 & \textbf{0.905}$^{\ast}$ & 0.299 & \textbf{0.889} & 0.904$^{\ast}$ & 0.919$^{\ast}$ & 0.848 \\
\emph{fine-tuned} & 0.925 & 0.677 & 0.894$^{\ast}$ & \textbf{0.428} & 0.797 & 0.768$^{\ast}$ & 0.892$^{\ast}$ & 0.770 \\
\rowcolor{gray!15}\multicolumn{9}{c}{\textbf{Q-Insight} \;\textit{\footnotesize($\ell_{\text{early}}$ = ViT blk 15, $\ell_{\text{mid}}$ = LLM layer 21)}} \\
$\mathcal{R}_\rho(\ell_{\text{early}})$ & 0.961 & 0.723 & 0.766 & 0.558 & 0.812 & \textbf{0.921}$^{\ast}$ & \textbf{0.920} & 0.852 \\
$\mathcal{R}_\rho(\ell_{\text{mid}})$ & \textbf{0.963} & 0.746 & \textbf{0.894} & 0.523 & \textbf{0.859} & 0.918$^{\ast}$ & 0.918 & 0.862 \\
$\mathcal{R}_\rho(\ell_{\text{last}})$ & 0.963 & \textbf{0.751} & 0.882 & 0.552 & 0.850 & 0.915$^{\ast}$ & 0.917 & 0.851 \\
$\mathcal{R}_\rho(\ell_{\text{vis}})$ & 0.925 & 0.685 & 0.751 & 0.518 & 0.804 & 0.904$^{\ast}$ & 0.909 & \textbf{0.874} \\
\emph{fine-tuned} & 0.951 & 0.627 & 0.740 & \textbf{0.564} & 0.821 & 0.908$^{\ast}$ & 0.906 & 0.755 \\
\rowcolor{gray!15}\multicolumn{9}{c}{\textbf{VisualQuality-R1} \;\textit{\footnotesize($\ell_{\text{early}}$ = ViT blk 15, $\ell_{\text{mid}}$ = LLM layer 21)}} \\
$\mathcal{R}_\rho(\ell_{\text{early}})$ & 0.956 & 0.722 & 0.773$^{\ast}$ & 0.564 & 0.809 & \textbf{0.920} & 0.920 & 0.850 \\
$\mathcal{R}_\rho(\ell_{\text{mid}})$ & \textbf{0.958} & 0.804 & 0.919$^{\ast}$ & 0.510 & \textbf{0.879} & 0.908 & \textbf{0.922} & 0.862 \\
$\mathcal{R}_\rho(\ell_{\text{last}})$ & 0.953 & \textbf{0.816} & \textbf{0.923}$^{\ast}$ & 0.538 & 0.873 & 0.902 & 0.921 & 0.852 \\
$\mathcal{R}_\rho(\ell_{\text{vis}})$ & 0.863 & 0.660 & 0.705$^{\ast}$ & 0.481 & 0.790 & 0.885 & 0.906 & \textbf{0.875} \\
\emph{fine-tuned} & 0.953 & 0.793 & 0.922$^{\ast}$ & \textbf{0.584} & 0.865 & 0.882 & 0.917 & 0.749 \\
\bottomrule
\end{tabular}
\end{table}

\FloatBarrier
\subsection{\rebuttal{Rank-axis vs.\ a nonlinear model}}
\label{app:nonlinear}

Rankability measures order along a single linear direction. A nonlinear model trained on the same features provides the upper bound on the performance that can be achieved with a linear model~\citep{sonthalia2025rankability}. The
nonlinear model is a two-layer MLP, Linear$(d,128)$--ReLU--Linear$(128,1)$, trained on the extracted features
with an MSE loss on the scaled MOS. Training uses Adam with weight decay, a cosine learning-rate schedule, 100 epochs
and batch size 128. For each representation and dataset, 30 settings are sampled log-uniformly (learning rate in
$[10^{-6},10^{-1}]$, weight decay in $[10^{-7},10^{-4}]$), and the epoch and setting with the highest validation SRCC
are kept. The validation set is the validation part of the canonical split for LIVE, TID2013 and KonIQ-10k, and
15\% of the training split otherwise, held out by reference image for KADID-10k and PIPAL. \emph{Linear} is the rank-axis.

Table~\ref{tab:nonlinear} summarises the 216 representation-dataset pairs; overall means are weighted by the number
of test images. The nonlinear model reaches $0.841$ SRCC on average against $0.826$ for the rank-axis (ratio
$0.978$), and the rank-axis is at least as good in 102 of 216 cases. The gap is concentrated on TID2013 ($+0.069$)
and PIPAL ($+0.051$) and shrinks with depth ($+0.019$ at $\ell_{\text{early}}$, $+0.008$ at $\ell_{\text{last}}$).
On KonIQ-10k, \citet{sonthalia2025rankability} report $0.761$ (linear) vs.\ $0.793$ (MLP); here the gap is $-0.001$.

\begin{table}[H]
\centering
\caption{\textbf{Linear vs.\ nonlinear.} In-dataset SRCC averaged over the 27 representations. $\Delta$: Nonlinear $-$ Linear; Ratio: Linear / Nonlinear; Wins: representations with Linear $\geq$ Nonlinear; W.\ mean: mean over all datasets, weighted by the number of test images.}
\label{tab:nonlinear}
\scriptsize
\setlength{\tabcolsep}{3pt}
\begin{tabular}{lccccccccc}
\toprule
 & LIVE & TID2013 & KADID-10k & PIPAL & LIVEC & KonIQ-10k & SPAQ & AGIQA-3K & W.\ mean \\
\midrule
Linear & 0.951 & 0.711 & 0.858 & 0.466 & 0.820 & 0.896 & 0.914 & 0.836 & 0.826 \\
Nonlinear & 0.955 & 0.780 & 0.880 & 0.517 & 0.810 & 0.895 & 0.915 & 0.830 & 0.841 \\
\midrule
$\Delta$ & $+0.004$ & $+0.069$ & $+0.022$ & $+0.051$ & ${-}0.010$ & ${-}0.001$ & $+0.001$ & ${-}0.006$ & $+0.015$ \\
Ratio & 0.996 & 0.913 & 0.974 & 0.901 & 1.012 & 1.001 & 0.999 & 1.007 & 0.978 \\
Wins & 12/27 & 3/27 & 8/27 & 4/27 & 22/27 & 20/27 & 12/27 & 21/27 & 102/216 \\
\midrule
$\Delta(\ell_{\text{early}})$ & $+0.005$ & $+0.102$ & $+0.033$ & $+0.036$ & ${-}0.004$ & $+0.001$ & $+0.002$ & ${-}0.005$ & $+0.019$ \\
$\Delta(\ell_{\text{mid}})$ & $+0.000$ & $+0.076$ & $+0.029$ & $+0.056$ & ${-}0.011$ & ${-}0.002$ & $+0.002$ & ${-}0.007$ & $+0.017$ \\
$\Delta(\ell_{\text{last}})$ & $+0.008$ & $+0.028$ & $+0.003$ & $+0.060$ & ${-}0.014$ & ${-}0.001$ & ${-}0.001$ & ${-}0.005$ & $+0.008$ \\
\bottomrule
\end{tabular}
\end{table}

\FloatBarrier
\subsection{\rebuttal{Generic encoders}}
\label{app:generic}

\textbf{Setup.} CLIP ViT-B/16 (OpenAI weights) and DINOv2 ViT-B/14 are both 12-block vision transformers. The layers
follow the rule used for the IQA encoders: $\ell_{\text{early}}$ and $\ell_{\text{mid}}$ are the outputs of blocks 4
and 7, mean-pooled over all tokens. For CLIP, $\ell_{\text{last}}$ is the layer-normalised class token; for DINOv2, it
is the output of the final layer normalisation, mean-pooled over all tokens. Each image is resized bilinearly to
$256\times256$, centre-cropped to $224\times224$ and normalised with the constants of each model. The rank-axis, the
metrics, the splits and the random seeds are identical to those of the IQA encoders. $\mathcal{E}_{\text{avg}}$ denotes the mean
over the 9 IQA encoders.

\textbf{Order across depth.} Table~\ref{tab:generic} reports $\Rk_\rho$ per dataset. At $\ell_{\text{early}}$, the
generic encoders match $\mathcal{E}_{\text{avg}}$ on average ($0.807$ and $0.810$ against $0.814$). Rankability of the
IQA encoders increases with depth ($0.814$, $0.825$, $0.841$), whereas it decreases for CLIP ($0.810$, $0.766$,
$0.779$) and more strongly for DINOv2 ($0.807$, $0.740$, $0.626$). At $\ell_{\text{last}}$, the gap to $\mathcal{E}_{\text{avg}}$ is
largest on the synthetic datasets (KADID-10k: $0.709$ for CLIP and $0.293$ for DINOv2 against $0.885$).

\begin{table}[H]
\centering
\caption{\textbf{Generic vs.\ IQA encoders.} In-dataset $\Rk_\rho$ of the rank-axis. $\mathcal{E}_{\text{avg}}$: mean over the 9 IQA encoders; W.\ mean: mean over all datasets, weighted by the number of test images.}
\label{tab:generic}
\scriptsize
\setlength{\tabcolsep}{3pt}
\begin{tabular}{lccccccccc}
\toprule
 & LIVE & TID2013 & KADID-10k & PIPAL & LIVEC & KonIQ-10k & SPAQ & AGIQA-3K & W.\ mean \\
\midrule
\rowcolor{gray!15}\multicolumn{10}{c}{$\ell_{\text{early}}$} \\
DINOv2 ViT-B/14 & 0.957 & 0.593 & 0.831 & 0.507 & 0.761 & 0.874 & 0.904 & 0.813 & 0.807 \\
CLIP ViT-B/16 & 0.967 & 0.625 & 0.814 & 0.514 & 0.796 & 0.881 & 0.908 & 0.820 & 0.810 \\
$\mathcal{E}_{\text{avg}}$ & 0.947 & 0.661 & 0.837 & 0.466 & 0.782 & 0.885 & 0.912 & 0.827 & 0.814 \\
\midrule
\rowcolor{gray!15}\multicolumn{10}{c}{$\ell_{\text{mid}}$} \\
DINOv2 ViT-B/14 & 0.712 & 0.620 & 0.569 & 0.488 & 0.779 & 0.875 & 0.901 & 0.834 & 0.740 \\
CLIP ViT-B/16 & 0.906 & 0.631 & 0.702 & 0.464 & 0.800 & 0.848 & 0.892 & 0.833 & 0.766 \\
$\mathcal{E}_{\text{avg}}$ & 0.949 & 0.702 & 0.852 & 0.462 & 0.827 & 0.898 & 0.915 & 0.839 & 0.825 \\
\midrule
\rowcolor{gray!15}\multicolumn{10}{c}{$\ell_{\text{last}}$} \\
DINOv2 ViT-B/14 & 0.722 & 0.542 & 0.293 & 0.438 & 0.692 & 0.769 & 0.852 & 0.835 & 0.626 \\
CLIP ViT-B/16 & 0.855 & 0.656 & 0.709 & 0.514 & 0.775 & 0.858 & 0.898 & 0.866 & 0.779 \\
$\mathcal{E}_{\text{avg}}$ & 0.956 & 0.769 & 0.885 & 0.470 & 0.852 & 0.904 & 0.916 & 0.841 & 0.841 \\
\bottomrule
\end{tabular}
\end{table}

\textbf{Spacing and geometry.} Table~\ref{tab:generic_props} reports all in-dataset properties. Spacing follows order
for the generic encoders as well: over the 264 in-dataset results of all 33 representations, Spearman$(\text{RAIS},
\Rk_\rho) = 0.976$. Geometry is the main difference. Anchor-QEA of the
generic encoders ranges from $0.05$ to $0.13$ across layers, whereas $\mathcal{E}_{\text{avg}}$ reaches $0.26$, $0.38$ and $0.45$ at
$\ell_{\text{early}}$, $\ell_{\text{mid}}$ and $\ell_{\text{last}}$. A rankable direction is thus already present in
generic features, while a native feature space ordered by quality is specific to the IQA encoders.

\begin{table}[H]
\centering
\caption{\textbf{Order, spacing and geometry of generic and IQA encoders.} In-dataset metrics, means over datasets weighted by the number of test images. $\mathcal{E}_{\text{avg}}$: mean over the 9 IQA encoders. RAIS: Rank-Axis Isometry Score; QEA: quality-embedding alignment.}
\label{tab:generic_props}
\scriptsize
\setlength{\tabcolsep}{3pt}
\begin{tabular}{llccccc}
\toprule
 & Encoder & $\Rk_\rho$ & RAIS & Anchor-QEA & Ordering rate & Global-QEA \\
\midrule
\multirow{3}{*}{$\ell_{\text{early}}$} & DINOv2 ViT-B/14 & 0.807 & 0.592 & 0.132 & 0.546 & 0.139 \\
 & CLIP ViT-B/16 & 0.810 & 0.594 & 0.128 & 0.544 & 0.136 \\
 & $\mathcal{E}_{\text{avg}}$ & 0.814 & 0.612 & 0.264 & 0.594 & 0.270 \\
\midrule
\multirow{3}{*}{$\ell_{\text{mid}}$} & DINOv2 ViT-B/14 & 0.740 & 0.505 & 0.093 & 0.532 & 0.084 \\
 & CLIP ViT-B/16 & 0.766 & 0.516 & 0.062 & 0.521 & 0.061 \\
 & $\mathcal{E}_{\text{avg}}$ & 0.825 & 0.636 & 0.382 & 0.639 & 0.394 \\
\midrule
\multirow{3}{*}{$\ell_{\text{last}}$} & DINOv2 ViT-B/14 & 0.626 & 0.381 & 0.050 & 0.517 & 0.051 \\
 & CLIP ViT-B/16 & 0.779 & 0.535 & 0.092 & 0.531 & 0.068 \\
 & $\mathcal{E}_{\text{avg}}$ & 0.841 & 0.666 & 0.453 & 0.665 & 0.466 \\
\bottomrule
\end{tabular}
\end{table}

\FloatBarrier
\subsection{\rebuttal{Stability across train/test splits}}
\label{app:splits}

All results in the paper use one fixed train/test split per dataset: the official split where one exists, and a
fixed pyiqa split otherwise. To measure the effect of this choice, the rank-axis of Eq.~(\ref{eq:axis}) is refit on
ten repeated splits per dataset, and all results are recomputed on the corresponding test split; the extracted
features are unchanged. The repeated splits are the ten splits provided by pyiqa (60/20/20 for LIVE and TID2013, with
validation merged into training as in the fixed split, and 80/20 otherwise) and ten random 80/20 splits for
AGIQA-3K. For LIVE, TID2013 and KADID-10k, all distorted versions of a reference image fall on the same side of every
split. Two content-disjoint five-fold cross-validations are added: by reference image for TID2013, which has only 25
reference images, and by text prompt for AGIQA-3K.

Table~\ref{tab:splits_rank} reports rankability at each layer. The mean $\Rk_\rho$ over the repeated splits lies within $0.04$ of the value on the fixed split at
every layer and within $0.02$ at $\ell_{\text{last}}$, and $\ell_{\text{last}}$ remains the most rankable layer on
every dataset. On TID2013, the standard deviation is larger than on the other datasets ($\pm0.065$ at
$\ell_{\text{last}}$, against at most $0.02$), yet the mean remains within $0.01$ of the fixed split ($0.777$ against
$0.769$), as does the mean of its reference-disjoint folds ($0.771$).

\begin{table}[H]
\centering
\caption{\textbf{Rankability under repeated train/test splits.} $\Rk_\rho$: in-dataset rankability (Spearman), mean over the nine encoders. Fixed: the fixed split used throughout the paper. Splits: mean\,$\pm$\,standard deviation over the repeated splits. $^{\ast}$: splits disjoint by reference image.}
\label{tab:splits_rank}
\scriptsize
\setlength{\tabcolsep}{4pt}
\begin{tabular}{l cc cc cc}
\toprule
 & \multicolumn{2}{c}{$\ell_{\text{early}}$} & \multicolumn{2}{c}{$\ell_{\text{mid}}$} & \multicolumn{2}{c}{$\ell_{\text{last}}$} \\
\cmidrule(lr){2-3}\cmidrule(lr){4-5}\cmidrule(lr){6-7}
Dataset & Fixed & Splits & Fixed & Splits & Fixed & Splits \\
\midrule
LIVE$^{\ast}$ & 0.947 & 0.940\,{\tiny$\pm$.007} & 0.949 & 0.938\,{\tiny$\pm$.005} & 0.956 & 0.948\,{\tiny$\pm$.006} \\
TID2013$^{\ast}$ & 0.661 & 0.688\,{\tiny$\pm$.083} & 0.702 & 0.733\,{\tiny$\pm$.070} & 0.769 & 0.777\,{\tiny$\pm$.065} \\
\quad reference 5-fold &  & 0.681\,{\tiny$\pm$.069} &  & 0.711\,{\tiny$\pm$.072} &  & 0.771\,{\tiny$\pm$.072} \\
KADID-10k$^{\ast}$ & 0.837 & 0.834\,{\tiny$\pm$.011} & 0.852 & 0.849\,{\tiny$\pm$.010} & 0.885 & 0.889\,{\tiny$\pm$.009} \\
LIVEC & 0.782 & 0.820\,{\tiny$\pm$.020} & 0.827 & 0.860\,{\tiny$\pm$.017} & 0.852 & 0.871\,{\tiny$\pm$.011} \\
KonIQ-10k & 0.885 & 0.888\,{\tiny$\pm$.003} & 0.898 & 0.902\,{\tiny$\pm$.003} & 0.904 & 0.908\,{\tiny$\pm$.003} \\
SPAQ & 0.912 & 0.912\,{\tiny$\pm$.003} & 0.915 & 0.916\,{\tiny$\pm$.003} & 0.916 & 0.917\,{\tiny$\pm$.003} \\
AGIQA-3K & 0.827 & 0.837\,{\tiny$\pm$.007} & 0.839 & 0.852\,{\tiny$\pm$.008} & 0.841 & 0.856\,{\tiny$\pm$.008} \\
\quad prompt 5-fold &  & 0.828\,{\tiny$\pm$.009} &  & 0.845\,{\tiny$\pm$.005} &  & 0.850\,{\tiny$\pm$.003} \\
\bottomrule
\end{tabular}
\end{table}

Table~\ref{tab:splits_props} reports the remaining measures at $\ell_{\text{last}}$. RAIS and the three QEA measures
change by at most $0.03$, and the datasets keep the same order by Anchor-QEA. Spacing follows order in every split
(Spearman between RAIS and $\Rk_\rho$ at least $0.96$).

\begin{table}[H]
\centering
\caption{\textbf{Spacing, embedding geometry and transfer under repeated train/test splits} ($\ell_{\text{last}}$). RAIS: Rank-Axis Isometry Score. A-QEA: Anchor-QEA. OR: ordering rate. G-QEA: Global-QEA. $\rho$: Spearman correlation. Fixed, Splits, $^{\ast}$ and 5-fold as in Table~\ref{tab:splits_rank}.}
\label{tab:splits_props}
\scriptsize
\setlength{\tabcolsep}{1.3pt}
\resizebox{\ifdim\width>\linewidth\linewidth\else\width\fi}{!}{%
\begin{tabular}{l cc cc cc cc cc cc}
\toprule
 & \multicolumn{2}{c}{RAIS} & \multicolumn{2}{c}{A-QEA} & \multicolumn{2}{c}{OR} & \multicolumn{2}{c}{G-QEA} & \multicolumn{2}{c}{$\rho$(RAIS, $\Rk_\rho$)} & \multicolumn{2}{c}{$\rho$($c_\Sigma$, transfer)} \\
\cmidrule(lr){2-3}\cmidrule(lr){4-5}\cmidrule(lr){6-7}\cmidrule(lr){8-9}\cmidrule(lr){10-11}\cmidrule(lr){12-13}
Dataset & Fixed & Splits & Fixed & Splits & Fixed & Splits & Fixed & Splits & Fixed & Splits & Fixed & Splits \\
\midrule
LIVE$^{\ast}$ & 0.868 & 0.846\,{\tiny$\pm$.015} & 0.679 & 0.656\,{\tiny$\pm$.020} & 0.756 & 0.746\,{\tiny$\pm$.009} & 0.673 & 0.653\,{\tiny$\pm$.020} & 0.995 & 0.986\,{\tiny$\pm$.007} & 0.947 & 0.944\,{\tiny$\pm$.012} \\
TID2013$^{\ast}$ & 0.524 & 0.552\,{\tiny$\pm$.080} & 0.346 & 0.375\,{\tiny$\pm$.039} & 0.622 & 0.635\,{\tiny$\pm$.015} & 0.392 & 0.415\,{\tiny$\pm$.044} & 0.985 & 0.972\,{\tiny$\pm$.021} & 0.894 & 0.868\,{\tiny$\pm$.054} \\
\quad 5-fold &  & 0.543\,{\tiny$\pm$.093} &  & 0.375\,{\tiny$\pm$.034} &  & 0.635\,{\tiny$\pm$.013} &  & 0.417\,{\tiny$\pm$.033} &  & 0.963\,{\tiny$\pm$.028} &  & 0.843\,{\tiny$\pm$.062} \\
KADID-10k$^{\ast}$ & 0.700 & 0.712\,{\tiny$\pm$.019} & 0.472 & 0.484\,{\tiny$\pm$.008} & 0.677 & 0.683\,{\tiny$\pm$.003} & 0.465 & 0.481\,{\tiny$\pm$.009} & 0.997 & 0.993\,{\tiny$\pm$.005} & 0.933 & 0.941\,{\tiny$\pm$.009} \\
LIVEC & 0.708 & 0.712\,{\tiny$\pm$.012} & 0.432 & 0.439\,{\tiny$\pm$.012} & 0.657 & 0.659\,{\tiny$\pm$.005} & 0.464 & 0.461\,{\tiny$\pm$.017} & 0.985 & 0.985\,{\tiny$\pm$.005} & 0.965 & 0.966\,{\tiny$\pm$.003} \\
KonIQ-10k & 0.767 & 0.774\,{\tiny$\pm$.007} & 0.454 & 0.459\,{\tiny$\pm$.008} & 0.664 & 0.667\,{\tiny$\pm$.003} & 0.489 & 0.492\,{\tiny$\pm$.008} & 0.975 & 0.987\,{\tiny$\pm$.009} & 0.977 & 0.976\,{\tiny$\pm$.001} \\
SPAQ & 0.775 & 0.776\,{\tiny$\pm$.004} & 0.589 & 0.594\,{\tiny$\pm$.006} & 0.716 & 0.718\,{\tiny$\pm$.003} & 0.593 & 0.597\,{\tiny$\pm$.006} & 0.971 & 0.976\,{\tiny$\pm$.011} & 0.971 & 0.972\,{\tiny$\pm$.001} \\
AGIQA-3K & 0.708 & 0.734\,{\tiny$\pm$.013} & 0.411 & 0.433\,{\tiny$\pm$.014} & 0.644 & 0.653\,{\tiny$\pm$.005} & 0.457 & 0.479\,{\tiny$\pm$.013} & 0.969 & 0.977\,{\tiny$\pm$.011} & 0.964 & 0.968\,{\tiny$\pm$.003} \\
\quad 5-fold &  & 0.729\,{\tiny$\pm$.013} &  & 0.432\,{\tiny$\pm$.009} &  & 0.653\,{\tiny$\pm$.003} &  & 0.479\,{\tiny$\pm$.012} &  & 0.970\,{\tiny$\pm$.020} &  & 0.967\,{\tiny$\pm$.003} \\
\bottomrule
\end{tabular}}
\end{table}

\FloatBarrier
\subsection{\rebuttal{Inference cost of the rank-axis}}
\label{app:cost}

A rank-axis at layer $\ell$ needs only the network up to $\ell$, mean pooling and one inner product.
Table~\ref{tab:inference_cost} compares this cost with the full scoring pass that gives the fine-tuned-head SRCC,
including the generation of the answer for Q-Insight and VisualQuality-R1 and the average over 20 crops for MANIQA.
FLOPs are counted with the PyTorch FLOP counter, and latency is the median per image over 64 test images (8 per
dataset), with batch size 1 on one NVIDIA RTX A6000.

The saving is largest where $\ell_{\text{early}}$ lies before the language model. For Q-Insight and VisualQuality-R1,
$\ell_{\text{early}}$ needs $9.9\%$ and $11.3\%$ of the FLOPs ($9.3\times$ and $7.4\times$ faster), and
$\ell_{\text{mid}}$, in the language model, exceeds both heads at $2.6$--$2.7\times$ lower latency. For Q-Align and
Q-ReAlign, $\ell_{\text{early}}$ is a language-model layer and saves $41$--$50\%$ of the FLOPs. For the CNN and
CLIP-based encoders, whose full pass is already cheap, $\ell_{\text{early}}$ needs $21$--$43\%$ of the FLOPs.

\begin{table}[H]
\centering
\caption{\textbf{Inference cost of the rank-axis.} GFLOPs: giga floating-point operations per image; ms: GPU latency per image; Cost: FLOPs in \% of the full scoring pass; Speed-up: latency of the full scoring pass divided by latency up to the layer; $\Rk_\rho$ and Head: SRCC, mean over datasets weighted by the number of test images.}
\label{tab:inference_cost}
\scriptsize
\setlength{\tabcolsep}{3pt}
\begin{tabular}{l rr ccc ccc ccc c}
\toprule
 & \multicolumn{2}{c}{Full pass} & \multicolumn{3}{c}{$\ell_{\text{early}}$} & \multicolumn{3}{c}{$\ell_{\text{mid}}$} & \multicolumn{3}{c}{$\ell_{\text{last}}$} & \\
\cmidrule(lr){2-3}\cmidrule(lr){4-6}\cmidrule(lr){7-9}\cmidrule(lr){10-12}
Encoder & GFLOPs & ms & Cost & Speed-up & $\Rk_\rho$ & Cost & Speed-up & $\Rk_\rho$ & Cost & Speed-up & $\Rk_\rho$ & Head \\
\midrule
ARNIQA$^\dagger$ & 44 & 11 & 38.8\% & 2.4$\times$ & 0.822 & 69.3\% & 1.5$\times$ & 0.856 & 100\% & 1.0$\times$ & \textbf{0.894} & 0.880 \\
MANIQA & 6{,}055 & 396 & 1.9\% & 45.7$\times$ & 0.838 & 4.2\% & 22.3$\times$ & 0.844 & 5.0\% & 18.7$\times$ & 0.846 & 0.886 \\
\midrule
LIQE & 126 & 11 & 43.2\% & 2.1$\times$ & 0.797 & 67.5\% & 1.4$\times$ & 0.820 & 100\% & 1.0$\times$ & \textbf{0.865} & 0.837 \\
QualiCLIP & 52 & 9 & 35.7\% & 1.8$\times$ & \textbf{0.776} & 61.8\% & 1.4$\times$ & \textbf{0.796} & 100\% & 1.0$\times$ & \textbf{0.811} & 0.714 \\
FGResQ & 70 & 10 & 21.0\% & 3.6$\times$ & \textbf{0.804} & 33.4\% & 2.5$\times$ & \textbf{0.766} & 100\% & 1.0$\times$ & \textbf{0.823} & 0.605 \\
\midrule
Q-Align & 1{,}982 & 131 & 59.2\% & 1.6$\times$ & \textbf{0.874} & 79.9\% & 1.2$\times$ & \textbf{0.871} & 98.8\% & 1.0$\times$ & \textbf{0.871} & 0.865 \\
Q-ReAlign & 555 & 80 & 49.6\% & 1.7$\times$ & \textbf{0.826} & 62.8\% & 1.2$\times$ & \textbf{0.811} & 78.0\% & 0.9$\times$ & \textbf{0.817} & 0.789 \\
Q-Insight & 8{,}058 & 343 & 9.9\% & 9.3$\times$ & \textbf{0.824} & 75.9\% & 2.6$\times$ & \textbf{0.853} & 91.1\% & 2.3$\times$ & \textbf{0.851} & 0.799 \\
VisualQuality-R1 & 7{,}059 & 475 & 11.3\% & 7.4$\times$ & 0.826 & 77.4\% & 2.7$\times$ & \textbf{0.860} & 92.2\% & 2.5$\times$ & \textbf{0.863} & 0.854 \\
\bottomrule
\end{tabular}
\par\vspace{2pt}{\scriptsize Bold: $\Rk_\rho$ at or above the fine-tuned head. $^\dagger$Means over the 6 datasets with a fine-tuned head.}
\end{table}
\FloatBarrier


\providecommand{\Rk}{\mathcal{R}}

\FloatBarrier
\subsection{\rebuttal{Rank-axis versus fine-tuned heads}}
\label{app:head}

\paragraph{All encoders.}
Across all extracted layers, the rank-axis outperforms the fine-tuned head in 138 of 234
encoder-layer-dataset configurations: 39 of 70 at $\ell_{\text{early}}$, 42 of 70 at $\ell_{\text{mid}}$, 48 of 70 at
$\ell_{\text{last}}$ and 9 of 24 at $\ell_{\text{vis}}$. Table~\ref{tab:head_margin} groups the 70 encoder-dataset
pairs by the training data of the head. A head is trained on the target when the target dataset is in the training
data of its checkpoint. The MANIQA heads for LIVE, TID2013, LIVEC, SPAQ and AGIQA-3K were trained on our training split
and its PIPAL head on the official one; the other 20 such heads were trained on splits drawn by their authors. Against
heads not trained on the target, the rank-axis is better in 39 of 44 pairs, with a mean margin of $+0.100$ in these wins; the five
exceptions are on PIPAL. Against heads trained on our or the official split, it is better in one of six pairs. Against
heads trained on the authors' split, it is better in 12 of 20 pairs, although these splits may contain our test
images, whereas the rank-axis never sees them. Where the head is better, the margin is small (mean $-0.039$ over the
18 pairs).

\begin{table}[H]
\centering
\caption{\textbf{Rank-axis vs.\ fine-tuned head by training data of the head.} Margin: $\Rk_\rho$ of the rank-axis at its
best layer minus the SRCC of the fine-tuned head, averaged over the pairs.}
\label{tab:head_margin}
\scriptsize
\setlength{\tabcolsep}{4pt}
\begin{tabular}{lccccc}
\toprule
 & & \multicolumn{2}{c}{Rank-axis better} & \multicolumn{2}{c}{Head better} \\
\cmidrule(lr){3-4}\cmidrule(lr){5-6}
Head & Pairs & Pairs & Margin & Pairs & Margin \\
\midrule
Trained on the target, our or the official split & 6 & 1 & $+0.002$ & 5 & ${-}0.057$ \\
Trained on the target, authors' split & 20 & 12 & $+0.035$ & 8 & ${-}0.034$ \\
Not trained on the target & 44 & 39 & $+0.100$ & 5 & ${-}0.030$ \\
\midrule
All pairs & 70 & 52 & $+0.083$ & 18 & ${-}0.039$ \\
\bottomrule
\end{tabular}
\end{table}

\paragraph{ARNIQA's linear regressor.}
ARNIQA offers a controlled comparison: its fine-tuned per-dataset regressor is a linear map on exactly our 4096-d
$\ell_{\text{last}}$ feature. Table~\ref{tab:arniqa_head} shows that the ridge rank-axis matches it in-dataset
($0.878$ vs.\ $0.889$) and cross-dataset ($0.523$ vs.\ $0.534$). The axis is better cross-dataset for five of the six
training sets. KonIQ-10k is the exception: its head transfers much better ($0.678$ vs.\ $0.488$).

\begin{table}[H]
\centering
\caption{\textbf{Rank-axis vs.\ trained linear head.} ARNIQA's fine-tuned per-dataset linear
regressor and our ridge rank-axis both act on the same frozen 4096-d $\ell_{\text{last}}$ feature. \emph{In}: SRCC on the
training dataset's test split. \emph{Cross}: mean SRCC over the other seven test sets.}
\label{tab:arniqa_head}
\small
\begin{tabular}{lcccc}
\toprule
 & \multicolumn{2}{c}{In-dataset} & \multicolumn{2}{c}{Cross-dataset (mean of 7)} \\
\cmidrule(lr){2-3}\cmidrule(lr){4-5}
Train set & Rank-axis & Head & Rank-axis & Head \\
\midrule
LIVE & 0.981 & 0.980 & 0.622 & 0.603 \\
TID2013 & 0.874 & 0.913 & 0.486 & 0.477 \\
KADID-10k & 0.909 & 0.937 & 0.602 & 0.552 \\
LIVEC & 0.718 & 0.817 & 0.497 & 0.451 \\
KonIQ-10k & 0.882 & 0.795 & 0.488 & 0.678 \\
SPAQ & 0.906 & 0.891 & 0.446 & 0.444 \\
\midrule
Mean & 0.878 & 0.889 & 0.523 & 0.534 \\
\bottomrule
\end{tabular}
\end{table}
\FloatBarrier

\providecommand{\Rk}{\mathcal{R}}

\FloatBarrier
\subsection{Full cross-dataset transfer results}
\label{app:transfer}

Table~\ref{tab:transfer_matrix} in the main text and Table~\ref{tab:transfer_encoder} below summarise transfer at
$\ell_{\text{last}}$ by averaging over encoders and over source datasets, respectively. This section gives the full
$8\times8$ transfer results $\Rk_\rho(a\!\to\!b)$ for each of the eight encoders with a shared feature space, at
$\ell_{\text{last}}$ (Tables~\ref{tab:app_transfer_a} and~\ref{tab:app_transfer_b}), $\ell_{\text{early}}$
(Tables~\ref{tab:app_transfer_l33_a} and~\ref{tab:app_transfer_l33_b}) and $\ell_{\text{mid}}$
(Tables~\ref{tab:app_transfer_l66_a} and~\ref{tab:app_transfer_l66_b}). At each layer, both the source and the target
axes are fit and evaluated on features from that layer. For Q-Insight and VisualQuality-R1, $\ell_{\text{early}}$ is vision
block~15 and $\ell_{\text{mid}}$ is LLM layer~21. MANIQA is omitted because it has a different feature space for each dataset
(Section~\ref{sec:setup}). Section~\ref{app:agreement} reports the correlation of transfer with the raw
angle, the covariance-weighted agreement $c_\Sigma$ and the product model.

\FloatBarrier
\subsubsection{Last layer ($\ell_{\text{last}}$)}
\label{app:transfer_last}

\begin{figure}[H]
\centering
\begin{minipage}[t]{0.40\linewidth}\vspace{0pt}
\includegraphics[width=\linewidth]{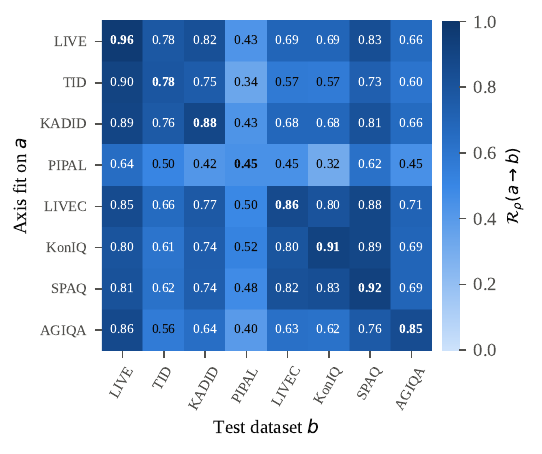}
\end{minipage}\hfill
\begin{minipage}[t]{0.57\linewidth}\vspace{6pt}
\caption{\textbf{Transfer results} $\Rk_\rho(a\!\to\!b)$ at $\ell_{\text{last}}$, averaged over the eight shared-space
encoders (values from Table~\ref{tab:transfer_matrix}). The diagonal is in-dataset. Authentic datasets (LIVEC,
KonIQ, SPAQ) form a block that transfers well among its members. }
\label{fig:transfer_heatmap}
\end{minipage}
\end{figure}

Table~\ref{tab:transfer_encoder} gives the mean transfer to each target for each encoder, and
Figure~\ref{fig:transfer_heatmap} shows the encoder-averaged transfer results of Table~\ref{tab:transfer_matrix} as a
heatmap. Across the eight encoders, the mean off-diagonal $\Rk_\rho$ ranges from $0.484$ (ARNIQA) to $0.733$ (LIQE),
against in-dataset values of $0.785$-$0.857$. LIQE has the highest absolute transfer, partly because four of the eight
datasets are in its training data. Q-Insight is the best encoder on four of the eight targets and LIQE on three.

\begin{table}[H]
\centering
\caption{\textbf{Transfer to each target dataset, per encoder.} Mean $\mathcal{R}_\rho$ on the target's test split
over the seven rank-axes fit on the \emph{other} datasets ($\ell_{\text{last}}$). Bold marks the best encoder for each
target. Full per-encoder results are given in Tables~\ref{tab:app_transfer_a} and~\ref{tab:app_transfer_b}.
VQ-R1: VisualQuality-R1.}
\label{tab:transfer_encoder}
\scriptsize
\setlength{\tabcolsep}{3.5pt}
\begin{tabular}{l*{8}{c}}
\toprule
Target & ARNIQA & LIQE & QualiCLIP & FGResQ & Q-Align & Q-ReAlign & Q-Insight & VQ-R1 \\
\midrule
LIVE & 0.559 & \textbf{0.925} & 0.831 & 0.844 & 0.835 & 0.870 & 0.893 & 0.840 \\
TID2013 & 0.426 & 0.684 & 0.642 & 0.669 & \textbf{0.719} & 0.624 & 0.661 & 0.706 \\
KADID-10k & 0.536 & \textbf{0.793} & 0.602 & 0.652 & 0.738 & 0.783 & 0.685 & 0.784 \\
PIPAL & 0.230 & 0.479 & 0.422 & 0.433 & 0.504 & 0.392 & \textbf{0.538} & 0.520 \\
LIVEC & 0.433 & \textbf{0.804} & 0.594 & 0.627 & 0.747 & 0.735 & 0.714 & 0.648 \\
KonIQ-10k & 0.460 & 0.690 & 0.587 & 0.636 & 0.662 & 0.703 & \textbf{0.713} & 0.702 \\
SPAQ & 0.706 & 0.825 & 0.745 & 0.758 & 0.783 & 0.839 & \textbf{0.852} & 0.808 \\
AGIQA-3K & 0.522 & 0.667 & 0.601 & 0.602 & 0.617 & 0.692 & \textbf{0.706} & 0.686 \\
\midrule
Mean transfer & 0.484 & 0.733 & 0.628 & 0.653 & 0.701 & 0.705 & 0.720 & 0.712 \\
Mean in-dataset & 0.796 & 0.857 & 0.811 & 0.820 & 0.852 & 0.785 & 0.835 & 0.847 \\
Retention (\%) & 60.79 & 85.59 & 77.48 & 79.59 & 82.20 & 89.81 & 86.23 & 84.02 \\
\bottomrule
\end{tabular}
\end{table}

Tables~\ref{tab:app_transfer_a} and~\ref{tab:app_transfer_b} give the full results for each encoder. Each encoder
follows the pattern of Table~\ref{tab:transfer_matrix}. LIVE and SPAQ yield the highest mean target performance ($0.825$ and $0.789$, respectively), whereas PIPAL has the lowest mean target performance ($0.440$) and the lowest mean source performance ($0.486$). A foreign axis beats the
target's own axis in 41 of the 448 off-diagonal entries: 29 with PIPAL as target, 7 with TID2013 and 5 with LIVE. The
mean transfer exceeds the fine-tuned head in only 9 of the 62 encoder-target results with a head, whereas the
in-dataset axis beats the head in 48 of 70 pairs (Section~\ref{sec:res_rankability}). A single axis from another dataset
therefore does not replace the head.

\begin{table}[H]
\centering
\caption{\textbf{Full cross-dataset transfer at $\ell_{\text{last}}$ (a): classic deep neural networks and CLIP-based encoders.} Entry $(a,b)$ is $\mathcal{R}_\rho$ of the axis fit on the train split of $a$ (row) and evaluated on the test split of $b$ (column). The diagonal (grey) is in-dataset. Bold marks the best source axis for each target within an encoder. \emph{Mean} (column): mean over the seven off-diagonal entries of a row; \emph{Mean} (row): mean over the seven source axes for each target, as in Table~\ref{tab:transfer_encoder}. \emph{fine-tuned}: SRCC of the encoder's fine-tuned scoring head on the test split of $b$, as in Table~\ref{tab:rankability} (n/a where no head exists); its last column is the mean over the available datasets. Averaging these results over encoders gives Table~\ref{tab:transfer_matrix}.}
\label{tab:app_transfer_a}
\scriptsize
\setlength{\tabcolsep}{4pt}
\begin{tabular}{l*{8}{c}|c}
\toprule
Train $\downarrow$ / Test $\rightarrow$ & LIVE & TID & KADID & PIPAL & LIVEC & KonIQ & SPAQ & AGIQA & Mean \\
\midrule
\rowcolor{gray!15}\multicolumn{10}{c}{\textbf{ARNIQA}} \\
LIVE & \cellcolor{gray!20}0.981 & \textbf{0.723} & \textbf{0.850} & 0.319 & 0.449 & 0.598 & 0.801 & \textbf{0.614} & 0.622 \\
TID & \textbf{0.912} & \cellcolor{gray!20}0.874 & 0.766 & 0.246 & 0.251 & 0.272 & 0.590 & 0.368 & 0.486 \\
KADID & 0.897 & 0.689 & \cellcolor{gray!20}0.909 & 0.308 & 0.471 & 0.507 & 0.776 & 0.564 & 0.602 \\
PIPAL & 0.674 & 0.521 & 0.438 & \cellcolor{gray!20}0.302 & 0.415 & 0.421 & 0.657 & 0.501 & 0.518 \\
LIVEC & 0.289 & 0.320 & 0.447 & 0.268 & \cellcolor{gray!20}0.718 & 0.734 & \textbf{0.859} & 0.561 & 0.497 \\
KonIQ & 0.292 & 0.305 & 0.541 & \textbf{0.424} & 0.524 & \cellcolor{gray!20}0.882 & 0.853 & 0.474 & 0.488 \\
SPAQ & 0.195 & 0.206 & 0.418 & 0.253 & \textbf{0.713} & \textbf{0.765} & \cellcolor{gray!20}0.906 & 0.574 & 0.446 \\
AGIQA & 0.652 & 0.218 & 0.290 & -0.209 & 0.207 & -0.076 & 0.405 & \cellcolor{gray!20}0.797 & 0.212 \\
\textit{Mean} & \textit{0.559} & \textit{0.426} & \textit{0.536} & \textit{0.230} & \textit{0.433} & \textit{0.460} & \textit{0.706} & \textit{0.522} & \textit{0.484} \\
\cmidrule(l){1-10}
\emph{fine-tuned} & 0.980 & 0.913 & 0.937 & n/a & 0.817 & 0.795 & 0.891 & n/a & 0.889 \\
\rowcolor{gray!15}\multicolumn{10}{c}{\textbf{LIQE}} \\
LIVE & \cellcolor{gray!20}0.984 & \textbf{0.808} & 0.901 & 0.456 & 0.850 & 0.727 & 0.859 & 0.662 & 0.752 \\
TID & 0.921 & \cellcolor{gray!20}0.826 & 0.697 & 0.435 & 0.649 & 0.505 & 0.758 & 0.628 & 0.656 \\
KADID & 0.975 & 0.788 & \cellcolor{gray!20}0.933 & 0.476 & 0.906 & 0.771 & 0.855 & \textbf{0.702} & 0.782 \\
PIPAL & 0.904 & 0.520 & 0.715 & \cellcolor{gray!20}0.479 & 0.641 & 0.482 & 0.751 & 0.639 & 0.665 \\
LIVEC & \textbf{0.977} & 0.744 & \textbf{0.920} & 0.523 & \cellcolor{gray!20}0.938 & \textbf{0.845} & \textbf{0.883} & 0.680 & 0.796 \\
KonIQ & 0.898 & 0.654 & 0.820 & \textbf{0.552} & \textbf{0.911} & \cellcolor{gray!20}0.921 & 0.864 & 0.684 & 0.769 \\
SPAQ & 0.930 & 0.711 & 0.836 & 0.437 & 0.906 & 0.833 & \cellcolor{gray!20}0.915 & 0.677 & 0.761 \\
AGIQA & 0.872 & 0.564 & 0.660 & 0.473 & 0.767 & 0.668 & 0.803 & \cellcolor{gray!20}0.860 & 0.687 \\
\textit{Mean} & \textit{0.925} & \textit{0.684} & \textit{0.793} & \textit{0.479} & \textit{0.804} & \textit{0.690} & \textit{0.825} & \textit{0.667} & \textit{0.733} \\
\cmidrule(l){1-10}
\emph{fine-tuned} & 0.987 & 0.807 & 0.963 & 0.486 & 0.927 & 0.852 & 0.884 & 0.708 & 0.827 \\
\rowcolor{gray!15}\multicolumn{10}{c}{\textbf{QualiCLIP}} \\
LIVE & \cellcolor{gray!20}0.937 & \textbf{0.738} & \textbf{0.685} & 0.432 & 0.615 & 0.571 & 0.751 & 0.547 & 0.620 \\
TID & 0.872 & \cellcolor{gray!20}0.781 & 0.552 & 0.215 & 0.420 & 0.422 & 0.618 & 0.461 & 0.509 \\
KADID & 0.842 & 0.718 & \cellcolor{gray!20}0.738 & 0.329 & 0.533 & 0.491 & 0.692 & 0.595 & 0.600 \\
PIPAL & 0.841 & 0.582 & 0.474 & \cellcolor{gray!20}0.525 & 0.484 & 0.478 & 0.751 & 0.587 & 0.600 \\
LIVEC & \textbf{0.900} & 0.633 & 0.650 & 0.485 & \cellcolor{gray!20}0.843 & 0.752 & 0.851 & \textbf{0.695} & 0.710 \\
KonIQ & 0.714 & 0.603 & 0.667 & 0.492 & \textbf{0.758} & \cellcolor{gray!20}0.903 & \textbf{0.860} & 0.683 & 0.682 \\
SPAQ & 0.812 & 0.672 & 0.631 & 0.471 & 0.744 & \textbf{0.782} & \cellcolor{gray!20}0.910 & 0.642 & 0.679 \\
AGIQA & 0.834 & 0.548 & 0.552 & \textbf{0.527} & 0.604 & 0.613 & 0.696 & \cellcolor{gray!20}0.848 & 0.625 \\
\textit{Mean} & \textit{0.831} & \textit{0.642} & \textit{0.602} & \textit{0.422} & \textit{0.594} & \textit{0.587} & \textit{0.745} & \textit{0.601} & \textit{0.628} \\
\cmidrule(l){1-10}
\emph{fine-tuned} & 0.906 & 0.691 & 0.697 & 0.441 & 0.723 & 0.715 & 0.858 & 0.658 & 0.711 \\
\rowcolor{gray!15}\multicolumn{10}{c}{\textbf{FGResQ}} \\
LIVE & \cellcolor{gray!20}0.977 & 0.745 & 0.690 & 0.374 & 0.549 & 0.533 & 0.737 & 0.586 & 0.602 \\
TID & 0.882 & \cellcolor{gray!20}0.805 & 0.647 & 0.333 & 0.551 & 0.534 & 0.666 & 0.597 & 0.602 \\
KADID & 0.786 & \textbf{0.824} & \cellcolor{gray!20}0.827 & 0.469 & 0.495 & 0.541 & 0.688 & 0.487 & 0.613 \\
PIPAL & 0.704 & 0.548 & 0.528 & \cellcolor{gray!20}0.416 & 0.512 & 0.553 & 0.689 & 0.568 & 0.586 \\
LIVEC & 0.893 & 0.630 & \textbf{0.717} & \textbf{0.495} & \cellcolor{gray!20}0.876 & 0.802 & \textbf{0.887} & \textbf{0.668} & 0.727 \\
KonIQ & 0.836 & 0.598 & 0.654 & 0.479 & 0.820 & \cellcolor{gray!20}0.896 & 0.880 & 0.662 & 0.704 \\
SPAQ & 0.890 & 0.670 & 0.678 & 0.456 & \textbf{0.834} & \textbf{0.811} & \cellcolor{gray!20}0.915 & 0.649 & 0.713 \\
AGIQA & \textbf{0.914} & 0.665 & 0.650 & 0.426 & 0.630 & 0.680 & 0.758 & \cellcolor{gray!20}0.848 & 0.675 \\
\textit{Mean} & \textit{0.844} & \textit{0.669} & \textit{0.652} & \textit{0.433} & \textit{0.627} & \textit{0.636} & \textit{0.758} & \textit{0.602} & \textit{0.653} \\
\cmidrule(l){1-10}
\emph{fine-tuned} & 0.835 & 0.642 & 0.623 & 0.426 & 0.570 & 0.551 & 0.705 & 0.559 & 0.614 \\
\bottomrule
\end{tabular}
\end{table}

\begin{table}[H]
\centering
\caption{\textbf{Full cross-dataset transfer at $\ell_{\text{last}}$ (b): multimodal LLMs.} Entries and marks as in Table~\ref{tab:app_transfer_a}.}
\label{tab:app_transfer_b}
\scriptsize
\setlength{\tabcolsep}{4pt}
\begin{tabular}{l*{8}{c}|c}
\toprule
Train $\downarrow$ / Test $\rightarrow$ & LIVE & TID & KADID & PIPAL & LIVEC & KonIQ & SPAQ & AGIQA & Mean \\
\midrule
\rowcolor{gray!15}\multicolumn{10}{c}{\textbf{Q-Align}} \\
LIVE & \cellcolor{gray!20}0.964 & \textbf{0.808} & 0.911 & 0.504 & 0.835 & 0.850 & 0.905 & 0.742 & 0.794 \\
TID & 0.938 & \cellcolor{gray!20}0.816 & 0.852 & 0.382 & 0.618 & 0.729 & 0.820 & 0.723 & 0.723 \\
KADID & 0.941 & 0.757 & \cellcolor{gray!20}0.939 & 0.533 & \textbf{0.862} & 0.889 & \textbf{0.931} & 0.767 & 0.811 \\
PIPAL & 0.214 & 0.522 & -0.074 & \cellcolor{gray!20}0.460 & 0.419 & -0.347 & 0.093 & -0.234 & 0.085 \\
LIVEC & \textbf{0.943} & 0.767 & 0.925 & 0.518 & \cellcolor{gray!20}0.906 & 0.861 & 0.919 & 0.764 & 0.814 \\
KonIQ & 0.937 & 0.740 & 0.882 & 0.528 & 0.851 & \cellcolor{gray!20}0.934 & 0.928 & \textbf{0.780} & 0.807 \\
SPAQ & 0.935 & 0.752 & \textbf{0.933} & \textbf{0.563} & \textbf{0.862} & \textbf{0.905} & \cellcolor{gray!20}0.941 & 0.779 & 0.818 \\
AGIQA & 0.936 & 0.686 & 0.737 & 0.498 & 0.782 & 0.747 & 0.884 & \cellcolor{gray!20}0.860 & 0.753 \\
\textit{Mean} & \textit{0.835} & \textit{0.719} & \textit{0.738} & \textit{0.504} & \textit{0.747} & \textit{0.662} & \textit{0.783} & \textit{0.617} & \textit{0.701} \\
\cmidrule(l){1-10}
\emph{fine-tuned} & 0.952 & 0.775 & 0.942 & 0.548 & 0.870 & 0.903 & 0.936 & 0.798 & 0.840 \\
\rowcolor{gray!15}\multicolumn{10}{c}{\textbf{Q-ReAlign}} \\
LIVE & \cellcolor{gray!20}0.902 & 0.747 & \textbf{0.877} & 0.316 & 0.709 & 0.690 & 0.860 & 0.651 & 0.693 \\
TID & 0.848 & \cellcolor{gray!20}0.611 & 0.809 & 0.089 & 0.650 & 0.545 & 0.699 & 0.657 & 0.614 \\
KADID & \textbf{0.915} & \textbf{0.762} & \cellcolor{gray!20}0.905 & 0.311 & 0.765 & 0.728 & 0.872 & 0.732 & 0.727 \\
PIPAL & 0.902 & 0.551 & 0.666 & \cellcolor{gray!20}0.299 & 0.638 & 0.619 & 0.829 & 0.513 & 0.674 \\
LIVEC & 0.912 & 0.669 & 0.842 & 0.520 & \cellcolor{gray!20}0.889 & 0.745 & 0.881 & 0.762 & 0.762 \\
KonIQ & 0.850 & 0.598 & 0.763 & \textbf{0.540} & 0.822 & \cellcolor{gray!20}0.904 & \textbf{0.902} & \textbf{0.771} & 0.749 \\
SPAQ & 0.837 & 0.509 & 0.753 & 0.476 & \textbf{0.824} & \textbf{0.829} & \cellcolor{gray!20}0.919 & 0.757 & 0.712 \\
AGIQA & 0.829 & 0.532 & 0.770 & 0.493 & 0.736 & 0.761 & 0.830 & \cellcolor{gray!20}0.848 & 0.707 \\
\textit{Mean} & \textit{0.870} & \textit{0.624} & \textit{0.783} & \textit{0.392} & \textit{0.735} & \textit{0.703} & \textit{0.839} & \textit{0.692} & \textit{0.705} \\
\cmidrule(l){1-10}
\emph{fine-tuned} & 0.925 & 0.677 & 0.894 & 0.428 & 0.797 & 0.768 & 0.892 & 0.770 & 0.769 \\
\rowcolor{gray!15}\multicolumn{10}{c}{\textbf{Q-Insight}} \\
LIVE & \cellcolor{gray!20}0.963 & \textbf{0.807} & \textbf{0.789} & 0.533 & 0.783 & 0.819 & 0.883 & \textbf{0.766} & 0.768 \\
TID & 0.913 & \cellcolor{gray!20}0.751 & 0.773 & 0.497 & 0.681 & 0.710 & 0.857 & 0.658 & 0.727 \\
KADID & 0.879 & 0.762 & \cellcolor{gray!20}0.882 & 0.541 & 0.667 & 0.699 & 0.820 & 0.706 & 0.725 \\
PIPAL & 0.678 & 0.516 & 0.301 & \cellcolor{gray!20}0.552 & 0.565 & 0.268 & 0.753 & 0.608 & 0.527 \\
LIVEC & \textbf{0.961} & 0.707 & 0.762 & \textbf{0.573} & \cellcolor{gray!20}0.850 & 0.841 & 0.895 & 0.756 & 0.785 \\
KonIQ & 0.946 & 0.605 & 0.733 & 0.571 & \textbf{0.824} & \cellcolor{gray!20}0.915 & \textbf{0.899} & 0.743 & 0.760 \\
SPAQ & 0.932 & 0.643 & 0.738 & 0.559 & 0.815 & \textbf{0.873} & \cellcolor{gray!20}0.917 & 0.705 & 0.752 \\
AGIQA & 0.939 & 0.585 & 0.698 & 0.490 & 0.661 & 0.783 & 0.856 & \cellcolor{gray!20}0.851 & 0.716 \\
\textit{Mean} & \textit{0.893} & \textit{0.661} & \textit{0.685} & \textit{0.538} & \textit{0.714} & \textit{0.713} & \textit{0.852} & \textit{0.706} & \textit{0.720} \\
\cmidrule(l){1-10}
\emph{fine-tuned} & 0.951 & 0.627 & 0.740 & 0.564 & 0.821 & 0.908 & 0.906 & 0.755 & 0.784 \\
\rowcolor{gray!15}\multicolumn{10}{c}{\textbf{VisualQuality-R1}} \\
LIVE & \cellcolor{gray!20}0.953 & \textbf{0.829} & 0.861 & 0.474 & 0.762 & 0.748 & 0.872 & 0.688 & 0.747 \\
TID & 0.949 & \cellcolor{gray!20}0.816 & 0.894 & 0.506 & 0.767 & 0.808 & 0.832 & 0.729 & 0.784 \\
KADID & 0.919 & 0.814 & \cellcolor{gray!20}0.923 & 0.485 & 0.768 & 0.814 & 0.841 & 0.707 & 0.764 \\
PIPAL & 0.240 & 0.274 & 0.308 & \cellcolor{gray!20}0.538 & -0.112 & 0.056 & 0.467 & 0.425 & 0.237 \\
LIVEC & \textbf{0.955} & 0.790 & 0.879 & 0.578 & \cellcolor{gray!20}0.873 & 0.847 & 0.904 & \textbf{0.758} & 0.816 \\
KonIQ & 0.923 & 0.746 & 0.875 & 0.541 & 0.851 & \cellcolor{gray!20}0.902 & \textbf{0.904} & 0.747 & 0.798 \\
SPAQ & 0.955 & 0.779 & \textbf{0.913} & \textbf{0.587} & \textbf{0.862} & \textbf{0.878} & \cellcolor{gray!20}0.921 & 0.751 & 0.818 \\
AGIQA & 0.942 & 0.712 & 0.759 & 0.470 & 0.638 & 0.762 & 0.835 & \cellcolor{gray!20}0.852 & 0.731 \\
\textit{Mean} & \textit{0.840} & \textit{0.706} & \textit{0.784} & \textit{0.520} & \textit{0.648} & \textit{0.702} & \textit{0.808} & \textit{0.686} & \textit{0.712} \\
\cmidrule(l){1-10}
\emph{fine-tuned} & 0.953 & 0.793 & 0.922 & 0.584 & 0.865 & 0.882 & 0.917 & 0.749 & 0.833 \\
\bottomrule
\end{tabular}
\end{table}

\FloatBarrier
\subsubsection{Early layer ($\ell_{\text{early}}$)}
\label{app:transfer_l33}

Transfer is weaker at $\ell_{\text{early}}$. The mean off-diagonal $\Rk_\rho$ falls from $0.667$ to $0.582$, and the
retention from $80\%$ to $74\%$. The decrease is concentrated in the single-tower encoders, which retain $57\%$-$71\%$,
and in the vision towers of Q-Insight and VisualQuality-R1, which retain $77\%$. Q-Align and Q-ReAlign, whose
$\ell_{\text{early}}$ lies in the language model, transfer as well as at $\ell_{\text{last}}$ (mean $0.727$ and $0.718$,
retention $85\%$ and $89\%$). The order of the targets is unchanged: LIVE ($0.755$) and SPAQ ($0.733$) yield the highest mean performance, while PIPAL has the lowest ($0.362$). The mean transfer does not exceed the fine-tuned head for any of the 62
encoder-target results with a head.

\begin{table}[H]
\centering
\caption{\textbf{Full cross-dataset transfer at $\ell_{\text{early}}$ (a): classic deep neural networks and CLIP-based encoders.} Entries, marks and the \emph{fine-tuned} row as in Table~\ref{tab:app_transfer_a}, with every rank-axis fit and evaluated at $\ell_{\text{early}}$. \emph{fine-tuned} does not depend on the layer and is repeated for reference.}
\label{tab:app_transfer_l33_a}
\scriptsize
\setlength{\tabcolsep}{4pt}
\begin{tabular}{l*{8}{c}|c}
\toprule
Train $\downarrow$ / Test $\rightarrow$ & LIVE & TID & KADID & PIPAL & LIVEC & KonIQ & SPAQ & AGIQA & Mean \\
\midrule
\rowcolor{gray!15}\multicolumn{10}{c}{\textbf{ARNIQA}} \\
LIVE & \cellcolor{gray!20}0.930 & 0.528 & 0.436 & 0.245 & 0.420 & 0.408 & 0.627 & 0.483 & 0.450 \\
TID & 0.765 & \cellcolor{gray!20}0.606 & \textbf{0.510} & 0.155 & 0.168 & 0.214 & 0.306 & 0.336 & 0.351 \\
KADID & \textbf{0.816} & \textbf{0.685} & \cellcolor{gray!20}0.820 & 0.285 & 0.421 & 0.447 & 0.617 & 0.458 & 0.532 \\
PIPAL & 0.612 & 0.361 & 0.323 & \cellcolor{gray!20}0.272 & 0.285 & 0.337 & 0.588 & 0.360 & 0.409 \\
LIVEC & 0.155 & 0.268 & 0.282 & 0.206 & \cellcolor{gray!20}0.639 & 0.539 & \textbf{0.809} & 0.483 & 0.392 \\
KonIQ & 0.503 & 0.335 & 0.382 & \textbf{0.386} & 0.563 & \cellcolor{gray!20}0.819 & 0.789 & \textbf{0.592} & 0.507 \\
SPAQ & -0.033 & 0.112 & 0.152 & 0.265 & \textbf{0.655} & \textbf{0.666} & \cellcolor{gray!20}0.895 & 0.477 & 0.328 \\
AGIQA & 0.770 & 0.468 & 0.417 & 0.105 & 0.207 & 0.387 & 0.562 & \cellcolor{gray!20}0.777 & 0.416 \\
\textit{Mean} & \textit{0.512} & \textit{0.394} & \textit{0.358} & \textit{0.235} & \textit{0.388} & \textit{0.428} & \textit{0.614} & \textit{0.455} & \textit{0.423} \\
\cmidrule(l){1-10}
\emph{fine-tuned} & 0.980 & 0.913 & 0.937 & n/a & 0.817 & 0.795 & 0.891 & n/a & 0.889 \\
\rowcolor{gray!15}\multicolumn{10}{c}{\textbf{LIQE}} \\
LIVE & \cellcolor{gray!20}0.953 & 0.647 & \textbf{0.608} & 0.286 & 0.498 & 0.585 & 0.656 & 0.626 & 0.558 \\
TID & 0.652 & \cellcolor{gray!20}0.583 & 0.467 & 0.172 & 0.350 & 0.279 & 0.467 & 0.392 & 0.397 \\
KADID & 0.820 & \textbf{0.738} & \cellcolor{gray!20}0.806 & 0.314 & 0.416 & 0.470 & 0.692 & 0.569 & 0.574 \\
PIPAL & 0.800 & 0.505 & 0.500 & \cellcolor{gray!20}0.442 & 0.538 & 0.499 & 0.714 & 0.504 & 0.580 \\
LIVEC & \textbf{0.829} & 0.430 & 0.493 & 0.366 & \cellcolor{gray!20}0.795 & 0.675 & \textbf{0.851} & 0.599 & 0.606 \\
KonIQ & 0.696 & 0.370 & 0.482 & 0.377 & 0.741 & \cellcolor{gray!20}0.882 & 0.840 & \textbf{0.639} & 0.592 \\
SPAQ & 0.608 & 0.411 & 0.408 & 0.331 & \textbf{0.771} & \textbf{0.756} & \cellcolor{gray!20}0.908 & 0.568 & 0.550 \\
AGIQA & 0.710 & 0.456 & 0.459 & \textbf{0.452} & 0.482 & 0.589 & 0.672 & \cellcolor{gray!20}0.824 & 0.546 \\
\textit{Mean} & \textit{0.731} & \textit{0.508} & \textit{0.488} & \textit{0.328} & \textit{0.542} & \textit{0.551} & \textit{0.699} & \textit{0.557} & \textit{0.550} \\
\cmidrule(l){1-10}
\emph{fine-tuned} & 0.987 & 0.807 & 0.963 & 0.486 & 0.927 & 0.852 & 0.884 & 0.708 & 0.827 \\
\rowcolor{gray!15}\multicolumn{10}{c}{\textbf{QualiCLIP}} \\
LIVE & \cellcolor{gray!20}0.896 & 0.530 & 0.320 & 0.219 & 0.350 & 0.322 & 0.554 & 0.407 & 0.386 \\
TID & \textbf{0.857} & \cellcolor{gray!20}0.678 & \textbf{0.471} & 0.136 & 0.258 & 0.165 & 0.363 & 0.291 & 0.363 \\
KADID & 0.822 & 0.552 & \cellcolor{gray!20}0.823 & 0.276 & 0.324 & 0.189 & 0.565 & 0.475 & 0.457 \\
PIPAL & 0.713 & \textbf{0.559} & 0.463 & \cellcolor{gray!20}0.383 & 0.465 & 0.462 & 0.641 & 0.477 & 0.540 \\
LIVEC & 0.495 & 0.319 & 0.272 & \textbf{0.293} & \cellcolor{gray!20}0.661 & 0.585 & \textbf{0.821} & 0.486 & 0.467 \\
KonIQ & 0.050 & 0.171 & 0.171 & 0.264 & 0.611 & \cellcolor{gray!20}0.819 & 0.790 & \textbf{0.584} & 0.377 \\
SPAQ & 0.245 & 0.296 & 0.213 & 0.248 & \textbf{0.671} & \textbf{0.658} & \cellcolor{gray!20}0.896 & 0.480 & 0.402 \\
AGIQA & 0.516 & 0.396 & 0.299 & 0.276 & 0.290 & 0.329 & 0.579 & \cellcolor{gray!20}0.776 & 0.384 \\
\textit{Mean} & \textit{0.528} & \textit{0.403} & \textit{0.316} & \textit{0.245} & \textit{0.424} & \textit{0.387} & \textit{0.616} & \textit{0.457} & \textit{0.422} \\
\cmidrule(l){1-10}
\emph{fine-tuned} & 0.906 & 0.691 & 0.697 & 0.441 & 0.723 & 0.715 & 0.858 & 0.658 & 0.711 \\
\rowcolor{gray!15}\multicolumn{10}{c}{\textbf{FGResQ}} \\
LIVE & \cellcolor{gray!20}0.962 & 0.664 & \textbf{0.588} & 0.395 & 0.479 & 0.497 & 0.708 & 0.601 & 0.562 \\
TID & 0.720 & \cellcolor{gray!20}0.563 & 0.552 & 0.267 & 0.203 & 0.338 & 0.466 & 0.467 & 0.430 \\
KADID & 0.823 & \textbf{0.794} & \cellcolor{gray!20}0.824 & 0.277 & 0.407 & 0.567 & 0.708 & 0.563 & 0.591 \\
PIPAL & 0.665 & 0.522 & 0.516 & \cellcolor{gray!20}0.482 & 0.308 & 0.315 & 0.556 & 0.387 & 0.467 \\
LIVEC & 0.722 & 0.492 & 0.545 & 0.372 & \cellcolor{gray!20}0.783 & 0.690 & 0.859 & 0.587 & 0.610 \\
KonIQ & 0.757 & 0.453 & 0.563 & 0.346 & \textbf{0.769} & \cellcolor{gray!20}0.882 & \textbf{0.865} & \textbf{0.643} & 0.628 \\
SPAQ & 0.762 & 0.476 & 0.472 & 0.296 & 0.740 & \textbf{0.762} & \cellcolor{gray!20}0.907 & 0.588 & 0.585 \\
AGIQA & \textbf{0.829} & 0.456 & 0.493 & \textbf{0.403} & 0.487 & 0.621 & 0.760 & \cellcolor{gray!20}0.828 & 0.579 \\
\textit{Mean} & \textit{0.754} & \textit{0.551} & \textit{0.533} & \textit{0.337} & \textit{0.485} & \textit{0.541} & \textit{0.703} & \textit{0.548} & \textit{0.556} \\
\cmidrule(l){1-10}
\emph{fine-tuned} & 0.835 & 0.642 & 0.623 & 0.426 & 0.570 & 0.551 & 0.705 & 0.559 & 0.614 \\
\bottomrule
\end{tabular}
\end{table}

\begin{table}[H]
\centering
\caption{\textbf{Full cross-dataset transfer at $\ell_{\text{early}}$ (b): multimodal LLMs.} Entries, marks and the \emph{fine-tuned} row as in Table~\ref{tab:app_transfer_a}, with every rank-axis fit and evaluated at $\ell_{\text{early}}$. \emph{fine-tuned} does not depend on the layer and is repeated for reference.}
\label{tab:app_transfer_l33_b}
\scriptsize
\setlength{\tabcolsep}{4pt}
\begin{tabular}{l*{8}{c}|c}
\toprule
Train $\downarrow$ / Test $\rightarrow$ & LIVE & TID & KADID & PIPAL & LIVEC & KonIQ & SPAQ & AGIQA & Mean \\
\midrule
\rowcolor{gray!15}\multicolumn{10}{c}{\textbf{Q-Align}} \\
LIVE & \cellcolor{gray!20}0.969 & \textbf{0.784} & 0.863 & 0.454 & 0.736 & 0.820 & 0.870 & 0.656 & 0.740 \\
TID & 0.912 & \cellcolor{gray!20}0.807 & 0.842 & 0.409 & 0.632 & 0.676 & 0.827 & 0.656 & 0.708 \\
KADID & 0.925 & 0.738 & \cellcolor{gray!20}0.934 & 0.518 & 0.820 & 0.868 & 0.919 & 0.705 & 0.785 \\
PIPAL & 0.671 & 0.485 & 0.482 & \cellcolor{gray!20}0.491 & 0.451 & 0.257 & 0.461 & 0.189 & 0.428 \\
LIVEC & 0.927 & 0.747 & 0.907 & 0.514 & \cellcolor{gray!20}0.903 & 0.819 & 0.906 & 0.719 & 0.791 \\
KonIQ & 0.932 & 0.721 & 0.882 & 0.514 & 0.849 & \cellcolor{gray!20}0.935 & \textbf{0.923} & \textbf{0.769} & 0.799 \\
SPAQ & \textbf{0.935} & 0.729 & \textbf{0.918} & 0.528 & \textbf{0.856} & \textbf{0.900} & \cellcolor{gray!20}0.939 & 0.766 & 0.805 \\
AGIQA & 0.928 & 0.652 & 0.777 & \textbf{0.550} & 0.778 & 0.760 & 0.890 & \cellcolor{gray!20}0.873 & 0.762 \\
\textit{Mean} & \textit{0.890} & \textit{0.694} & \textit{0.810} & \textit{0.498} & \textit{0.731} & \textit{0.729} & \textit{0.828} & \textit{0.637} & \textit{0.727} \\
\cmidrule(l){1-10}
\emph{fine-tuned} & 0.952 & 0.775 & 0.942 & 0.548 & 0.870 & 0.903 & 0.936 & 0.798 & 0.840 \\
\rowcolor{gray!15}\multicolumn{10}{c}{\textbf{Q-ReAlign}} \\
LIVE & \cellcolor{gray!20}0.946 & \textbf{0.735} & \textbf{0.898} & 0.405 & 0.761 & 0.768 & 0.887 & 0.712 & 0.738 \\
TID & 0.933 & \cellcolor{gray!20}0.710 & 0.838 & 0.167 & 0.602 & 0.611 & 0.750 & 0.697 & 0.657 \\
KADID & \textbf{0.939} & 0.689 & \cellcolor{gray!20}0.885 & 0.305 & 0.710 & 0.688 & 0.848 & 0.723 & 0.700 \\
PIPAL & 0.869 & 0.608 & 0.654 & \cellcolor{gray!20}0.348 & 0.552 & 0.580 & 0.821 & 0.620 & 0.672 \\
LIVEC & 0.906 & 0.684 & 0.879 & 0.520 & \cellcolor{gray!20}0.872 & 0.783 & 0.887 & 0.744 & 0.772 \\
KonIQ & 0.866 & 0.582 & 0.801 & \textbf{0.529} & 0.820 & \cellcolor{gray!20}0.906 & \textbf{0.901} & \textbf{0.768} & 0.752 \\
SPAQ & 0.909 & 0.514 & 0.768 & 0.483 & \textbf{0.832} & \textbf{0.810} & \cellcolor{gray!20}0.922 & 0.683 & 0.714 \\
AGIQA & 0.907 & 0.590 & 0.827 & 0.503 & 0.715 & 0.759 & 0.842 & \cellcolor{gray!20}0.847 & 0.735 \\
\textit{Mean} & \textit{0.904} & \textit{0.629} & \textit{0.809} & \textit{0.416} & \textit{0.713} & \textit{0.714} & \textit{0.848} & \textit{0.707} & \textit{0.718} \\
\cmidrule(l){1-10}
\emph{fine-tuned} & 0.925 & 0.677 & 0.894 & 0.428 & 0.797 & 0.768 & 0.892 & 0.770 & 0.769 \\
\rowcolor{gray!15}\multicolumn{10}{c}{\textbf{Q-Insight} \;\textit{\footnotesize($\ell_{\text{early}}$ = ViT blk 15)}} \\
LIVE & \cellcolor{gray!20}0.961 & 0.617 & 0.538 & \textbf{0.531} & 0.603 & 0.624 & 0.777 & 0.636 & 0.618 \\
TID & 0.890 & \cellcolor{gray!20}0.723 & \textbf{0.638} & 0.208 & 0.420 & 0.386 & 0.573 & 0.551 & 0.524 \\
KADID & 0.909 & \textbf{0.633} & \cellcolor{gray!20}0.766 & 0.316 & 0.616 & 0.608 & 0.800 & 0.570 & 0.636 \\
PIPAL & 0.886 & 0.581 & 0.570 & \cellcolor{gray!20}0.558 & 0.591 & 0.575 & 0.775 & 0.565 & 0.649 \\
LIVEC & 0.829 & 0.455 & 0.559 & 0.473 & \cellcolor{gray!20}0.812 & 0.776 & 0.875 & 0.647 & 0.659 \\
KonIQ & 0.868 & 0.472 & 0.619 & 0.486 & \textbf{0.805} & \cellcolor{gray!20}0.921 & \textbf{0.890} & \textbf{0.684} & 0.689 \\
SPAQ & 0.720 & 0.423 & 0.544 & 0.378 & 0.802 & \textbf{0.799} & \cellcolor{gray!20}0.920 & 0.599 & 0.609 \\
AGIQA & \textbf{0.914} & 0.487 & 0.583 & 0.526 & 0.637 & 0.680 & 0.758 & \cellcolor{gray!20}0.852 & 0.655 \\
\textit{Mean} & \textit{0.859} & \textit{0.524} & \textit{0.579} & \textit{0.417} & \textit{0.639} & \textit{0.636} & \textit{0.778} & \textit{0.607} & \textit{0.630} \\
\cmidrule(l){1-10}
\emph{fine-tuned} & 0.951 & 0.627 & 0.740 & 0.564 & 0.821 & 0.908 & 0.906 & 0.755 & 0.784 \\
\rowcolor{gray!15}\multicolumn{10}{c}{\textbf{VisualQuality-R1} \;\textit{\footnotesize($\ell_{\text{early}}$ = ViT blk 15)}} \\
LIVE & \cellcolor{gray!20}0.956 & 0.610 & 0.541 & \textbf{0.534} & 0.608 & 0.616 & 0.772 & 0.626 & 0.615 \\
TID & 0.893 & \cellcolor{gray!20}0.722 & \textbf{0.642} & 0.223 & 0.428 & 0.395 & 0.575 & 0.553 & 0.530 \\
KADID & 0.910 & \textbf{0.651} & \cellcolor{gray!20}0.773 & 0.305 & 0.619 & 0.605 & 0.798 & 0.565 & 0.636 \\
PIPAL & 0.878 & 0.579 & 0.567 & \cellcolor{gray!20}0.564 & 0.584 & 0.567 & 0.773 & 0.551 & 0.643 \\
LIVEC & 0.824 & 0.466 & 0.589 & 0.499 & \cellcolor{gray!20}0.809 & 0.742 & 0.867 & 0.668 & 0.665 \\
KonIQ & 0.869 & 0.477 & 0.622 & 0.484 & \textbf{0.804} & \cellcolor{gray!20}0.920 & \textbf{0.889} & \textbf{0.684} & 0.690 \\
SPAQ & 0.718 & 0.430 & 0.553 & 0.380 & 0.802 & \textbf{0.798} & \cellcolor{gray!20}0.920 & 0.601 & 0.612 \\
AGIQA & \textbf{0.912} & 0.493 & 0.585 & 0.526 & 0.633 & 0.674 & 0.756 & \cellcolor{gray!20}0.850 & 0.654 \\
\textit{Mean} & \textit{0.858} & \textit{0.529} & \textit{0.585} & \textit{0.421} & \textit{0.640} & \textit{0.628} & \textit{0.776} & \textit{0.607} & \textit{0.631} \\
\cmidrule(l){1-10}
\emph{fine-tuned} & 0.953 & 0.793 & 0.922 & 0.584 & 0.865 & 0.882 & 0.917 & 0.749 & 0.833 \\
\bottomrule
\end{tabular}
\end{table}

\FloatBarrier
\subsubsection{Middle layer ($\ell_{\text{mid}}$)}
\label{app:transfer_l66}

Transfer at $\ell_{\text{mid}}$ is close to $\ell_{\text{last}}$, with a mean off-diagonal $\Rk_\rho$ of $0.645$ and a
retention of $80\%$. The multimodal LLMs retain $84\%$-$89\%$, and VisualQuality-R1 transfers better than at
$\ell_{\text{last}}$ ($0.732$ vs.\ $0.712$). ARNIQA also improves ($0.528$ vs.\ $0.484$), while LIQE, QualiCLIP and
FGResQ remain below their $\ell_{\text{last}}$ values. A foreign axis beats the target's own axis in 41 of the 448
off-diagonal entries, 27 with PIPAL as target and 13 with TID2013. The mean transfer exceeds the fine-tuned head in 4
of the 62 encoder-target results.

\begin{table}[H]
\centering
\caption{\textbf{Full cross-dataset transfer at $\ell_{\text{mid}}$ (a): classic deep neural networks and CLIP-based encoders.} Entries, marks and the \emph{fine-tuned} row as in Table~\ref{tab:app_transfer_a}, with every rank-axis fit and evaluated at $\ell_{\text{mid}}$. \emph{fine-tuned} does not depend on the layer and is repeated for reference.}
\label{tab:app_transfer_l66_a}
\scriptsize
\setlength{\tabcolsep}{4pt}
\begin{tabular}{l*{8}{c}|c}
\toprule
Train $\downarrow$ / Test $\rightarrow$ & LIVE & TID & KADID & PIPAL & LIVEC & KonIQ & SPAQ & AGIQA & Mean \\
\midrule
\rowcolor{gray!15}\multicolumn{10}{c}{\textbf{ARNIQA}} \\
LIVE & \cellcolor{gray!20}0.977 & 0.616 & \textbf{0.572} & 0.363 & 0.581 & 0.600 & 0.795 & 0.557 & 0.583 \\
TID & \textbf{0.922} & \cellcolor{gray!20}0.716 & 0.502 & 0.134 & 0.292 & 0.307 & 0.532 & 0.401 & 0.441 \\
KADID & 0.900 & \textbf{0.808} & \cellcolor{gray!20}0.827 & 0.353 & 0.519 & 0.505 & 0.730 & 0.508 & 0.618 \\
PIPAL & 0.801 & 0.408 & 0.495 & \cellcolor{gray!20}0.421 & 0.435 & 0.605 & 0.716 & 0.473 & 0.562 \\
LIVEC & 0.468 & 0.435 & 0.404 & 0.322 & \cellcolor{gray!20}0.708 & 0.679 & \textbf{0.852} & 0.546 & 0.529 \\
KonIQ & 0.569 & 0.341 & 0.384 & \textbf{0.450} & 0.646 & \cellcolor{gray!20}0.878 & 0.843 & \textbf{0.604} & 0.548 \\
SPAQ & 0.204 & 0.300 & 0.262 & 0.292 & \textbf{0.719} & \textbf{0.744} & \cellcolor{gray!20}0.906 & 0.483 & 0.429 \\
AGIQA & 0.686 & 0.400 & 0.438 & 0.315 & 0.410 & 0.601 & 0.726 & \cellcolor{gray!20}0.807 & 0.511 \\
\textit{Mean} & \textit{0.650} & \textit{0.473} & \textit{0.437} & \textit{0.318} & \textit{0.515} & \textit{0.577} & \textit{0.742} & \textit{0.510} & \textit{0.528} \\
\cmidrule(l){1-10}
\emph{fine-tuned} & 0.980 & 0.913 & 0.937 & n/a & 0.817 & 0.795 & 0.891 & n/a & 0.889 \\
\rowcolor{gray!15}\multicolumn{10}{c}{\textbf{LIQE}} \\
LIVE & \cellcolor{gray!20}0.963 & 0.699 & 0.666 & 0.341 & 0.669 & 0.672 & 0.806 & 0.598 & 0.636 \\
TID & 0.809 & \cellcolor{gray!20}0.688 & 0.540 & 0.238 & 0.411 & 0.351 & 0.539 & 0.481 & 0.481 \\
KADID & 0.923 & \textbf{0.823} & \cellcolor{gray!20}0.834 & 0.313 & 0.657 & 0.578 & 0.741 & 0.605 & 0.663 \\
PIPAL & 0.902 & 0.509 & 0.531 & \cellcolor{gray!20}0.452 & 0.536 & 0.526 & 0.701 & 0.539 & 0.606 \\
LIVEC & \textbf{0.948} & 0.488 & 0.628 & \textbf{0.508} & \cellcolor{gray!20}0.869 & 0.768 & 0.872 & 0.652 & 0.695 \\
KonIQ & 0.941 & 0.535 & \textbf{0.710} & 0.472 & \textbf{0.845} & \cellcolor{gray!20}0.903 & \textbf{0.875} & \textbf{0.658} & 0.719 \\
SPAQ & 0.898 & 0.481 & 0.615 & 0.437 & 0.839 & \textbf{0.789} & \cellcolor{gray!20}0.911 & 0.649 & 0.673 \\
AGIQA & 0.924 & 0.564 & 0.556 & 0.461 & 0.600 & 0.619 & 0.704 & \cellcolor{gray!20}0.838 & 0.633 \\
\textit{Mean} & \textit{0.906} & \textit{0.585} & \textit{0.607} & \textit{0.396} & \textit{0.651} & \textit{0.615} & \textit{0.748} & \textit{0.597} & \textit{0.638} \\
\cmidrule(l){1-10}
\emph{fine-tuned} & 0.987 & 0.807 & 0.963 & 0.486 & 0.927 & 0.852 & 0.884 & 0.708 & 0.827 \\
\rowcolor{gray!15}\multicolumn{10}{c}{\textbf{QualiCLIP}} \\
LIVE & \cellcolor{gray!20}0.954 & 0.598 & 0.499 & 0.411 & 0.465 & 0.491 & 0.698 & 0.513 & 0.525 \\
TID & \textbf{0.869} & \cellcolor{gray!20}0.663 & \textbf{0.523} & 0.325 & 0.381 & 0.326 & 0.584 & 0.411 & 0.488 \\
KADID & 0.775 & \textbf{0.716} & \cellcolor{gray!20}0.781 & 0.250 & 0.472 & 0.498 & 0.678 & 0.563 & 0.565 \\
PIPAL & 0.799 & 0.553 & 0.518 & \cellcolor{gray!20}0.414 & 0.482 & 0.530 & 0.743 & 0.528 & 0.593 \\
LIVEC & 0.423 & 0.389 & 0.329 & 0.350 & \cellcolor{gray!20}0.743 & 0.713 & \textbf{0.853} & 0.567 & 0.518 \\
KonIQ & 0.697 & 0.406 & 0.496 & 0.425 & 0.717 & \cellcolor{gray!20}0.891 & 0.850 & \textbf{0.634} & 0.604 \\
SPAQ & 0.528 & 0.440 & 0.392 & 0.327 & \textbf{0.732} & \textbf{0.763} & \cellcolor{gray!20}0.914 & 0.580 & 0.537 \\
AGIQA & 0.828 & 0.507 & 0.454 & \textbf{0.513} & 0.499 & 0.606 & 0.762 & \cellcolor{gray!20}0.825 & 0.595 \\
\textit{Mean} & \textit{0.703} & \textit{0.516} & \textit{0.459} & \textit{0.371} & \textit{0.535} & \textit{0.561} & \textit{0.738} & \textit{0.542} & \textit{0.553} \\
\cmidrule(l){1-10}
\emph{fine-tuned} & 0.906 & 0.691 & 0.697 & 0.441 & 0.723 & 0.715 & 0.858 & 0.658 & 0.711 \\
\rowcolor{gray!15}\multicolumn{10}{c}{\textbf{FGResQ}} \\
LIVE & \cellcolor{gray!20}0.887 & 0.692 & 0.616 & 0.335 & 0.477 & 0.499 & 0.708 & 0.490 & 0.545 \\
TID & 0.728 & \cellcolor{gray!20}0.643 & 0.479 & 0.200 & 0.414 & 0.289 & 0.637 & 0.451 & 0.457 \\
KADID & 0.772 & \textbf{0.694} & \cellcolor{gray!20}0.682 & 0.244 & 0.530 & 0.519 & 0.656 & 0.530 & 0.564 \\
PIPAL & 0.810 & 0.528 & 0.468 & \cellcolor{gray!20}0.438 & 0.499 & 0.404 & 0.718 & 0.631 & 0.580 \\
LIVEC & 0.757 & 0.571 & 0.601 & 0.419 & \cellcolor{gray!20}0.821 & 0.694 & 0.860 & 0.644 & 0.649 \\
KonIQ & 0.800 & 0.593 & \textbf{0.641} & \textbf{0.486} & \textbf{0.789} & \cellcolor{gray!20}0.865 & \textbf{0.869} & \textbf{0.659} & 0.691 \\
SPAQ & 0.776 & 0.507 & 0.501 & 0.396 & 0.781 & \textbf{0.731} & \cellcolor{gray!20}0.904 & 0.586 & 0.611 \\
AGIQA & \textbf{0.882} & 0.591 & 0.512 & 0.483 & 0.554 & 0.602 & 0.693 & \cellcolor{gray!20}0.837 & 0.617 \\
\textit{Mean} & \textit{0.790} & \textit{0.596} & \textit{0.545} & \textit{0.366} & \textit{0.578} & \textit{0.534} & \textit{0.734} & \textit{0.570} & \textit{0.589} \\
\cmidrule(l){1-10}
\emph{fine-tuned} & 0.835 & 0.642 & 0.623 & 0.426 & 0.570 & 0.551 & 0.705 & 0.559 & 0.614 \\
\bottomrule
\end{tabular}
\end{table}

\begin{table}[H]
\centering
\caption{\textbf{Full cross-dataset transfer at $\ell_{\text{mid}}$ (b): multimodal LLMs.} Entries, marks and the \emph{fine-tuned} row as in Table~\ref{tab:app_transfer_a}, with every rank-axis fit and evaluated at $\ell_{\text{mid}}$. \emph{fine-tuned} does not depend on the layer and is repeated for reference.}
\label{tab:app_transfer_l66_b}
\scriptsize
\setlength{\tabcolsep}{4pt}
\begin{tabular}{l*{8}{c}|c}
\toprule
Train $\downarrow$ / Test $\rightarrow$ & LIVE & TID & KADID & PIPAL & LIVEC & KonIQ & SPAQ & AGIQA & Mean \\
\midrule
\rowcolor{gray!15}\multicolumn{10}{c}{\textbf{Q-Align}} \\
LIVE & \cellcolor{gray!20}0.967 & \textbf{0.816} & 0.903 & 0.493 & 0.828 & 0.837 & 0.904 & 0.681 & 0.780 \\
TID & 0.935 & \cellcolor{gray!20}0.799 & 0.885 & 0.430 & 0.634 & 0.714 & 0.829 & 0.748 & 0.739 \\
KADID & 0.937 & 0.765 & \cellcolor{gray!20}0.938 & 0.525 & 0.857 & 0.885 & \textbf{0.929} & 0.755 & 0.807 \\
PIPAL & 0.018 & 0.571 & 0.240 & \cellcolor{gray!20}0.466 & 0.312 & -0.195 & 0.165 & 0.146 & 0.180 \\
LIVEC & 0.933 & 0.752 & 0.918 & 0.531 & \cellcolor{gray!20}0.904 & 0.853 & 0.918 & 0.747 & 0.807 \\
KonIQ & 0.937 & 0.736 & 0.885 & 0.533 & 0.855 & \cellcolor{gray!20}0.935 & 0.926 & 0.769 & 0.806 \\
SPAQ & \textbf{0.939} & 0.752 & \textbf{0.934} & \textbf{0.564} & \textbf{0.867} & \textbf{0.904} & \cellcolor{gray!20}0.941 & \textbf{0.771} & 0.819 \\
AGIQA & 0.935 & 0.668 & 0.779 & 0.479 & 0.797 & 0.735 & 0.880 & \cellcolor{gray!20}0.863 & 0.753 \\
\textit{Mean} & \textit{0.805} & \textit{0.723} & \textit{0.792} & \textit{0.508} & \textit{0.736} & \textit{0.676} & \textit{0.793} & \textit{0.660} & \textit{0.711} \\
\cmidrule(l){1-10}
\emph{fine-tuned} & 0.952 & 0.775 & 0.942 & 0.548 & 0.870 & 0.903 & 0.936 & 0.798 & 0.840 \\
\rowcolor{gray!15}\multicolumn{10}{c}{\textbf{Q-ReAlign}} \\
LIVE & \cellcolor{gray!20}0.918 & \textbf{0.770} & \textbf{0.872} & 0.278 & 0.714 & 0.728 & 0.867 & 0.677 & 0.701 \\
TID & 0.867 & \cellcolor{gray!20}0.615 & 0.801 & 0.072 & 0.611 & 0.523 & 0.691 & 0.612 & 0.597 \\
KADID & 0.892 & 0.730 & \cellcolor{gray!20}0.880 & 0.317 & 0.716 & 0.658 & 0.857 & 0.714 & 0.698 \\
PIPAL & 0.819 & 0.434 & 0.495 & \cellcolor{gray!20}0.288 & 0.599 & 0.405 & 0.757 & 0.524 & 0.576 \\
LIVEC & \textbf{0.913} & 0.660 & 0.863 & 0.522 & \cellcolor{gray!20}0.885 & 0.760 & 0.885 & 0.740 & 0.763 \\
KonIQ & 0.867 & 0.620 & 0.769 & \textbf{0.527} & \textbf{0.823} & \cellcolor{gray!20}0.905 & \textbf{0.903} & \textbf{0.772} & 0.754 \\
SPAQ & 0.900 & 0.558 & 0.831 & 0.489 & 0.819 & \textbf{0.823} & \cellcolor{gray!20}0.921 & 0.746 & 0.738 \\
AGIQA & 0.889 & 0.533 & 0.825 & 0.507 & 0.727 & 0.772 & 0.844 & \cellcolor{gray!20}0.850 & 0.728 \\
\textit{Mean} & \textit{0.878} & \textit{0.615} & \textit{0.779} & \textit{0.387} & \textit{0.715} & \textit{0.667} & \textit{0.829} & \textit{0.684} & \textit{0.694} \\
\cmidrule(l){1-10}
\emph{fine-tuned} & 0.925 & 0.677 & 0.894 & 0.428 & 0.797 & 0.768 & 0.892 & 0.770 & 0.769 \\
\rowcolor{gray!15}\multicolumn{10}{c}{\textbf{Q-Insight} \;\textit{\footnotesize($\ell_{\text{mid}}$ = LLM layer 21)}} \\
LIVE & \cellcolor{gray!20}0.963 & \textbf{0.791} & \textbf{0.792} & 0.516 & 0.794 & 0.836 & 0.890 & \textbf{0.762} & 0.769 \\
TID & 0.925 & \cellcolor{gray!20}0.746 & 0.760 & 0.466 & 0.628 & 0.692 & 0.847 & 0.664 & 0.712 \\
KADID & 0.878 & 0.737 & \cellcolor{gray!20}0.894 & 0.558 & 0.634 & 0.680 & 0.808 & 0.676 & 0.710 \\
PIPAL & 0.822 & 0.608 & 0.315 & \cellcolor{gray!20}0.523 & 0.365 & 0.256 & 0.748 & 0.591 & 0.529 \\
LIVEC & \textbf{0.956} & 0.708 & 0.774 & 0.567 & \cellcolor{gray!20}0.859 & 0.852 & 0.896 & 0.752 & 0.786 \\
KonIQ & 0.942 & 0.598 & 0.734 & \textbf{0.571} & \textbf{0.825} & \cellcolor{gray!20}0.918 & \textbf{0.901} & 0.744 & 0.759 \\
SPAQ & 0.950 & 0.637 & 0.750 & 0.563 & 0.815 & \textbf{0.888} & \cellcolor{gray!20}0.918 & 0.718 & 0.760 \\
AGIQA & 0.903 & 0.585 & 0.611 & 0.474 & 0.535 & 0.717 & 0.855 & \cellcolor{gray!20}0.862 & 0.669 \\
\textit{Mean} & \textit{0.911} & \textit{0.666} & \textit{0.677} & \textit{0.531} & \textit{0.657} & \textit{0.703} & \textit{0.849} & \textit{0.701} & \textit{0.712} \\
\cmidrule(l){1-10}
\emph{fine-tuned} & 0.951 & 0.627 & 0.740 & 0.564 & 0.821 & 0.908 & 0.906 & 0.755 & 0.784 \\
\rowcolor{gray!15}\multicolumn{10}{c}{\textbf{VisualQuality-R1} \;\textit{\footnotesize($\ell_{\text{mid}}$ = LLM layer 21)}} \\
LIVE & \cellcolor{gray!20}0.958 & \textbf{0.836} & 0.846 & 0.532 & 0.809 & 0.815 & 0.878 & 0.732 & 0.778 \\
TID & 0.949 & \cellcolor{gray!20}0.804 & 0.886 & 0.501 & 0.750 & 0.789 & 0.839 & 0.723 & 0.777 \\
KADID & 0.913 & 0.777 & \cellcolor{gray!20}0.919 & 0.479 & 0.681 & 0.751 & 0.818 & 0.722 & 0.735 \\
PIPAL & 0.769 & 0.353 & 0.333 & \cellcolor{gray!20}0.510 & 0.367 & 0.062 & 0.693 & 0.536 & 0.445 \\
LIVEC & \textbf{0.955} & 0.785 & 0.894 & \textbf{0.592} & \cellcolor{gray!20}0.879 & 0.852 & \textbf{0.907} & \textbf{0.770} & 0.822 \\
KonIQ & 0.914 & 0.711 & 0.864 & 0.529 & 0.850 & \cellcolor{gray!20}0.908 & 0.903 & 0.731 & 0.786 \\
SPAQ & 0.946 & 0.770 & \textbf{0.897} & 0.580 & \textbf{0.856} & \textbf{0.869} & \cellcolor{gray!20}0.922 & 0.736 & 0.808 \\
AGIQA & 0.940 & 0.660 & 0.688 & 0.467 & 0.660 & 0.708 & 0.844 & \cellcolor{gray!20}0.862 & 0.710 \\
\textit{Mean} & \textit{0.912} & \textit{0.699} & \textit{0.773} & \textit{0.526} & \textit{0.710} & \textit{0.692} & \textit{0.840} & \textit{0.707} & \textit{0.732} \\
\cmidrule(l){1-10}
\emph{fine-tuned} & 0.953 & 0.793 & 0.922 & 0.584 & 0.865 & 0.882 & 0.917 & 0.749 & 0.833 \\
\bottomrule
\end{tabular}
\end{table}

\FloatBarrier
\subsubsection{Agreement and transfer}
\label{app:agreement}

Table~\ref{tab:agreement} gives the correlations behind Section~\ref{sec:res_agreement} and
Figure~\ref{fig:agreement}, within each representation, pooled after centring and pooled without centring.

\begin{table}[H]
\centering
\caption{\textbf{What explains cross-dataset transfer?} Correlation of the transfer rankability
$\mathcal{R}_r(a\!\to\!b)$ with three quantities over 27 shared-space representations $\times$ 56 ordered dataset pairs
(1{,}512 pairs). \emph{Per-rep.}: Spearman correlation within each representation (median and range over 27).
\emph{Pooled}: all variables centred within each representation. \emph{Raw}: pooled without centring. Product-model fit
$\mathcal{R}_r(a\!\to\!b)\approx c_\Sigma\,\mathcal{R}_r(b,b)$: $R^2=0.848$, slope $0.77$, intercept $+0.20$,
MAE $0.067$.}
\label{tab:agreement}
\scriptsize
\setlength{\tabcolsep}{4pt}
\begin{tabular}{lccccc}
\toprule
 & \multicolumn{2}{c}{Per-rep.\ Spearman} & \multicolumn{2}{c}{Pooled (centred)} & Raw \\
\cmidrule(lr){2-3}\cmidrule(lr){4-5}
Quantity & median & range & Spearman & Pearson & Spearman \\
\midrule
Raw angle $\theta_{ab}$ & $-0.563$ & $[-0.77, -0.27]$ & $-0.538$ & $-0.465$ & $-0.199$ \\
$c_\Sigma$ (cov.-weighted agreement) & $+0.932$ & $[+0.84, +0.97]$ & $+0.939$ & $+0.943$ & $+0.955$ \\
$c_\Sigma\cdot\mathcal{R}_r(b,b)$ (product model) & $+0.929$ & $[+0.74, +0.98]$ & $+0.923$ & $+0.911$ & $+0.942$ \\
\bottomrule
\end{tabular}
\end{table}

\textbf{Obtuse is not opposite.} All 98 obtuse pairs lie within $2.9^\circ$ of orthogonal ($\cos\theta\ge-0.051$). 96 of
them have positive $c_\Sigma$ (median $0.68$) and positive transfer (median $0.64$). The two obtuse pairs that transfer
negatively (Q-Align, PIPAL$\to$KonIQ-10k, at $\ell_{\text{last}}$ and $\ell_{\text{mid}}$) are exactly the two with negative
$c_\Sigma$.

\begin{figure}[H]
\centering
\includegraphics[width=0.85\linewidth]{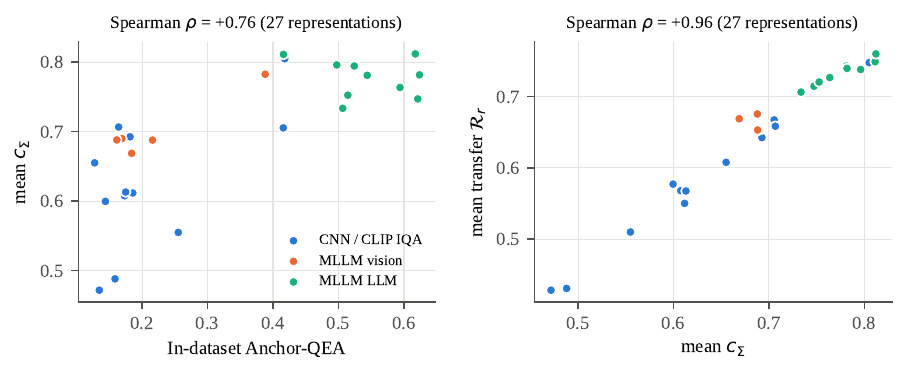}
\caption{\textbf{Agreement is a property of the representation.} Each point is one of the 27 shared-space
representations. \emph{Left:} representations with more quality-ordered local geometry (Anchor-QEA) have rank-axes
that agree more across datasets. \emph{Right:} mean agreement $c_\Sigma$ follows mean transfer.}
\label{fig:qea_agreement}
\end{figure}

Figure~\ref{fig:qea_agreement} relates agreement to the geometry of each representation.

\FloatBarrier
\subsubsection{\rebuttal{Transfer by IQA dataset category}}
\label{app:transfer_category}

The eight datasets are grouped into four IQA dataset categories by how their images and distortions are produced
(Table~\ref{tab:datasets}): synthetic distortions (LIVE, TID2013, KADID-10k), outputs of GAN-based restoration and
compression (PIPAL), authentic captures (LIVEC, KonIQ-10k, SPAQ) and AI-generated images (AGIQA-3K). Transfer from
dataset $a$ to dataset $b$ is measured by the retention $\Rk_\rho(a\to b)/\Rk_\rho(b,b)$, averaged over the 27
representations of Section~\ref{sec:res_agreement}, for the 56 ordered dataset pairs. Table~\ref{tab:group_retention}
gives the mean retention for each pair of categories.

Retention within the synthetic category ($0.91$) and within the authentic category ($0.93$) is higher than between
them ($0.71$ from synthetic to authentic and $0.80$ from authentic to synthetic). Axes fit on PIPAL transfer the least
to every other category ($0.57$-$0.69$). Retention into PIPAL is high ($0.79$-$1.05$) because the own axis of PIPAL is
weak (Section~\ref{sec:res_transfer}): an axis fit on an authentic dataset exceeds it.

\begin{table}[H]
\centering
\small
\caption{Mean transfer retention $\Rk_\rho(a\to b)/\Rk_\rho(b,b)$ by IQA dataset category of the source (rows) and target (columns) datasets.}
\label{tab:group_retention}
\begin{tabular}{lcccc}
\toprule
Source $\backslash$ target & Synthetic & PIPAL & Authentic & AI-generated \\
\midrule
Synthetic & 0.91 & 0.79 & 0.71 & 0.71 \\
PIPAL & 0.69 & -- & 0.57 & 0.57 \\
Authentic & 0.80 & 1.05 & 0.93 & 0.80 \\
AI-generated & 0.80 & 0.96 & 0.75 & -- \\
\bottomrule
\end{tabular}
\end{table}

\FloatBarrier

\providecommand{\Rk}{\mathcal{R}}

\FloatBarrier
\subsection{Per-dataset rankability, spacing and embedding geometry}
\label{app:structure}

Table~\ref{tab:structure} in the main text reports each metric at $\ell_{\text{last}}$ as a mean over the eight
datasets. This section gives the values for each dataset at $\ell_{\text{last}}$
(Tables~\ref{tab:app_structure_a} and~\ref{tab:app_structure_b}), $\ell_{\text{early}}$
(Tables~\ref{tab:app_structure_l33_a} and~\ref{tab:app_structure_l33_b}) and $\ell_{\text{mid}}$
(Tables~\ref{tab:app_structure_l66_a} and~\ref{tab:app_structure_l66_b}). At each layer, the first table covers the
synthetic-distortion datasets (LIVE, TID2013, KADID-10k, PIPAL) and the second the authentic-distortion and
AI-generated datasets (LIVEC, KonIQ-10k, SPAQ, AGIQA-3K). For the cross-dataset columns, the dataset is the target
$b$, and each entry is the mean over the seven source datasets $a\neq b$, with both axes fit and evaluated at the same
layer. For Q-Insight and VisualQuality-R1, $\ell_{\text{early}}$ is vision block~15 and $\ell_{\text{mid}}$ is LLM
layer~21. MANIQA has no shared feature space, and its cross-dataset entries are n/a.

\FloatBarrier
\subsubsection{Last layer ($\ell_{\text{last}}$)}
\label{app:structure_last}

The metrics vary more across datasets than across encoders. Averaged over the nine encoders, LIVE is the most ordered
dataset on every in-dataset metric ($\Rk_\rho=0.956$, Anchor-QEA $0.679$) and PIPAL the least ($0.470$ and $0.157$).
PIPAL is also the target with the lowest agreement ($\bar c_\Sigma=0.445$) and transfer ($0.429$). RAIS follows
$\Rk_\rho$ across all 72 results (Spearman $0.98$) at about three quarters of its value. Q-Align or VisualQuality-R1 has
the highest Anchor-QEA on seven of the eight datasets; on PIPAL, MANIQA, whose checkpoint is trained on PIPAL, is highest
($0.314$). QualiCLIP gives the clearest case of order without geometry: on LIVEC and KonIQ-10k its Global-QEA is
$-0.001$ and $-0.026$, although its rankability is $0.843$ and $0.903$. The mean angle between rank-axes lies between
$84^\circ$ and $88^\circ$ for every target, while $\bar c_\Sigma$ ranges from $0.445$ to $0.853$. Over the 64
encoder-target results, $\bar c_\Sigma$ follows transfer (Spearman $0.96$), and the mean angle does not ($-0.04$).

\begin{table}[H]
\centering
\caption{\textbf{Rankability, spacing and embedding geometry at $\ell_{\text{last}}$ for each dataset (a): synthetic distortions.} Columns as in Table~\ref{tab:structure}, without averaging over datasets. The last three columns are means over the seven cross-dataset pairs with the given dataset as target. Averaging each column over the eight datasets gives Table~\ref{tab:structure}.}
\label{tab:app_structure_a}
\scriptsize
\setlength{\tabcolsep}{3.5pt}
\begin{tabular}{lcccccc|ccc}
\toprule
 & \multicolumn{6}{c|}{In-dataset metrics} & \multicolumn{3}{c}{Cross-dataset axis agreement} \\
Encoder & $\mathcal{R}_\rho$ & $\mathcal{R}_r$ & RAIS & A-QEA & OR & G-QEA & $\bar\theta$ ($^\circ$) & $\bar c_\Sigma$ & $\bar{\mathcal{R}}_r^{\,\times}$ \\
\midrule
\rowcolor{gray!15}\multicolumn{10}{c}{\textbf{LIVE}} \\
ARNIQA & 0.981 & 0.982 & 0.936 & 0.414 & 0.654 & 0.462 & 85.6 & 0.572 & 0.559 \\
MANIQA & 0.946 & 0.945 & 0.832 & 0.705 & 0.762 & 0.641 & n/a & n/a & n/a \\
LIQE & 0.984 & 0.985 & 0.949 & 0.683 & 0.758 & 0.703 & 80.0 & 0.930 & 0.916 \\
QualiCLIP & 0.937 & 0.938 & 0.811 & 0.577 & 0.707 & 0.572 & 84.6 & 0.832 & 0.812 \\
FGResQ & 0.977 & 0.975 & 0.913 & 0.657 & 0.746 & 0.630 & 86.2 & 0.832 & 0.817 \\
Q-Align & 0.964 & 0.968 & 0.897 & 0.801 & 0.806 & 0.799 & 89.2 & 0.846 & 0.839 \\
Q-ReAlign & 0.902 & 0.903 & 0.734 & 0.764 & 0.789 & 0.766 & 88.5 & 0.890 & 0.850 \\
Q-Insight & 0.963 & 0.963 & 0.879 & 0.658 & 0.743 & 0.622 & 87.7 & 0.885 & 0.886 \\
VisualQuality-R1 & 0.953 & 0.954 & 0.860 & 0.850 & 0.838 & 0.857 & 88.7 & 0.835 & 0.845 \\
\rowcolor{gray!15}\multicolumn{10}{c}{\textbf{TID2013}} \\
ARNIQA & 0.874 & 0.888 & 0.697 & 0.218 & 0.575 & 0.316 & 87.0 & 0.560 & 0.517 \\
MANIQA & 0.647 & 0.700 & 0.373 & 0.232 & 0.577 & 0.272 & n/a & n/a & n/a \\
LIQE & 0.826 & 0.843 & 0.594 & 0.328 & 0.615 & 0.361 & 83.8 & 0.823 & 0.731 \\
QualiCLIP & 0.781 & 0.799 & 0.504 & 0.224 & 0.577 & 0.212 & 86.6 & 0.771 & 0.700 \\
FGResQ & 0.805 & 0.829 & 0.569 & 0.412 & 0.645 & 0.464 & 85.2 & 0.730 & 0.739 \\
Q-Align & 0.816 & 0.828 & 0.561 & 0.482 & 0.672 & 0.524 & 89.8 & 0.825 & 0.762 \\
Q-ReAlign & 0.611 & 0.651 & 0.299 & 0.347 & 0.620 & 0.391 & 87.1 & 0.630 & 0.686 \\
Q-Insight & 0.751 & 0.791 & 0.506 & 0.324 & 0.615 & 0.397 & 88.1 & 0.784 & 0.735 \\
VisualQuality-R1 & 0.816 & 0.851 & 0.615 & 0.545 & 0.702 & 0.589 & 88.5 & 0.837 & 0.770 \\
\rowcolor{gray!15}\multicolumn{10}{c}{\textbf{KADID-10k}} \\
ARNIQA & 0.909 & 0.910 & 0.749 & 0.178 & 0.565 & 0.224 & 87.0 & 0.580 & 0.544 \\
MANIQA & 0.912 & 0.911 & 0.771 & 0.736 & 0.791 & 0.715 & n/a & n/a & n/a \\
LIQE & 0.933 & 0.932 & 0.797 & 0.411 & 0.648 & 0.406 & 81.6 & 0.802 & 0.789 \\
QualiCLIP & 0.738 & 0.681 & 0.398 & 0.161 & 0.556 & 0.150 & 84.5 & 0.565 & 0.604 \\
FGResQ & 0.827 & 0.814 & 0.552 & 0.358 & 0.626 & 0.343 & 84.6 & 0.690 & 0.656 \\
Q-Align & 0.939 & 0.941 & 0.822 & 0.754 & 0.787 & 0.738 & 89.7 & 0.765 & 0.722 \\
Q-ReAlign & 0.905 & 0.908 & 0.752 & 0.655 & 0.747 & 0.624 & 86.8 & 0.800 & 0.769 \\
Q-Insight & 0.882 & 0.881 & 0.681 & 0.253 & 0.589 & 0.250 & 87.6 & 0.746 & 0.686 \\
VisualQuality-R1 & 0.923 & 0.925 & 0.782 & 0.738 & 0.785 & 0.735 & 89.3 & 0.826 & 0.777 \\
\rowcolor{gray!15}\multicolumn{10}{c}{\textbf{PIPAL}} \\
ARNIQA & 0.302 & 0.276 & 0.104 & 0.083 & 0.527 & 0.108 & 88.5 & 0.150 & 0.221 \\
MANIQA & 0.660 & 0.644 & 0.320 & 0.314 & 0.609 & 0.302 & n/a & n/a & n/a \\
LIQE & 0.479 & 0.467 & 0.140 & 0.098 & 0.533 & 0.078 & 85.2 & 0.546 & 0.465 \\
QualiCLIP & 0.525 & 0.507 & 0.185 & 0.050 & 0.517 & 0.030 & 87.6 & 0.491 & 0.410 \\
FGResQ & 0.416 & 0.397 & 0.091 & 0.114 & 0.538 & 0.100 & 86.1 & 0.415 & 0.416 \\
Q-Align & 0.460 & 0.442 & 0.124 & 0.205 & 0.571 & 0.209 & 89.9 & 0.453 & 0.493 \\
Q-ReAlign & 0.299 & 0.303 & 0.045 & 0.118 & 0.540 & 0.106 & 86.9 & 0.350 & 0.381 \\
Q-Insight & 0.552 & 0.544 & 0.218 & 0.175 & 0.557 & 0.177 & 88.6 & 0.647 & 0.530 \\
VisualQuality-R1 & 0.538 & 0.523 & 0.191 & 0.253 & 0.588 & 0.245 & 89.1 & 0.508 & 0.512 \\
\bottomrule
\end{tabular}
\end{table}

\begin{table}[H]
\centering
\caption{\textbf{Rankability, spacing and embedding geometry at $\ell_{\text{last}}$ for each dataset (b): authentic distortions and AI-generated images.} Columns as in Table~\ref{tab:app_structure_a}.}
\label{tab:app_structure_b}
\scriptsize
\setlength{\tabcolsep}{3.5pt}
\begin{tabular}{lcccccc|ccc}
\toprule
 & \multicolumn{6}{c|}{In-dataset metrics} & \multicolumn{3}{c}{Cross-dataset axis agreement} \\
Encoder & $\mathcal{R}_\rho$ & $\mathcal{R}_r$ & RAIS & A-QEA & OR & G-QEA & $\bar\theta$ ($^\circ$) & $\bar c_\Sigma$ & $\bar{\mathcal{R}}_r^{\,\times}$ \\
\midrule
\rowcolor{gray!15}\multicolumn{10}{c}{\textbf{LIVEC}} \\
ARNIQA & 0.718 & 0.762 & 0.508 & 0.114 & 0.539 & 0.138 & 85.7 & 0.607 & 0.463 \\
MANIQA & 0.779 & 0.831 & 0.603 & 0.538 & 0.698 & 0.612 & n/a & n/a & n/a \\
LIQE & 0.938 & 0.951 & 0.841 & 0.475 & 0.668 & 0.492 & 74.5 & 0.863 & 0.819 \\
QualiCLIP & 0.843 & 0.878 & 0.670 & 0.075 & 0.529 & -0.001 & 80.7 & 0.709 & 0.630 \\
FGResQ & 0.876 & 0.922 & 0.759 & 0.414 & 0.642 & 0.468 & 81.6 & 0.716 & 0.665 \\
Q-Align & 0.906 & 0.929 & 0.780 & 0.654 & 0.741 & 0.698 & 88.7 & 0.829 & 0.778 \\
Q-ReAlign & 0.889 & 0.909 & 0.741 & 0.552 & 0.702 & 0.613 & 84.5 & 0.836 & 0.767 \\
Q-Insight & 0.850 & 0.900 & 0.716 & 0.397 & 0.639 & 0.443 & 86.3 & 0.866 & 0.780 \\
VisualQuality-R1 & 0.873 & 0.913 & 0.749 & 0.667 & 0.753 & 0.714 & 88.0 & 0.765 & 0.714 \\
\rowcolor{gray!15}\multicolumn{10}{c}{\textbf{KonIQ-10k}} \\
ARNIQA & 0.882 & 0.902 & 0.723 & 0.303 & 0.604 & 0.383 & 85.1 & 0.540 & 0.495 \\
MANIQA & 0.881 & 0.895 & 0.713 & 0.545 & 0.696 & 0.589 & n/a & n/a & n/a \\
LIQE & 0.921 & 0.935 & 0.799 & 0.370 & 0.628 & 0.426 & 76.6 & 0.771 & 0.722 \\
QualiCLIP & 0.903 & 0.914 & 0.743 & 0.053 & 0.516 & -0.026 & 82.0 & 0.664 & 0.615 \\
FGResQ & 0.896 & 0.920 & 0.758 & 0.416 & 0.646 & 0.423 & 81.7 & 0.711 & 0.655 \\
Q-Align & 0.934 & 0.950 & 0.834 & 0.731 & 0.777 & 0.771 & 88.3 & 0.728 & 0.692 \\
Q-ReAlign & 0.904 & 0.927 & 0.778 & 0.503 & 0.680 & 0.581 & 83.9 & 0.804 & 0.746 \\
Q-Insight & 0.915 & 0.934 & 0.794 & 0.488 & 0.673 & 0.525 & 86.6 & 0.799 & 0.752 \\
VisualQuality-R1 & 0.902 & 0.924 & 0.766 & 0.680 & 0.756 & 0.725 & 88.2 & 0.792 & 0.737 \\
\rowcolor{gray!15}\multicolumn{10}{c}{\textbf{SPAQ}} \\
ARNIQA & 0.906 & 0.911 & 0.753 & 0.421 & 0.648 & 0.405 & 85.8 & 0.770 & 0.705 \\
MANIQA & 0.897 & 0.901 & 0.733 & 0.689 & 0.754 & 0.707 & n/a & n/a & n/a \\
LIQE & 0.915 & 0.920 & 0.775 & 0.551 & 0.696 & 0.558 & 77.7 & 0.895 & 0.825 \\
QualiCLIP & 0.910 & 0.911 & 0.751 & 0.230 & 0.580 & 0.209 & 80.5 & 0.809 & 0.738 \\
FGResQ & 0.915 & 0.919 & 0.770 & 0.586 & 0.711 & 0.600 & 81.2 & 0.820 & 0.753 \\
Q-Align & 0.941 & 0.945 & 0.834 & 0.794 & 0.804 & 0.806 & 88.8 & 0.827 & 0.780 \\
Q-ReAlign & 0.919 & 0.925 & 0.787 & 0.684 & 0.753 & 0.696 & 84.3 & 0.903 & 0.840 \\
Q-Insight & 0.917 & 0.923 & 0.782 & 0.598 & 0.716 & 0.586 & 86.7 & 0.922 & 0.853 \\
VisualQuality-R1 & 0.921 & 0.927 & 0.789 & 0.751 & 0.784 & 0.769 & 87.9 & 0.876 & 0.813 \\
\rowcolor{gray!15}\multicolumn{10}{c}{\textbf{AGIQA-3K}} \\
ARNIQA & 0.797 & 0.868 & 0.661 & 0.312 & 0.608 & 0.413 & 89.0 & 0.660 & 0.577 \\
MANIQA & 0.808 & 0.860 & 0.659 & 0.529 & 0.689 & 0.583 & n/a & n/a & n/a \\
LIQE & 0.860 & 0.899 & 0.723 & 0.428 & 0.649 & 0.466 & 82.8 & 0.810 & 0.713 \\
QualiCLIP & 0.848 & 0.886 & 0.694 & 0.083 & 0.529 & 0.014 & 84.9 & 0.700 & 0.631 \\
FGResQ & 0.848 & 0.895 & 0.714 & 0.369 & 0.630 & 0.367 & 85.3 & 0.729 & 0.637 \\
Q-Align & 0.860 & 0.911 & 0.747 & 0.548 & 0.693 & 0.606 & 88.7 & 0.705 & 0.650 \\
Q-ReAlign & 0.848 & 0.899 & 0.722 & 0.491 & 0.671 & 0.567 & 88.6 & 0.807 & 0.726 \\
Q-Insight & 0.851 & 0.900 & 0.723 & 0.434 & 0.651 & 0.524 & 87.1 & 0.841 & 0.769 \\
VisualQuality-R1 & 0.852 & 0.903 & 0.732 & 0.505 & 0.677 & 0.576 & 88.3 & 0.815 & 0.750 \\
\bottomrule
\end{tabular}
\end{table}

Table~\ref{tab:anchor_qea} gives Anchor-QEA, the ordering rate and Global-QEA at $\ell_{\text{last}}$ for each
dataset and encoder. Anchor-QEA is lowest on PIPAL for eight of the nine encoders and highest on LIVE for seven.
MANIQA's high mean Anchor-QEA ($0.536$) comes from checkpoints trained on each dataset.

\begin{table}[H]
\centering
\caption{\textbf{Embedding geometry at $\ell_{\text{last}}$} (test split): Anchor-QEA, ordering rate (chance 0.5) and
Global-QEA for each dataset and encoder. Bold marks the best encoder for each dataset within a block. VQ-R1:
VisualQuality-R1.}
\label{tab:anchor_qea}
\scriptsize
\setlength{\tabcolsep}{3.5pt}
\begin{tabular}{l*{9}{c}}
\toprule
Dataset & ARNIQA & MANIQA & LIQE & QualiCLIP & FGResQ & Q-Align & Q-ReAlign & Q-Insight & VQ-R1 \\
\midrule
\rowcolor{gray!15}\multicolumn{10}{c}{\textbf{Anchor-QEA}} \\
LIVE & 0.414 & 0.705 & 0.683 & 0.577 & 0.657 & 0.801 & 0.764 & 0.658 & \textbf{0.850} \\
TID2013 & 0.218 & 0.232 & 0.328 & 0.224 & 0.412 & 0.482 & 0.347 & 0.324 & \textbf{0.545} \\
KADID-10k & 0.178 & 0.736 & 0.411 & 0.161 & 0.358 & \textbf{0.754} & 0.655 & 0.253 & 0.738 \\
PIPAL & 0.083 & \textbf{0.314} & 0.098 & 0.050 & 0.114 & 0.205 & 0.118 & 0.175 & 0.253 \\
LIVEC & 0.114 & 0.538 & 0.475 & 0.075 & 0.414 & 0.654 & 0.552 & 0.397 & \textbf{0.667} \\
KonIQ-10k & 0.303 & 0.545 & 0.370 & 0.053 & 0.416 & \textbf{0.731} & 0.503 & 0.488 & 0.680 \\
SPAQ & 0.421 & 0.689 & 0.551 & 0.230 & 0.586 & \textbf{0.794} & 0.684 & 0.598 & 0.751 \\
AGIQA-3K & 0.312 & 0.529 & 0.428 & 0.083 & 0.369 & \textbf{0.548} & 0.491 & 0.434 & 0.505 \\
\emph{Mean} & 0.255 & 0.536 & 0.418 & 0.182 & 0.416 & 0.621 & 0.514 & 0.416 & 0.624 \\
\rowcolor{gray!15}\multicolumn{10}{c}{\textbf{Ordering rate}} \\
LIVE & 0.654 & 0.762 & 0.758 & 0.707 & 0.746 & 0.806 & 0.789 & 0.743 & \textbf{0.838} \\
TID2013 & 0.575 & 0.577 & 0.615 & 0.577 & 0.645 & 0.672 & 0.620 & 0.615 & \textbf{0.702} \\
KADID-10k & 0.565 & \textbf{0.791} & 0.648 & 0.556 & 0.626 & 0.787 & 0.747 & 0.589 & 0.785 \\
PIPAL & 0.527 & \textbf{0.609} & 0.533 & 0.517 & 0.538 & 0.571 & 0.540 & 0.557 & 0.588 \\
LIVEC & 0.539 & 0.698 & 0.668 & 0.529 & 0.642 & 0.741 & 0.702 & 0.639 & \textbf{0.753} \\
KonIQ-10k & 0.604 & 0.696 & 0.628 & 0.516 & 0.646 & \textbf{0.777} & 0.680 & 0.673 & 0.756 \\
SPAQ & 0.648 & 0.754 & 0.696 & 0.580 & 0.711 & \textbf{0.804} & 0.753 & 0.716 & 0.784 \\
AGIQA-3K & 0.608 & 0.689 & 0.649 & 0.529 & 0.630 & \textbf{0.693} & 0.671 & 0.651 & 0.677 \\
\emph{Mean} & 0.590 & 0.697 & 0.649 & 0.564 & 0.648 & 0.731 & 0.688 & 0.648 & 0.735 \\
\rowcolor{gray!15}\multicolumn{10}{c}{\textbf{Global-QEA}} \\
LIVE & 0.462 & 0.641 & 0.703 & 0.572 & 0.630 & 0.799 & 0.766 & 0.622 & \textbf{0.857} \\
TID2013 & 0.316 & 0.272 & 0.361 & 0.212 & 0.464 & 0.524 & 0.391 & 0.397 & \textbf{0.589} \\
KADID-10k & 0.224 & 0.715 & 0.406 & 0.150 & 0.343 & \textbf{0.738} & 0.624 & 0.250 & 0.735 \\
PIPAL & 0.108 & \textbf{0.302} & 0.078 & 0.030 & 0.100 & 0.209 & 0.106 & 0.177 & 0.245 \\
LIVEC & 0.138 & 0.612 & 0.492 & -0.001 & 0.468 & 0.698 & 0.613 & 0.443 & \textbf{0.714} \\
KonIQ-10k & 0.383 & 0.589 & 0.426 & -0.026 & 0.423 & \textbf{0.771} & 0.581 & 0.525 & 0.725 \\
SPAQ & 0.405 & 0.707 & 0.558 & 0.209 & 0.600 & \textbf{0.806} & 0.696 & 0.586 & 0.769 \\
AGIQA-3K & 0.413 & 0.583 & 0.466 & 0.014 & 0.367 & \textbf{0.606} & 0.567 & 0.524 & 0.576 \\
\emph{Mean} & 0.306 & 0.553 & 0.436 & 0.145 & 0.425 & 0.644 & 0.543 & 0.440 & 0.651 \\
\bottomrule
\end{tabular}
\end{table}

\FloatBarrier
\subsubsection{Early layer ($\ell_{\text{early}}$)}
\label{app:structure_l33}

At $\ell_{\text{early}}$, rankability decreases slightly and the embedding geometry decreases strongly. Averaged over
all 72 results, $\Rk_\rho$ falls from $0.824$ to $0.790$, Anchor-QEA from $0.442$ to $0.262$ and the ordering rate from
$0.661$ to $0.594$. 50 of the 72 results have an ordering rate below $0.60$, against 19 at $\ell_{\text{last}}$. The
largest gap is in the vision towers of Q-Insight and VisualQuality-R1, which keep $\Rk_\rho=0.81$ with Anchor-QEA
$0.17$ and $0.16$. This layer gives the clearest evidence that the order is induced by the projection onto the rank-axis
and is not present in the geometry of the embedding space (Section~\ref{app:observations}, item~1). Q-Align and
Q-ReAlign keep most of their geometry (Anchor-QEA $0.544$ and $0.497$), and Q-Align has the highest Anchor-QEA on every
dataset except PIPAL, where MANIQA is highest. Q-Align and Q-ReAlign also agree more across datasets than at
$\ell_{\text{last}}$ ($\bar c_\Sigma=0.781$ and $0.796$, against $0.747$ and $0.753$). Over the 64 encoder-target results,
$\bar c_\Sigma$ still follows transfer (Spearman $0.97$), and the mean angle does not ($-0.06$).

\begin{table}[H]
\centering
\caption{\textbf{Rankability, spacing and embedding geometry at $\ell_{\text{early}}$ for each dataset (a): synthetic distortions.} Columns as in Table~\ref{tab:app_structure_a}, with every metric computed at $\ell_{\text{early}}$. For Q-Insight and VisualQuality-R1, $\ell_{\text{early}}$ is vision block~15.}
\label{tab:app_structure_l33_a}
\scriptsize
\setlength{\tabcolsep}{3.5pt}
\begin{tabular}{lcccccc|ccc}
\toprule
 & \multicolumn{6}{c|}{In-dataset metrics} & \multicolumn{3}{c}{Cross-dataset axis agreement} \\
Encoder & $\mathcal{R}_\rho$ & $\mathcal{R}_r$ & RAIS & A-QEA & OR & G-QEA & $\bar\theta$ ($^\circ$) & $\bar c_\Sigma$ & $\bar{\mathcal{R}}_r^{\,\times}$ \\
\midrule
\rowcolor{gray!15}\multicolumn{10}{c}{\textbf{LIVE}} \\
ARNIQA & 0.930 & 0.925 & 0.782 & 0.237 & 0.589 & 0.349 & 84.0 & 0.481 & 0.469 \\
MANIQA & 0.951 & 0.947 & 0.839 & 0.573 & 0.707 & 0.585 & n/a & n/a & n/a \\
LIQE & 0.953 & 0.951 & 0.844 & 0.316 & 0.616 & 0.382 & 83.2 & 0.710 & 0.698 \\
QualiCLIP & 0.896 & 0.888 & 0.694 & 0.259 & 0.594 & 0.321 & 85.7 & 0.529 & 0.523 \\
FGResQ & 0.962 & 0.962 & 0.877 & 0.237 & 0.584 & 0.276 & 82.3 & 0.745 & 0.716 \\
Q-Align & 0.969 & 0.972 & 0.902 & 0.768 & 0.792 & 0.757 & 87.6 & 0.900 & 0.885 \\
Q-ReAlign & 0.946 & 0.944 & 0.834 & 0.766 & 0.791 & 0.766 & 85.9 & 0.933 & 0.892 \\
Q-Insight & 0.961 & 0.963 & 0.879 & 0.390 & 0.639 & 0.397 & 81.1 & 0.843 & 0.838 \\
VisualQuality-R1 & 0.956 & 0.959 & 0.867 & 0.383 & 0.635 & 0.387 & 81.3 & 0.832 & 0.836 \\
\rowcolor{gray!15}\multicolumn{10}{c}{\textbf{TID2013}} \\
ARNIQA & 0.606 & 0.648 & 0.299 & 0.149 & 0.551 & 0.263 & 84.6 & 0.423 & 0.462 \\
MANIQA & 0.560 & 0.617 & 0.259 & 0.166 & 0.555 & 0.219 & n/a & n/a & n/a \\
LIQE & 0.583 & 0.613 & 0.279 & 0.186 & 0.563 & 0.287 & 82.9 & 0.510 & 0.587 \\
QualiCLIP & 0.678 & 0.715 & 0.386 & 0.131 & 0.542 & 0.222 & 81.8 & 0.473 & 0.444 \\
FGResQ & 0.563 & 0.577 & 0.243 & 0.152 & 0.551 & 0.225 & 83.5 & 0.494 & 0.645 \\
Q-Align & 0.807 & 0.828 & 0.560 & 0.470 & 0.666 & 0.519 & 88.1 & 0.822 & 0.735 \\
Q-ReAlign & 0.710 & 0.717 & 0.415 & 0.353 & 0.624 & 0.395 & 86.1 & 0.734 & 0.690 \\
Q-Insight & 0.723 & 0.749 & 0.436 & 0.160 & 0.555 & 0.225 & 82.2 & 0.688 & 0.626 \\
VisualQuality-R1 & 0.722 & 0.750 & 0.436 & 0.158 & 0.554 & 0.220 & 82.3 & 0.697 & 0.630 \\
\rowcolor{gray!15}\multicolumn{10}{c}{\textbf{KADID-10k}} \\
ARNIQA & 0.820 & 0.809 & 0.532 & 0.071 & 0.526 & 0.098 & 84.4 & 0.395 & 0.365 \\
MANIQA & 0.903 & 0.903 & 0.749 & 0.603 & 0.731 & 0.567 & n/a & n/a & n/a \\
LIQE & 0.806 & 0.793 & 0.509 & 0.097 & 0.533 & 0.106 & 82.4 & 0.555 & 0.506 \\
QualiCLIP & 0.823 & 0.807 & 0.539 & 0.049 & 0.515 & 0.066 & 82.5 & 0.422 & 0.318 \\
FGResQ & 0.824 & 0.815 & 0.552 & 0.083 & 0.530 & 0.083 & 83.9 & 0.587 & 0.547 \\
Q-Align & 0.934 & 0.936 & 0.809 & 0.679 & 0.757 & 0.680 & 87.5 & 0.857 & 0.801 \\
Q-ReAlign & 0.885 & 0.880 & 0.707 & 0.634 & 0.738 & 0.649 & 86.0 & 0.814 & 0.802 \\
Q-Insight & 0.766 & 0.701 & 0.449 & 0.099 & 0.535 & 0.091 & 83.1 & 0.584 & 0.586 \\
VisualQuality-R1 & 0.773 & 0.717 & 0.461 & 0.094 & 0.533 & 0.085 & 82.9 & 0.604 & 0.591 \\
\rowcolor{gray!15}\multicolumn{10}{c}{\textbf{PIPAL}} \\
ARNIQA & 0.272 & 0.262 & 0.051 & 0.045 & 0.515 & 0.052 & 86.5 & 0.295 & 0.217 \\
MANIQA & 0.652 & 0.633 & 0.308 & 0.157 & 0.553 & 0.129 & n/a & n/a & n/a \\
LIQE & 0.442 & 0.415 & 0.098 & 0.039 & 0.512 & 0.036 & 87.3 & 0.360 & 0.316 \\
QualiCLIP & 0.383 & 0.358 & 0.063 & 0.048 & 0.517 & 0.067 & 86.8 & 0.146 & 0.237 \\
FGResQ & 0.482 & 0.452 & 0.142 & 0.043 & 0.514 & 0.042 & 89.4 & 0.330 & 0.319 \\
Q-Align & 0.491 & 0.475 & 0.158 & 0.121 & 0.544 & 0.117 & 89.9 & 0.429 & 0.489 \\
Q-ReAlign & 0.348 & 0.330 & 0.071 & 0.124 & 0.542 & 0.103 & 87.2 & 0.498 & 0.403 \\
Q-Insight & 0.558 & 0.545 & 0.213 & 0.046 & 0.516 & 0.038 & 86.7 & 0.407 & 0.400 \\
VisualQuality-R1 & 0.564 & 0.550 & 0.221 & 0.045 & 0.516 & 0.036 & 86.6 & 0.406 & 0.405 \\
\bottomrule
\end{tabular}
\end{table}

\begin{table}[H]
\centering
\caption{\textbf{Rankability, spacing and embedding geometry at $\ell_{\text{early}}$ for each dataset (b): authentic distortions and AI-generated images.} Columns as in Table~\ref{tab:app_structure_l33_a}. \emph{Mean over the eight datasets}: mean of each column over all eight datasets, as in Table~\ref{tab:structure} for $\ell_{\text{last}}$.}
\label{tab:app_structure_l33_b}
\scriptsize
\setlength{\tabcolsep}{3.5pt}
\begin{tabular}{lcccccc|ccc}
\toprule
 & \multicolumn{6}{c|}{In-dataset metrics} & \multicolumn{3}{c}{Cross-dataset axis agreement} \\
Encoder & $\mathcal{R}_\rho$ & $\mathcal{R}_r$ & RAIS & A-QEA & OR & G-QEA & $\bar\theta$ ($^\circ$) & $\bar c_\Sigma$ & $\bar{\mathcal{R}}_r^{\,\times}$ \\
\midrule
\rowcolor{gray!15}\multicolumn{10}{c}{\textbf{LIVEC}} \\
ARNIQA & 0.639 & 0.677 & 0.389 & 0.136 & 0.548 & 0.132 & 83.3 & 0.522 & 0.390 \\
MANIQA & 0.762 & 0.821 & 0.580 & 0.442 & 0.657 & 0.497 & n/a & n/a & n/a \\
LIQE & 0.795 & 0.839 & 0.620 & 0.138 & 0.548 & 0.139 & 78.6 & 0.635 & 0.560 \\
QualiCLIP & 0.661 & 0.709 & 0.413 & 0.097 & 0.533 & 0.080 & 79.8 & 0.508 & 0.426 \\
FGResQ & 0.783 & 0.854 & 0.650 & 0.130 & 0.543 & 0.114 & 77.2 & 0.596 & 0.534 \\
Q-Align & 0.903 & 0.932 & 0.786 & 0.545 & 0.695 & 0.593 & 86.0 & 0.823 & 0.770 \\
Q-ReAlign & 0.872 & 0.904 & 0.726 & 0.520 & 0.690 & 0.579 & 86.2 & 0.828 & 0.764 \\
Q-Insight & 0.812 & 0.871 & 0.671 & 0.154 & 0.555 & 0.128 & 77.2 & 0.728 & 0.675 \\
VisualQuality-R1 & 0.809 & 0.870 & 0.668 & 0.143 & 0.551 & 0.114 & 78.6 & 0.709 & 0.675 \\
\rowcolor{gray!15}\multicolumn{10}{c}{\textbf{KonIQ-10k}} \\
ARNIQA & 0.819 & 0.836 & 0.602 & 0.153 & 0.551 & 0.155 & 82.4 & 0.524 & 0.441 \\
MANIQA & 0.884 & 0.894 & 0.712 & 0.293 & 0.599 & 0.273 & n/a & n/a & n/a \\
LIQE & 0.882 & 0.904 & 0.728 & 0.136 & 0.545 & 0.142 & 79.3 & 0.644 & 0.584 \\
QualiCLIP & 0.819 & 0.829 & 0.592 & 0.107 & 0.536 & 0.080 & 79.7 & 0.472 & 0.396 \\
FGResQ & 0.882 & 0.901 & 0.722 & 0.122 & 0.540 & 0.114 & 76.0 & 0.627 & 0.568 \\
Q-Align & 0.935 & 0.950 & 0.833 & 0.557 & 0.702 & 0.592 & 85.5 & 0.802 & 0.760 \\
Q-ReAlign & 0.906 & 0.928 & 0.779 & 0.446 & 0.659 & 0.520 & 84.3 & 0.820 & 0.758 \\
Q-Insight & 0.921 & 0.932 & 0.792 & 0.084 & 0.528 & 0.066 & 77.2 & 0.708 & 0.667 \\
VisualQuality-R1 & 0.920 & 0.931 & 0.788 & 0.072 & 0.524 & 0.053 & 77.1 & 0.699 & 0.658 \\
\rowcolor{gray!15}\multicolumn{10}{c}{\textbf{SPAQ}} \\
ARNIQA & 0.895 & 0.897 & 0.726 & 0.313 & 0.607 & 0.311 & 82.9 & 0.676 & 0.607 \\
MANIQA & 0.898 & 0.902 & 0.735 & 0.527 & 0.684 & 0.492 & n/a & n/a & n/a \\
LIQE & 0.908 & 0.912 & 0.755 & 0.275 & 0.595 & 0.266 & 80.4 & 0.757 & 0.690 \\
QualiCLIP & 0.896 & 0.898 & 0.727 & 0.265 & 0.592 & 0.251 & 79.5 & 0.667 & 0.600 \\
FGResQ & 0.907 & 0.911 & 0.752 & 0.231 & 0.579 & 0.229 & 78.0 & 0.763 & 0.697 \\
Q-Align & 0.939 & 0.943 & 0.829 & 0.732 & 0.773 & 0.739 & 84.8 & 0.876 & 0.826 \\
Q-ReAlign & 0.922 & 0.927 & 0.792 & 0.684 & 0.754 & 0.705 & 84.7 & 0.916 & 0.851 \\
Q-Insight & 0.920 & 0.921 & 0.777 & 0.255 & 0.584 & 0.232 & 79.7 & 0.836 & 0.770 \\
VisualQuality-R1 & 0.920 & 0.921 & 0.775 & 0.236 & 0.578 & 0.217 & 79.5 & 0.834 & 0.768 \\
\rowcolor{gray!15}\multicolumn{10}{c}{\textbf{AGIQA-3K}} \\
ARNIQA & 0.777 & 0.844 & 0.636 & 0.166 & 0.557 & 0.228 & 85.8 & 0.589 & 0.498 \\
MANIQA & 0.815 & 0.865 & 0.665 & 0.268 & 0.593 & 0.254 & n/a & n/a & n/a \\
LIQE & 0.824 & 0.880 & 0.686 & 0.200 & 0.568 & 0.261 & 83.7 & 0.689 & 0.605 \\
QualiCLIP & 0.776 & 0.837 & 0.613 & 0.122 & 0.542 & 0.171 & 84.0 & 0.557 & 0.485 \\
FGResQ & 0.828 & 0.883 & 0.687 & 0.154 & 0.553 & 0.206 & 80.8 & 0.654 & 0.593 \\
Q-Align & 0.873 & 0.920 & 0.765 & 0.479 & 0.669 & 0.507 & 86.6 & 0.741 & 0.676 \\
Q-ReAlign & 0.847 & 0.899 & 0.722 & 0.451 & 0.655 & 0.515 & 87.8 & 0.826 & 0.745 \\
Q-Insight & 0.852 & 0.895 & 0.716 & 0.167 & 0.559 & 0.193 & 82.3 & 0.726 & 0.665 \\
VisualQuality-R1 & 0.850 & 0.895 & 0.715 & 0.160 & 0.556 & 0.184 & 82.3 & 0.724 & 0.663 \\
\rowcolor{gray!15}\multicolumn{10}{c}{\textbf{Mean over the eight datasets}} \\
ARNIQA & 0.720 & 0.737 & 0.502 & 0.159 & 0.555 & 0.199 & 84.2 & 0.488 & 0.431 \\
MANIQA & 0.803 & 0.823 & 0.606 & 0.379 & 0.635 & 0.377 & n/a & n/a & n/a \\
LIQE & 0.774 & 0.788 & 0.565 & 0.173 & 0.560 & 0.202 & 82.2 & 0.608 & 0.568 \\
QualiCLIP & 0.742 & 0.755 & 0.503 & 0.135 & 0.546 & 0.157 & 82.5 & 0.472 & 0.429 \\
FGResQ & 0.779 & 0.794 & 0.578 & 0.144 & 0.549 & 0.161 & 81.4 & 0.600 & 0.577 \\
Q-Align & 0.856 & 0.869 & 0.705 & 0.544 & 0.700 & 0.563 & 87.0 & 0.781 & 0.743 \\
Q-ReAlign & 0.805 & 0.816 & 0.631 & 0.497 & 0.682 & 0.529 & 86.0 & 0.796 & 0.738 \\
Q-Insight & 0.814 & 0.822 & 0.616 & 0.169 & 0.559 & 0.171 & 81.2 & 0.690 & 0.653 \\
VisualQuality-R1 & 0.814 & 0.824 & 0.617 & 0.161 & 0.556 & 0.162 & 81.3 & 0.688 & 0.653 \\
\bottomrule
\end{tabular}
\end{table}

\FloatBarrier
\subsubsection{Middle layer ($\ell_{\text{mid}}$)}
\label{app:structure_l66}

At $\ell_{\text{mid}}$, every mean lies between its values at $\ell_{\text{early}}$ and $\ell_{\text{last}}$ ($\Rk_\rho$
$0.805$, Anchor-QEA $0.375$, ordering rate $0.636$). For Q-Insight and VisualQuality-R1, $\ell_{\text{mid}}$ lies in the
language model, and their Anchor-QEA recovers to $0.524$ and $0.617$, close to their $\ell_{\text{last}}$ values.
VisualQuality-R1 has the highest Anchor-QEA on five of the eight datasets, including PIPAL ($0.246$). The single-tower
encoders ARNIQA, LIQE, QualiCLIP and FGResQ remain weakly ordered (Anchor-QEA $0.13$-$0.19$), although their $\Rk_\rho$ is
$0.76$-$0.81$. Over the 64 encoder-target results, $\bar c_\Sigma$ again follows transfer (Spearman $0.96$), and the
mean angle is only weakly related to it ($+0.22$).

\begin{table}[H]
\centering
\caption{\textbf{Rankability, spacing and embedding geometry at $\ell_{\text{mid}}$ for each dataset (a): synthetic distortions.} Columns as in Table~\ref{tab:app_structure_a}, with every metric computed at $\ell_{\text{mid}}$. For Q-Insight and VisualQuality-R1, $\ell_{\text{mid}}$ is LLM layer~21.}
\label{tab:app_structure_l66_a}
\scriptsize
\setlength{\tabcolsep}{3.5pt}
\begin{tabular}{lcccccc|ccc}
\toprule
 & \multicolumn{6}{c|}{In-dataset metrics} & \multicolumn{3}{c}{Cross-dataset axis agreement} \\
Encoder & $\mathcal{R}_\rho$ & $\mathcal{R}_r$ & RAIS & A-QEA & OR & G-QEA & $\bar\theta$ ($^\circ$) & $\bar c_\Sigma$ & $\bar{\mathcal{R}}_r^{\,\times}$ \\
\midrule
\rowcolor{gray!15}\multicolumn{10}{c}{\textbf{LIVE}} \\
ARNIQA & 0.977 & 0.978 & 0.926 & 0.267 & 0.603 & 0.390 & 85.3 & 0.645 & 0.640 \\
MANIQA & 0.949 & 0.947 & 0.836 & 0.704 & 0.759 & 0.674 & n/a & n/a & n/a \\
LIQE & 0.963 & 0.963 & 0.876 & 0.417 & 0.649 & 0.418 & 78.8 & 0.868 & 0.881 \\
QualiCLIP & 0.954 & 0.954 & 0.852 & 0.414 & 0.652 & 0.462 & 82.8 & 0.684 & 0.674 \\
FGResQ & 0.887 & 0.890 & 0.693 & 0.251 & 0.588 & 0.238 & 79.3 & 0.793 & 0.742 \\
Q-Align & 0.967 & 0.972 & 0.908 & 0.748 & 0.775 & 0.776 & 88.1 & 0.816 & 0.805 \\
Q-ReAlign & 0.918 & 0.910 & 0.742 & 0.759 & 0.785 & 0.751 & 87.8 & 0.892 & 0.852 \\
Q-Insight & 0.963 & 0.964 & 0.883 & 0.788 & 0.806 & 0.760 & 87.5 & 0.900 & 0.906 \\
VisualQuality-R1 & 0.958 & 0.960 & 0.871 & 0.841 & 0.833 & 0.846 & 88.0 & 0.912 & 0.909 \\
\rowcolor{gray!15}\multicolumn{10}{c}{\textbf{TID2013}} \\
ARNIQA & 0.716 & 0.734 & 0.418 & 0.168 & 0.557 & 0.288 & 86.2 & 0.564 & 0.554 \\
MANIQA & 0.644 & 0.693 & 0.361 & 0.138 & 0.546 & 0.183 & n/a & n/a & n/a \\
LIQE & 0.688 & 0.716 & 0.375 & 0.166 & 0.558 & 0.200 & 82.7 & 0.748 & 0.678 \\
QualiCLIP & 0.663 & 0.697 & 0.354 & 0.178 & 0.561 & 0.242 & 84.3 & 0.564 & 0.582 \\
FGResQ & 0.643 & 0.681 & 0.345 & 0.135 & 0.545 & 0.181 & 82.9 & 0.606 & 0.675 \\
Q-Align & 0.799 & 0.816 & 0.535 & 0.462 & 0.664 & 0.518 & 89.2 & 0.839 & 0.762 \\
Q-ReAlign & 0.615 & 0.623 & 0.278 & 0.347 & 0.619 & 0.384 & 88.2 & 0.621 & 0.667 \\
Q-Insight & 0.746 & 0.785 & 0.487 & 0.387 & 0.637 & 0.456 & 87.9 & 0.780 & 0.733 \\
VisualQuality-R1 & 0.804 & 0.837 & 0.586 & 0.533 & 0.697 & 0.581 & 88.1 & 0.837 & 0.763 \\
\rowcolor{gray!15}\multicolumn{10}{c}{\textbf{KADID-10k}} \\
ARNIQA & 0.827 & 0.823 & 0.570 & 0.093 & 0.533 & 0.131 & 86.2 & 0.540 & 0.455 \\
MANIQA & 0.910 & 0.911 & 0.768 & 0.635 & 0.743 & 0.588 & n/a & n/a & n/a \\
LIQE & 0.834 & 0.829 & 0.572 & 0.079 & 0.528 & 0.068 & 80.8 & 0.588 & 0.612 \\
QualiCLIP & 0.781 & 0.774 & 0.477 & 0.111 & 0.538 & 0.112 & 85.5 & 0.560 & 0.473 \\
FGResQ & 0.682 & 0.684 & 0.342 & 0.054 & 0.521 & 0.046 & 82.1 & 0.658 & 0.561 \\
Q-Align & 0.938 & 0.940 & 0.819 & 0.700 & 0.757 & 0.719 & 88.9 & 0.833 & 0.787 \\
Q-ReAlign & 0.880 & 0.877 & 0.696 & 0.635 & 0.734 & 0.625 & 87.9 & 0.783 & 0.758 \\
Q-Insight & 0.894 & 0.892 & 0.702 & 0.391 & 0.639 & 0.384 & 87.5 & 0.728 & 0.678 \\
VisualQuality-R1 & 0.919 & 0.919 & 0.770 & 0.726 & 0.780 & 0.715 & 89.2 & 0.810 & 0.774 \\
\rowcolor{gray!15}\multicolumn{10}{c}{\textbf{PIPAL}} \\
ARNIQA & 0.421 & 0.403 & 0.100 & 0.057 & 0.520 & 0.066 & 88.6 & 0.399 & 0.305 \\
MANIQA & 0.647 & 0.631 & 0.312 & 0.217 & 0.574 & 0.221 & n/a & n/a & n/a \\
LIQE & 0.452 & 0.438 & 0.115 & 0.038 & 0.513 & 0.022 & 83.6 & 0.483 & 0.382 \\
QualiCLIP & 0.414 & 0.406 & 0.096 & 0.051 & 0.518 & 0.050 & 85.8 & 0.362 & 0.363 \\
FGResQ & 0.438 & 0.426 & 0.103 & 0.048 & 0.513 & 0.037 & 84.2 & 0.399 & 0.356 \\
Q-Align & 0.466 & 0.447 & 0.139 & 0.201 & 0.570 & 0.205 & 89.8 & 0.461 & 0.501 \\
Q-ReAlign & 0.288 & 0.280 & 0.037 & 0.122 & 0.541 & 0.101 & 87.8 & 0.300 & 0.375 \\
Q-Insight & 0.523 & 0.519 & 0.190 & 0.233 & 0.579 & 0.235 & 88.7 & 0.626 & 0.521 \\
VisualQuality-R1 & 0.510 & 0.508 & 0.171 & 0.246 & 0.586 & 0.240 & 89.1 & 0.577 & 0.523 \\
\bottomrule
\end{tabular}
\end{table}

\begin{table}[H]
\centering
\caption{\textbf{Rankability, spacing and embedding geometry at $\ell_{\text{mid}}$ for each dataset (b): authentic distortions and AI-generated images.} Columns as in Table~\ref{tab:app_structure_l66_a}. \emph{Mean over the eight datasets}: mean of each column over all eight datasets, as in Table~\ref{tab:structure} for $\ell_{\text{last}}$.}
\label{tab:app_structure_l66_b}
\scriptsize
\setlength{\tabcolsep}{3.5pt}
\begin{tabular}{lcccccc|ccc}
\toprule
 & \multicolumn{6}{c|}{In-dataset metrics} & \multicolumn{3}{c}{Cross-dataset axis agreement} \\
Encoder & $\mathcal{R}_\rho$ & $\mathcal{R}_r$ & RAIS & A-QEA & OR & G-QEA & $\bar\theta$ ($^\circ$) & $\bar c_\Sigma$ & $\bar{\mathcal{R}}_r^{\,\times}$ \\
\midrule
\rowcolor{gray!15}\multicolumn{10}{c}{\textbf{LIVEC}} \\
ARNIQA & 0.708 & 0.774 & 0.516 & 0.139 & 0.547 & 0.165 & 83.8 & 0.625 & 0.538 \\
MANIQA & 0.773 & 0.830 & 0.599 & 0.523 & 0.691 & 0.607 & n/a & n/a & n/a \\
LIQE & 0.869 & 0.909 & 0.736 & 0.135 & 0.547 & 0.083 & 74.0 & 0.716 & 0.677 \\
QualiCLIP & 0.743 & 0.808 & 0.590 & 0.109 & 0.538 & 0.068 & 79.6 & 0.641 & 0.567 \\
FGResQ & 0.821 & 0.897 & 0.706 & 0.097 & 0.532 & 0.089 & 75.6 & 0.666 & 0.632 \\
Q-Align & 0.904 & 0.929 & 0.782 & 0.634 & 0.731 & 0.688 & 87.7 & 0.815 & 0.762 \\
Q-ReAlign & 0.885 & 0.911 & 0.742 & 0.536 & 0.696 & 0.581 & 85.4 & 0.819 & 0.750 \\
Q-Insight & 0.859 & 0.907 & 0.726 & 0.554 & 0.702 & 0.619 & 86.2 & 0.786 & 0.722 \\
VisualQuality-R1 & 0.879 & 0.917 & 0.758 & 0.658 & 0.748 & 0.701 & 87.6 & 0.829 & 0.769 \\
\rowcolor{gray!15}\multicolumn{10}{c}{\textbf{KonIQ-10k}} \\
ARNIQA & 0.878 & 0.898 & 0.713 & 0.190 & 0.564 & 0.204 & 83.7 & 0.666 & 0.606 \\
MANIQA & 0.881 & 0.894 & 0.712 & 0.399 & 0.638 & 0.413 & n/a & n/a & n/a \\
LIQE & 0.903 & 0.921 & 0.760 & 0.057 & 0.518 & 0.024 & 71.7 & 0.703 & 0.651 \\
QualiCLIP & 0.891 & 0.905 & 0.733 & 0.079 & 0.525 & 0.028 & 77.4 & 0.638 & 0.573 \\
FGResQ & 0.865 & 0.888 & 0.682 & 0.065 & 0.519 & 0.055 & 73.0 & 0.632 & 0.565 \\
Q-Align & 0.935 & 0.951 & 0.836 & 0.715 & 0.769 & 0.771 & 88.1 & 0.749 & 0.714 \\
Q-ReAlign & 0.905 & 0.927 & 0.779 & 0.496 & 0.678 & 0.569 & 85.5 & 0.765 & 0.708 \\
Q-Insight & 0.918 & 0.937 & 0.799 & 0.668 & 0.747 & 0.723 & 87.2 & 0.779 & 0.735 \\
VisualQuality-R1 & 0.908 & 0.929 & 0.779 & 0.676 & 0.754 & 0.722 & 87.7 & 0.786 & 0.731 \\
\rowcolor{gray!15}\multicolumn{10}{c}{\textbf{SPAQ}} \\
ARNIQA & 0.906 & 0.909 & 0.752 & 0.369 & 0.629 & 0.377 & 84.0 & 0.801 & 0.734 \\
MANIQA & 0.898 & 0.902 & 0.736 & 0.666 & 0.745 & 0.680 & n/a & n/a & n/a \\
LIQE & 0.911 & 0.912 & 0.753 & 0.236 & 0.578 & 0.202 & 75.2 & 0.813 & 0.742 \\
QualiCLIP & 0.914 & 0.917 & 0.767 & 0.312 & 0.607 & 0.286 & 79.2 & 0.796 & 0.729 \\
FGResQ & 0.904 & 0.902 & 0.725 & 0.233 & 0.578 & 0.229 & 74.8 & 0.806 & 0.729 \\
Q-Align & 0.941 & 0.944 & 0.834 & 0.770 & 0.791 & 0.792 & 87.0 & 0.839 & 0.791 \\
Q-ReAlign & 0.921 & 0.926 & 0.788 & 0.690 & 0.755 & 0.708 & 84.8 & 0.892 & 0.827 \\
Q-Insight & 0.918 & 0.924 & 0.784 & 0.695 & 0.760 & 0.699 & 85.8 & 0.917 & 0.848 \\
VisualQuality-R1 & 0.922 & 0.927 & 0.789 & 0.750 & 0.784 & 0.772 & 87.6 & 0.902 & 0.839 \\
\rowcolor{gray!15}\multicolumn{10}{c}{\textbf{AGIQA-3K}} \\
ARNIQA & 0.807 & 0.866 & 0.661 & 0.204 & 0.570 & 0.278 & 86.3 & 0.654 & 0.571 \\
MANIQA & 0.806 & 0.860 & 0.660 & 0.543 & 0.693 & 0.628 & n/a & n/a & n/a \\
LIQE & 0.838 & 0.889 & 0.703 & 0.186 & 0.563 & 0.197 & 81.2 & 0.735 & 0.645 \\
QualiCLIP & 0.825 & 0.871 & 0.672 & 0.146 & 0.550 & 0.171 & 84.3 & 0.659 & 0.579 \\
FGResQ & 0.837 & 0.888 & 0.704 & 0.137 & 0.547 & 0.165 & 79.1 & 0.680 & 0.604 \\
Q-Align & 0.863 & 0.913 & 0.754 & 0.521 & 0.683 & 0.596 & 88.2 & 0.759 & 0.692 \\
Q-ReAlign & 0.850 & 0.899 & 0.722 & 0.465 & 0.661 & 0.533 & 88.6 & 0.796 & 0.712 \\
Q-Insight & 0.862 & 0.906 & 0.735 & 0.476 & 0.668 & 0.567 & 87.6 & 0.841 & 0.773 \\
VisualQuality-R1 & 0.862 & 0.912 & 0.746 & 0.508 & 0.679 & 0.589 & 87.9 & 0.842 & 0.771 \\
\rowcolor{gray!15}\multicolumn{10}{c}{\textbf{Mean over the eight datasets}} \\
ARNIQA & 0.780 & 0.798 & 0.582 & 0.186 & 0.565 & 0.237 & 85.5 & 0.612 & 0.550 \\
MANIQA & 0.814 & 0.834 & 0.623 & 0.478 & 0.674 & 0.499 & n/a & n/a & n/a \\
LIQE & 0.807 & 0.822 & 0.611 & 0.164 & 0.557 & 0.152 & 78.5 & 0.707 & 0.659 \\
QualiCLIP & 0.773 & 0.792 & 0.568 & 0.175 & 0.561 & 0.177 & 82.4 & 0.613 & 0.568 \\
FGResQ & 0.760 & 0.782 & 0.538 & 0.128 & 0.543 & 0.130 & 78.9 & 0.655 & 0.608 \\
Q-Align & 0.852 & 0.864 & 0.701 & 0.594 & 0.718 & 0.633 & 88.4 & 0.764 & 0.727 \\
Q-ReAlign & 0.783 & 0.794 & 0.598 & 0.506 & 0.684 & 0.531 & 87.0 & 0.734 & 0.706 \\
Q-Insight & 0.835 & 0.854 & 0.663 & 0.524 & 0.692 & 0.555 & 87.3 & 0.795 & 0.739 \\
VisualQuality-R1 & 0.845 & 0.864 & 0.684 & 0.617 & 0.733 & 0.646 & 88.2 & 0.812 & 0.760 \\
\bottomrule
\end{tabular}
\end{table}
\FloatBarrier

\providecommand{\Rk}{\mathcal{R}}

\FloatBarrier
\subsection{Visualising the rank-axis}
\label{app:sphere}

\begin{figure}[p]
\centering
\includegraphics[width=\linewidth]{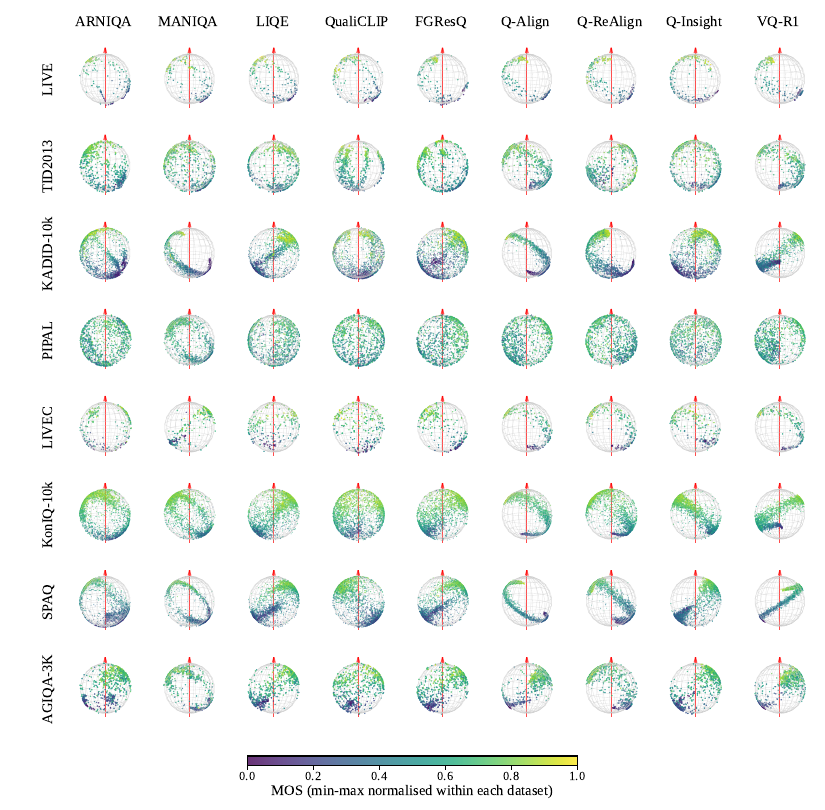}
\caption{\textbf{Test embeddings on the unit sphere around the rank-axis at $\ell_{\text{last}}$.} Rows: datasets.
Columns: encoders. The red arrow is the rank-axis, from the south pole to the north pole. Colour: MOS, min-max normalised within each dataset.
Each panel shows all test images. VQ-R1: VisualQuality-R1.}
\label{fig:sphere_grid}
\end{figure}

Rankability summarises the order along the rank-axis in one number and does not show how the test images are arranged
around it. Figure~\ref{fig:sphere_grid} gives this view for every encoder and dataset at $\ell_{\text{last}}$. For each
dataset $a$, the test embeddings are centred and projected onto an orthonormal basis formed by the unit rank-axis
$\hat{\mathbf{w}}_a$ and the top two principal components of the test embeddings after removing their component along
$\hat{\mathbf{w}}_a$. Each of the three coordinates is divided by its standard deviation over the test split, and the
resulting vector is normalised to unit length. The rank-axis is the north pole. Without the standardisation, the two
principal components dominate and almost all points lie on the equator, because the variance along the rank-axis is
small compared with that of the leading directions of the embedding space.

Where rankability is high, high-quality images lie near the north pole and low-quality images near the south pole
(for example LIVE, KADID-10k, KonIQ-10k and SPAQ). On PIPAL, the least rankable dataset ($\Rk_\rho=0.470$ on average),
the colours are mixed over the whole sphere. For the multimodal LLMs, several panels form a thin curve from south to
north (for example Q-Align and VisualQuality-R1 on SPAQ), while the single-tower encoders spread more widely around
the axis. The figure is qualitative: latitude reflects the standardised position along the rank-axis, not its share
of the total variance.

\begin{figure}[p]
\centering
\includegraphics[width=\linewidth]{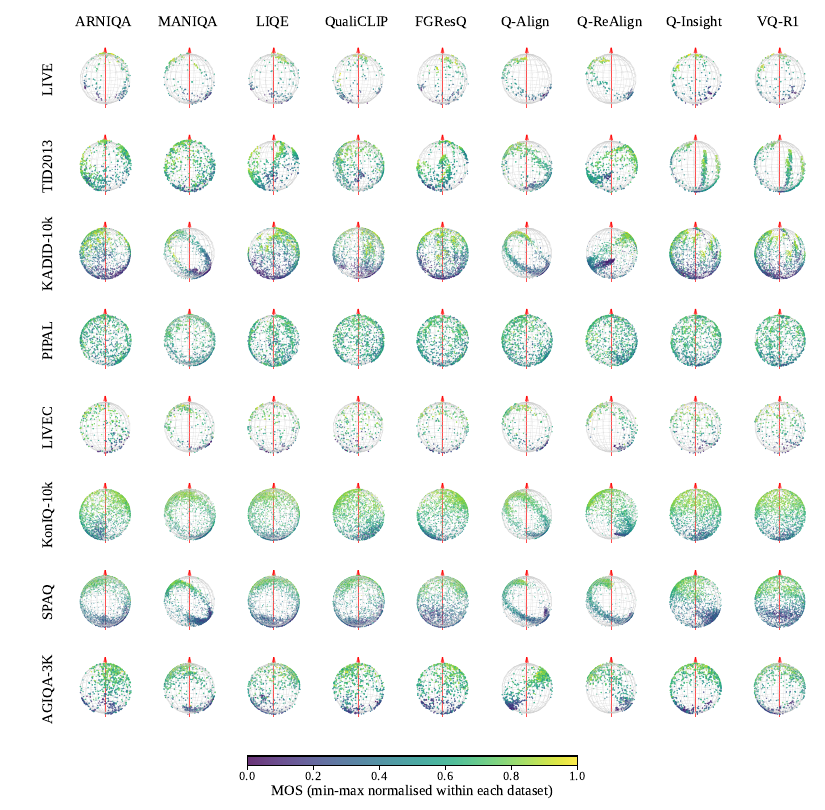}
\caption{\textbf{Test embeddings on the unit sphere around the rank-axis at $\ell_{\text{early}}$.} Layout and colour
as in Figure~\ref{fig:sphere_grid}. For Q-Insight and VisualQuality-R1, $\ell_{\text{early}}$ is vision block~15.}
\label{fig:sphere_grid_l33}
\end{figure}

\begin{figure}[p]
\centering
\includegraphics[width=\linewidth]{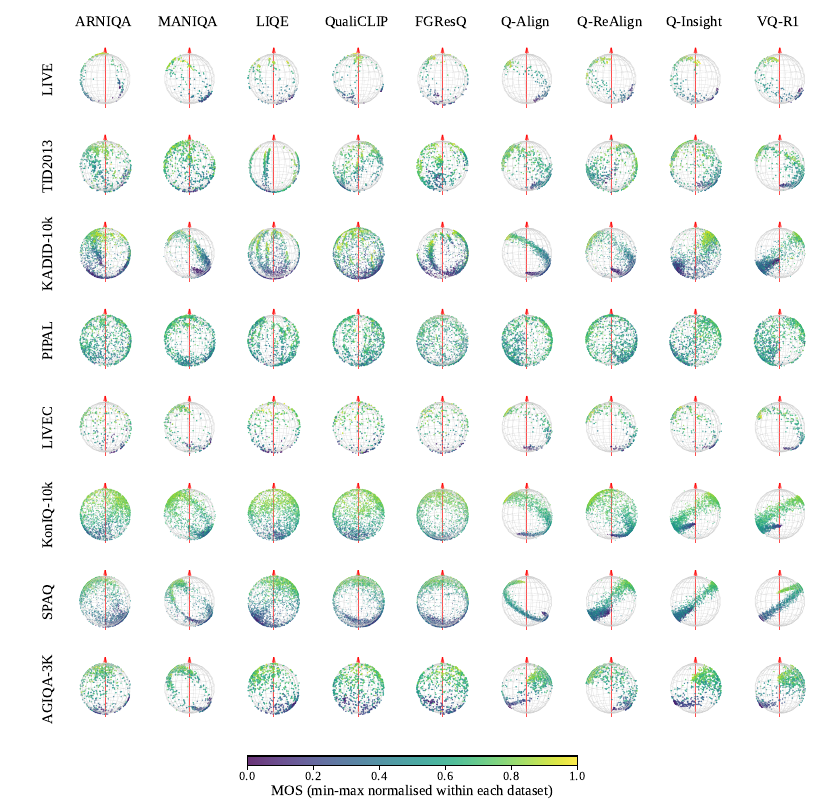}
\caption{\textbf{Test embeddings on the unit sphere around the rank-axis at $\ell_{\text{mid}}$.} Layout and colour
as in Figure~\ref{fig:sphere_grid}. For Q-Insight and VisualQuality-R1, $\ell_{\text{mid}}$ is LLM layer~21.}
\label{fig:sphere_grid_l66}
\end{figure}

Figures~\ref{fig:sphere_grid_l33} and~\ref{fig:sphere_grid_l66} give the same view at $\ell_{\text{early}}$ and
$\ell_{\text{mid}}$, with every rank-axis fit at that layer. At $\ell_{\text{early}}$, the north-south order remains on
most datasets, but the points spread more evenly over the sphere and form fewer thin curves. This is most visible for
the vision towers of Q-Insight and VisualQuality-R1, and is consistent with their low Anchor-QEA at this layer
(Section~\ref{app:structure_l33}). At $\ell_{\text{mid}}$, the panels are close to those at $\ell_{\text{last}}$.
Q-Insight and VisualQuality-R1, now read from LLM layer~21, again form thin curves from south to north (for example on
KonIQ-10k and SPAQ).

\providecommand{\Rk}{\mathcal{R}}

\subsection{\rebuttal{Feature distances versus the rank-axis}}
\label{app:fr_distance}

Full-reference measures such as LPIPS~\citep{zhang2018lpips}, DISTS~\citep{ding2022dists} and
DeepDC~\citep{zhu2023deepdc} compare a distorted image with its reference through a distance between deep features,
whereas the rank-axis uses a single direction. To relate the two, we extract the features of the reference images of
LIVE, TID2013 and KADID-10k with the same encoder, layer and checkpoint as the distorted images. Let $f_d$ and $f_r$
denote the features of a distorted image and of its reference. We project the displacement $f_d-f_r$ onto the
rank-axis $\hat{\mathbf{w}}$ of the same dataset and compute LPIPS, DISTS and DeepDC on the same test pairs of the
canonical split. Table~\ref{tab:fr_distance} reports the results, averaged over the 27 IQA representations. The
projection onto the rank-axis predicts quality better than the three full-reference measures on all three datasets.
The rank-axis therefore isolates the quality-related part of the feature change caused by a distortion.

\begin{table}[H]
\centering
\small
\caption{\textbf{Feature distances versus the rank-axis.} Spearman rank correlation coefficient (SRCC) with the mean
opinion score (MOS) on the test pairs; the rank-axis row is averaged over the 27 IQA representations. $f_d$, $f_r$:
features of the distorted and reference images. W.\ mean: mean weighted by the number of test pairs. LPIPS: learned
perceptual image patch similarity; DISTS: deep image structure and texture similarity; DeepDC: deep distance
correlation.}
\label{tab:fr_distance}
\begin{tabular}{lcccc}
\toprule
SRCC & LIVE & TID2013 & KADID-10k & W.\ mean \\
\midrule
Rank-axis, $\hat{\mathbf{w}}^\top(f_d-f_r)$ & 0.960 & 0.841 & 0.897 & 0.889 \\
LPIPS (AlexNet)                             & 0.914 & 0.731 & 0.823 & 0.810 \\
DISTS                                       & 0.955 & 0.721 & 0.819 & 0.808 \\
DeepDC                                      & 0.945 & 0.706 & 0.834 & 0.815 \\
\bottomrule
\end{tabular}
\end{table}
\FloatBarrier

\section{Proof of Proposition~\ref{prop:rais}}
\label{app:proofs}

\begin{proof}
Let $y,y'$ be independent copies of the label, $\Delta=|y-y'|$ and $\delta=|g(y)-g(y')|$. Because $y$ is continuous,
so is $\Delta$; because $g$ is strictly monotone, $g(y)$ is continuous and hence so is $\delta$.

($\Leftarrow$) If $g(u)=\gamma u+\eta$ with $\gamma\neq0$, then $\delta=|\gamma|\Delta$ is a strictly increasing
function of $\Delta$, so $\RAIS=1$.

($\Rightarrow$) For continuous random variables, Spearman correlation equals $1$ if and only if they are comonotone,
i.e.\ $F_\delta(\delta)=F_\Delta(\Delta)$ almost surely, where $F_\delta,F_\Delta$ are their distribution functions.
Hence $\delta=h(\Delta)$ almost surely with $h=F_\delta^{-1}\circ F_\Delta$ nondecreasing, which is all we use below. Let $H(u,u')=|g(u)-g(u')|$, which is continuous
on $I\times I$.

\emph{Step 1: $H(u,u+t)$ does not depend on $u$.} Take $u,v,t$ with $u,u+t,v,v+t$ in the interior of $I$ and suppose
$H(u,u+t)>H(v,v+t)$. By continuity there are open neighbourhoods $N_1\ni(u,u+t)$ and $N_2\ni(v,v+t)$ with
$\inf_{N_1}H>\sup_{N_2}H$. The sets $N_1\cap\{|u-u'|<t\}$ and $N_2\cap\{|u-u'|>t\}$ are nonempty and open, so they
have positive probability because the support of the labels is $I$. Choosing points in them outside the null set on
which $H\neq h(|u-u'|)$ yields pairs with a smaller quality gap but a larger distance, contradicting the monotonicity
of $h$. The reverse inequality is excluded symmetrically, and continuity extends the equality to the boundary of $I$.

\emph{Step 2: $g$ is affine.} Replacing $g$ by $-g$ if necessary, which leaves $H$ unchanged, assume $g$ is
increasing. By Step~1, $k(t)=g(u+t)-g(u)$ does not depend on $u$, so $k(t_1+t_2)=k(t_1)+k(t_2)$ whenever $u,u+t_1,u+t_1+t_2\in I$.
Since $k$ is continuous, this restricted Cauchy equation forces $k(t)=\gamma t$ for some $\gamma>0$ (positive because
$g$ is strictly increasing), and hence $g(u)=g(u_0)+\gamma(u-u_0)$ for all $u,u_0\in I$.
\end{proof}

\providecommand{\Rk}{\mathcal{R}}

\section{Experimental details}
\label{app:setup}

This section gives the full experimental details summarised in Section~\ref{sec:setup}. Table~\ref{tab:datasets}
lists the eight benchmarks with their splits, and Table~\ref{tab:encoders} lists the nine encoders with the training
data of each checkpoint and the extracted layers. Section~\ref{app:encoders} describes the extracted modules of
each encoder.

\paragraph{Datasets and splits.}
We use eight IQA benchmarks from four IQA dataset categories (Table~\ref{tab:datasets}).
\emph{Synthetic distortions}: LIVE~\citep{sheikh2006live}, TID2013~\citep{ponomarenko2013tid2013} and KADID-10k~\citep{lin2019kadid10k}.
\emph{Restoration and GAN outputs}: PIPAL~\citep{pipal}.
\emph{Authentic, in-the-wild distortions}: LIVE Challenge (LIVEC)~\citep{livec},
KonIQ-10k~\citep{hosu2020koniq10k} and SPAQ~\citep{fang2020spaq}.
\emph{AI-generated images}: AGIQA-3K~\citep{li2023agiqa3k}.
Every quality label is converted to MOS convention (LIVE's DMOS is negated) and min-max scaled to $[0,1]$ within its
dataset. Since all metrics are invariant to positive affine transformations of the labels, this scaling only
fixes the direction of ``better'' quality.
We use one fixed train/test split per dataset for all encoders. KonIQ-10k uses its official split. As PIPAL's test set
is not public, its official validation set serves as the test set. For the other datasets we use the fixed-seed
(seed $123$) folds distributed with IQA-PyTorch. For LIVE and TID2013 these folds also include a validation part,
which we merge into train. This gives roughly $8{:}2$ train/test splits everywhere (LIVE: $589/190$). We built an
$8{:}2$ split for AGIQA-3K with the same protocol. KonIQ-10k's official validation set is likewise merged into its train split. No split shares images,
and TID2013's splits also share no reference scenes. Rank-axes are fit on the train
split, and all reported results are computed on the test split.

\paragraph{Encoders.}
We study nine publicly released IQA models (Table~\ref{tab:encoders}) that cover the main design families.
(i)~\emph{Classic deep neural networks}: ARNIQA~\citep{arniqa}, a ResNet-50 trained self-supervised on distortion manifolds,
with one linear regressor per dataset; and MANIQA~\citep{yang2022maniqa}, a ViT-B/8 with Swin refinement blocks and one
checkpoint trained per dataset.
(ii)~\emph{CLIP-based models}: LIQE~\citep{liqe} (ViT-B/32, multitask vision-language training),
QualiCLIP~\citep{agnolucci2024qualiclip} (RN50, opinion-unaware) and FGResQ~\citep{fgresq} (two ViT-B/16 towers trained on
restoration quality).
(iii)~\emph{Multimodal LLMs}: Q-Align~\citep{qalign} (mPLUG-Owl2, LLaMA-2 7B) and Q-ReAlign~\citep{qrealign}
(Qwen3.5-VL, 0.8B), both trained on discrete rating levels; and Q-Insight~\citep{qinsight} and
VisualQuality-R1~\citep{visualqualityr1} (Qwen2.5-VL 7B, trained with reinforcement learning).
We use the single general-purpose pre-trained model checkpoint for LIQE: \texttt{mix}; Q-Align:
\texttt{one-align}; Q-ReAlign: \texttt{Mini-0.8B}. A dataset counts as \emph{in-distribution} for an encoder when it
is in that checkpoint's training data (marked $^\ast$ in Tables~\ref{tab:rankability} and~\ref{tab:rankability_mllm}). Every other dataset is
out-of-distribution (OOD) for that encoder.

\paragraph{Feature extraction.}
Each image goes through one forward pass at the model's native preprocessing, except that MANIQA
uses a single crop instead of its usual 20 (Section~\ref{app:encoders}). For every encoder we extract an early layer
($\ell_{\text{early}}$), a middle layer ($\ell_{\text{mid}}$) and the input of the scoring head ($\ell_{\text{last}}$).
For the single-tower encoders (ARNIQA, MANIQA, LIQE, QualiCLIP, FGResQ) with $L$ blocks, $\ell_{\text{early}}$ and
$\ell_{\text{mid}}$ are blocks $\mathrm{round}(p\,(L-1))$ for $p=0.33$ and $p=0.66$. For Q-Align and Q-ReAlign they
are language-model layers 10 and 21 of 32, and 8 and 15 of 24. For Q-Insight and VisualQuality-R1, which share the Qwen2.5-VL architecture, $\ell_{\text{early}}$ is
vision block 15, before the language model, and $\ell_{\text{mid}}$ is language-model layer 21.
Spatial and token dimensions are mean-pooled. For MLLMs, language-model features are the hidden state of the last
prompt token, just before the rating is produced. For Q-Align, Q-Insight and VisualQuality-R1 we also extract the vision-tower output that is fed
to the LLM ($\ell_{\text{vis}}$), and for ARNIQA the head input weighted by its regressor ($\ell_{\text{w}}$;
Section~\ref{app:encoders}). This gives 31 representations each extracted for all
images across 8 datasets.

\paragraph{Rank-axis.}
For a representation and a source dataset $a$, the rank-axis is estimated by the ridge-regression direction~\citep{ridge}
$(\mathbf{w}_a,\beta_a)=\arg\min_{\mathbf{w},\beta}\|\mathbf{y}_a^{\text{tr}}-\mathbf{X}_a^{\text{tr}}\mathbf{w}-\beta\mathbf{1}\|_2^2+\alpha\|\mathbf{w}\|_2^2$
(Eq.~(\ref{eq:axis})), fit on the train split. $\alpha\in\{10^{-1},\dots,10^{4}\}$ (12 log-spaced values) is chosen by efficient leave-one-out
cross-validation. We use the unit-norm direction $\hat{\mathbf{w}}_a=\mathbf{w}_a/\|\mathbf{w}_a\|$. The projection
score of a test image is $s=\mathbf{x}^\top\hat{\mathbf{w}}_a$. The rank-axis is a single linear direction, with no
nonlinearity and no feature re-weighting beyond the ridge penalty.

\paragraph{Estimation of the metrics.}
All metrics are computed on the test split, and the sample sizes below are upper limits. RAIS
(Eq.~(\ref{eq:rais})) and Global-QEA (Eq.~(\ref{eq:gqea})) share the same pairs of test images: all pairs, or at most
$700{,}000$ pairs sampled uniformly without replacement. In Anchor-QEA (Eq.~(\ref{eq:qea})), every test image serves
as an anchor and is compared with all other test images, or with at most $1{,}000$ of them sampled at random. The
ordering rate (Eq.~(\ref{eq:or})) uses $100{,}000$ random triplets. The pair and neighbour limits apply only to the
three largest test sets (KADID-10k, KonIQ-10k and SPAQ); all other test sets are used in full.

\paragraph{Cross-dataset transfer.}
Cross-dataset analyses require one feature space for all datasets and therefore exclude MANIQA (one
checkpoint per dataset) and ARNIQA's regressor-weighted feature $\ell_{\text{w}}$ (Section~\ref{app:encoders}). This leaves 27 representations $\times$ 56
ordered dataset pairs $=1{,}512$ transfer pairs.

\paragraph{Fine-tuned heads.}
As a reference we report the SRCC of each encoder's own scoring head, evaluated with its official inference code on
the same test splits. For ARNIQA and MANIQA we use the head trained on the target dataset (ARNIQA ships none for PIPAL
or AGIQA-3K). We use the single released checkpoint for all other encoders.

\paragraph{Caveats.}
\label{app:caveats}
Only KonIQ-10k has an official test split, and the fine-tuned heads were trained on their authors' splits. The fine-tuned-head results are therefore a reference, not a controlled
baseline.
TID2013's test split contains only 5 of its 25 reference scenes; its results therefore have high variance. The ridge penalty
is chosen by image-level leave-one-out, which can overfit to scene content on TID2013 at intermediate layers.
Scene-grouped cross-validation gives more stable values there. LIQE, Q-Align, Q-ReAlign, Q-Insight and
VisualQuality-R1 have seen some of our datasets during training ($^\ast$ in Tables~\ref{tab:rankability} and~\ref{tab:rankability_mllm}), which
inflates their numbers on those datasets. MANIQA is excluded from every cross-dataset analysis because its feature
space differs per dataset.

\begin{table}[!htbp]
\centering
\caption{\textbf{Benchmark datasets.} All scores are converted to MOS convention (higher is better) and
min-max scaled to $[0,1]$. Rank-axes are fit on the train split only and every metric is reported on the
test split. Folds use seed 123. $^\dagger$PIPAL's official test set is not public; its official validation set is
used as test. $^\ddagger$The split's validation part is merged into train.}
\label{tab:datasets}
\small
\setlength{\tabcolsep}{4pt}
\resizebox{\linewidth}{!}{%
\begin{tabular}{llcrrrl}
\toprule
Dataset & Content & Label & \#Images & \#Train & \#Test & Split \\
\midrule
LIVE & Synthetic & DMOS & 779 & 589 & 190 & IQA-PyTorch fold$^\ddagger$ \\
TID2013 & Synthetic & MOS & 3{,}000 & 2{,}400 & 600 & IQA-PyTorch fold$^\ddagger$ \\
KADID-10k & Synthetic & MOS & 10{,}125 & 8{,}000 & 2{,}125 & IQA-PyTorch fold \\
PIPAL & Restoration / GAN & MOS & 24{,}200 & 23{,}200 & 1{,}000 & official$^\dagger$ \\
LIVEC & Authentic & MOS & 1{,}155 & 925 & 230 & IQA-PyTorch fold \\
KonIQ-10k & Authentic & MOS & 10{,}073 & 8{,}058 & 2{,}015 & official$^\ddagger$ \\
SPAQ & Authentic (smartphone) & MOS & 11{,}125 & 8{,}900 & 2{,}225 & IQA-PyTorch fold \\
AGIQA-3K & AI-generated & MOS & 2{,}982 & 2{,}386 & 596 & ours \\
\bottomrule
\end{tabular}}
\end{table}

\begin{table}[!htbp]
\centering
\caption{\textbf{Pre-trained encoders.}  For each encoder we extract features at an early and a middle
layer ($\ell_{\text{early}}$, $\ell_{\text{mid}}$; defined per encoder in the text) and the representation right before
the scoring head ($\ell_{\text{last}}$). Tokens are mean-pooled; MLLM language-model layers use the hidden state of the last
prompt token. For the three large MLLMs we also extract the vision-tower output ($\ell_{\text{vis}}$).}
\label{tab:encoders}
\scriptsize
\setlength{\tabcolsep}{3pt}
\resizebox{\linewidth}{!}{%
\begin{tabular}{lllll}
\toprule
Encoder & Family & Backbone & Training data of the checkpoint & $\ell_{\text{early}}$ / $\ell_{\text{mid}}$ / $\ell_{\text{last}}$ (dim) \\
\midrule
ARNIQA & Self-sup.\ CNN & ResNet-50 & KADIS-700k (SSL) + per-dataset linear head & L2 / L3 / pool (1024 / 2048 / 4096) \\
MANIQA & ViT + Swin & ViT-B/8 + 2$\times$Swin & one checkpoint per dataset & ViT-8 / Swin-1 / pre-head (768 / 768 / 384) \\
LIQE & CLIP & CLIP ViT-B/32 & LIVE, CSIQ, KADID, BID, LIVEC, KonIQ & blk 4 / blk 7 / proj (768 / 768 / 512) \\
QualiCLIP & CLIP & CLIP RN50 & KonIQ images, opinion-unaware & L2 / L3 / attn-pool (512 / 1024 / 1024) \\
FGResQ & CLIP & 2$\times$CLIP ViT-B/16 & FGRestore (restoration) & blk 4 / blk 7 / pre-head (768 / 768 / 2304) \\
Q-Align & MLLM & mPLUG-Owl2 (LLaMA-2 7B) & KonIQ, SPAQ, KADID, AVA, LSVQ & LLM 10 / 21 / last (4096); ViT (1024) \\
Q-ReAlign & MLLM & Qwen3.5-VL 0.8B & KonIQ, SPAQ, KADID, AGIQA-20K, AVA, LSVQ & LLM 8 / 15 / last (1024) \\
Q-Insight & MLLM (RL) & Qwen2.5-VL 7B & KonIQ (GRPO) & ViT 15 / LLM 21 / last (1280 / 3584 / 3584); ViT (3584) \\
VisualQuality-R1 & MLLM (RL) & Qwen2.5-VL 7B & KADID (RL-to-rank) & ViT 15 / LLM 21 / last (1280 / 3584 / 3584); ViT (3584) \\
\bottomrule
\end{tabular}}
\end{table}

\providecommand{\unsure}[1]{\textcolor{red}{#1}}

\section{Encoder architectures and extracted layers}
\label{app:encoders}

This section describes, for each encoder, the checkpoint we use, its architecture, and the exact modules whose
outputs we extract as $\ell_{\text{early}}$, $\ell_{\text{mid}}$, $\ell_{\text{last}}$ (and $\ell_{\text{vis}}$ or $\ell_{\text{w}}$
where applicable). For the single-tower encoders (ARNIQA, MANIQA, LIQE, QualiCLIP, FGResQ), the depth is the sequence
of transformer or residual blocks in execution order, and $\ell_{\text{early}}$ and $\ell_{\text{mid}}$ are blocks
$\mathrm{round}(p\,(L-1))$ for $p=0.33,0.66$ in that sequence (0-indexed). For the MLLMs they are given explicitly
below. In all cases, $\ell_{\text{last}}$ is the input of the scoring head. Token and spatial dimensions
are mean-pooled (the CLS token is included where present), and every feature is stored as one float32 vector per
image. All weights are frozen and every image is processed in a single deterministic forward pass.
Table~\ref{tab:app_layers} summarises the extracted modules.

\begin{table}[!htbp]
\centering
\caption{\textbf{Extracted modules.} Module names follow the released implementations (IQA-PyTorch for ARNIQA,
MANIQA, LIQE, QualiCLIP and FGResQ; HuggingFace for the MLLMs). Blocks are 0-indexed. ``Last tok.'': hidden state of
the last prompt token.}
\label{tab:app_layers}
\scriptsize
\setlength{\tabcolsep}{3pt}
\resizebox{\linewidth}{!}{%
\begin{tabular}{llllll}
\toprule
Encoder & Depth $L$ & $\ell_{\text{early}}$ & $\ell_{\text{mid}}$ & $\ell_{\text{last}}$ & Extra \\
\midrule
ARNIQA & 16 bottlenecks & \texttt{layer2.2} (2 scales, 1024) & \texttt{layer3.3} (2 scales, 2048) & avg-pool, 2 scales (4096) & $\ell_{\text{w}}$ (4096) \\
MANIQA & 24 blocks & \texttt{vit.blocks.8} (768) & \texttt{swin1.layers.0.blocks.1} (768) & \texttt{swintransformer2} (384) & n/a \\
LIQE & 12 blocks & \texttt{resblocks.4} (768) & \texttt{resblocks.7} (768) & \texttt{visual} proj.\ (512) & n/a \\
QualiCLIP & 16 bottlenecks & \texttt{layer2.2} (512) & \texttt{layer3.3} (1024) & \texttt{attnpool} (1024) & n/a \\
FGResQ & 12 blocks & \texttt{encoder.layers.4} (768) & \texttt{encoder.layers.7} (768) & head input (2304) & n/a \\
Q-Align & 32 LLM layers & LLM layer 10, last tok.\ (4096) & LLM layer 21, last tok.\ (4096) & final norm, last tok.\ (4096) & ViT mean (1024) \\
Q-ReAlign & 24 LLM layers & LLM layer 8, last tok.\ (1024) & LLM layer 15, last tok.\ (1024) & final norm, last tok.\ (1024) & n/a \\
Q-Insight & n/a & ViT block 15 (1280) & LLM layer 21, last tok.\ (3584) & final norm, last tok.\ (3584) & merger mean (3584) \\
VisualQuality-R1 & n/a & ViT block 15 (1280) & LLM layer 21, last tok.\ (3584) & final norm, last tok.\ (3584) & merger mean (3584) \\
\bottomrule
\end{tabular}}
\end{table}

\paragraph{ARNIQA~\citep{arniqa}.}
A single ResNet-50 encoder (torchvision layout, \texttt{fc} removed) shared across datasets, plus one linear regressor
$\mathbb{R}^{4096}\!\to\!\mathbb{R}$ per dataset. \unsure{The encoder is trained self-supervised on KADIS-700k by
contrasting images with the same synthetic degradation; the regressors are then fit on each IQA dataset with the
encoder frozen.} Each image is encoded twice, at full resolution and after $2\times$ downsampling, and the two pooled
outputs are concatenated before the regressor. Counting the $3+4+6+3=16$ bottleneck blocks of \texttt{layer1}-\texttt{layer4}
as the depth, $\ell_{\text{early}}$ is \texttt{layer2.2} and $\ell_{\text{mid}}$ is \texttt{layer3.3}. At both layers we average-pool
each scale and concatenate the two scales ($2\times512$ and $2\times1024$ dimensions). $\ell_{\text{last}}$ is the
encoder output after average pooling; as in ARNIQA's own forward pass, each scale is $\ell_2$-normalised and the two
are concatenated ($2\times2048=4096$), which makes $\ell_{\text{last}}$ exactly the regressor's input. $\ell_{\text{w}}$ is
$\ell_{\text{last}}$ multiplied elementwise by the regressor weights of the dataset; summing its entries and adding
the bias gives ARNIQA's score. Since no regressor is released for PIPAL or AGIQA-3K, $\ell_{\text{w}}$ uses KonIQ-10k's
regressor for these two datasets.

\paragraph{MANIQA~\citep{yang2022maniqa}.}
A ViT-B/8 backbone followed by two refinement stages, each consisting of two transposed-attention blocks (TAB) and a
Swin Transformer with depths $(2,2)$, and a patch-wise score and weight head. \unsure{The Swin stages act on the
concatenated outputs of four intermediate ViT blocks.} Counting 12 ViT blocks, 2 TABs, 4 Swin blocks, 2 TABs and 4 Swin
blocks gives $L=24$. Accordingly, $\ell_{\text{early}}$ is ViT block~8 (785 tokens $\times$ 768, including CLS) and $\ell_{\text{mid}}$ is the
second block of the first Swin layer of stage~1 (784 tokens $\times$ 768). $\ell_{\text{last}}$ is the output of the
second Swin stage ($384\times28\times28$), average-pooled to 384 dimensions. MANIQA normally averages 20 crops of
$224\times224$ at test time; we use a single crop, which with IQA-PyTorch's uniform cropping is the top-left
$224\times224$ window (images with a side shorter than 224 are first upsampled). There is one checkpoint per dataset: the released ones for
KonIQ-10k, KADID-10k and PIPAL, and checkpoints we trained with IQA-PyTorch on our train splits for LIVE, TID2013,
LIVEC, SPAQ and AGIQA-3K. The residual scale of the Swin blocks is set to the value each checkpoint was trained with
($0.8$ for the released KonIQ-10k and KADID-10k checkpoints, $0.13$ otherwise).

\paragraph{LIQE~\citep{liqe}.}
A CLIP model with a ViT-B/32 image tower (12 blocks, width 768) that scores an image by matching its embedding against
fixed text prompts. We use the multitask \texttt{mix} checkpoint for every dataset. It was trained jointly on
quality, scene and distortion-type prompts over LIVE, CSIQ, KADID-10k, BID, LIVEC and KonIQ-10k; TID2013 is used
only as a cross-dataset test set in the original work~\citep{liqe} and is therefore out-of-distribution for LIQE. At test time the image
is split into up to 15 overlapping $224\times224$ patches that are encoded as one batch. $\ell_{\text{early}}$ and $\ell_{\text{mid}}$
are the outputs of residual blocks~4 and~7, averaged over the 50 tokens and then over patches; $\ell_{\text{last}}$ is
the 512-dimensional projected image embedding (before $\ell_2$ normalisation and text matching), averaged over patches.

\paragraph{QualiCLIP~\citep{agnolucci2024qualiclip}.}
A CLIP model with a ResNet-50 image tower (CLIP's \texttt{ModifiedResNet}: a three-convolution stem, the same
$3+4+6+3$ bottleneck layout as ARNIQA, and attention pooling instead of average pooling). \unsure{It is trained
without human opinion scores, by ranking synthetically degraded versions of KonIQ-10k images against antonym text
prompts.} We use the base \texttt{qualiclip} checkpoint (no learned prompts) for every dataset. The image is encoded
once, without patching. $\ell_{\text{early}}$ and $\ell_{\text{mid}}$ are \texttt{layer2.2} and \texttt{layer3.3}, globally
average-pooled (512 and 1024 dimensions), and $\ell_{\text{last}}$ is the 1024-dimensional attention-pooled image
embedding that is matched against the prompts.

\paragraph{FGResQ~\citep{fgresq}.}
Two CLIP ViT-B/16 image towers and a linear quality head, with one checkpoint for all datasets. \unsure{The second
tower encodes degradation information and is trained on fine-grained restoration-quality data (FGRestore).} We
extract from the main tower, which has 12 encoder layers: $\ell_{\text{early}}$ and $\ell_{\text{mid}}$ are layers~4 and~7 (197 tokens
$\times$ 768, mean-pooled). $\ell_{\text{last}}$ is the input of the quality head, the concatenation of the pooled
CLIP feature, a task embedding and their sum ($3\times768=2304$).

\paragraph{Q-Align~\citep{qalign}.}
mPLUG-Owl2: a CLIP ViT-L/14 vision tower at $448\times448$, a visual abstractor, and a LLaMA-2 7B language model
(32 layers, hidden size 4096). We use the \texttt{one-align} checkpoint, trained on KonIQ-10k, SPAQ, KADID-10k, AVA
and LSVQ. Images are padded to a square with the CLIP mean colour, as in Q-Align's own preprocessing. The score is
read from the logits of the rating words at the last prompt token. Every LLM feature is therefore the hidden state of that
token (mean-pooling would mix in image tokens). $\ell_{\text{early}}$ and $\ell_{\text{mid}}$ are the outputs of LLM layers~10 and~21,
and $\ell_{\text{last}}$ is the output of the final RMSNorm, the input of the language-model head. $\ell_{\text{vis}}$
is the vision tower's last hidden state, mean-pooled over tokens (1024 dimensions); in mPLUG-Owl2 it is passed
through the visual abstractor before reaching the LLM.

\paragraph{Q-ReAlign~\citep{qrealign}.}
We use the \texttt{Mini-0.8B} checkpoint, whose language model is a \unsure{Qwen3.5} decoder with 24 layers and hidden
size 1024. \unsure{It is trained on KonIQ-10k, SPAQ, KADID-10k, AGIQA-20K, AVA and LSVQ with discrete rating levels.}
As for Q-Align, the score comes from the logits at the last prompt token (``\ldots The quality of the image is''),
and all features are that token's hidden state: decoder layers~8 and~15 for $\ell_{\text{early}}$ and $\ell_{\text{mid}}$, and the final
RMSNorm output for $\ell_{\text{last}}$. We do not extract its vision tower.

\paragraph{Q-Insight~\citep{qinsight} and VisualQuality-R1~\citep{visualqualityr1}.}
Both are Qwen2.5-VL 7B models, with a vision transformer of hidden size 1280, a patch merger that maps vision tokens
to the LLM width, and a language model of hidden size 3584 \unsure{(32 vision blocks and 28 LLM layers)}. We use
Q-Insight's \texttt{score\_degradation} checkpoint \unsure{(trained with GRPO on KonIQ-10k)} and the released
VisualQuality-R1 checkpoint \unsure{(trained with reinforcement learning to rank on KADID-10k)}. Images are processed
at the Qwen2.5-VL processor's native dynamic resolution. Each image is passed once through the model together with
the model's own rating prompt, without generation. Since both models emit their rating after a generated reasoning
chain (Q-Insight) or answer tag (VisualQuality-R1), the last-prompt-token features describe the state \emph{before}
any tokens are generated. Because the two models share an architecture, we extract the same modules from both:
$\ell_{\text{early}}$ is the output of vision block~15, mean-pooled over tokens (1280 dimensions), $\ell_{\text{mid}}$ is LLM layer~21
at the last prompt token, $\ell_{\text{last}}$ is the final normalised LLM hidden state at the last prompt token, and
$\ell_{\text{vis}}$ is the patch-merger output, i.e.\ the visual tokens the LLM receives, mean-pooled (3584
dimensions). Thus $\ell_{\text{early}}$ lies in the vision tower, before the language model, and $\ell_{\text{mid}}$ in
the language model.


\section{Extended related work}
\label{app:related-work}

\paragraph{Rankability and ordinal structure in embeddings.}
Sonthalia et al.\ formalise \emph{rankability} as a property of visual embeddings: given an encoder $f$ and a continuous attribute $A$, the model is rankable if there exists a linear \emph{rank-axis} $v_A$ such that the projection $v_A^\top f(x)$ preserves the ground-truth order of $A(x)$ across a dataset \citep{sonthalia2025rankability}. Their study covers seven encoders and nine datasets for attributes including age, crowd count, head pose angles, image aesthetics, and recency, and shows that many modern embeddings are inherently rankable, often from very sparse supervision (extreme pairs). OrdinalCLIP introduces a differentiable prompting method that adapts CLIP for ordinal regression, constructing learnable rank embeddings that enforce numerical continuity for age estimation and aesthetic assessment \citep{ordinalclip2022}. Follow-up work such as L2RCLIP further refines language-driven ordering alignment by learning rank prompts and cross-modal ordinal pairwise losses, improving ordering accuracy on age, historical image dating, and aesthetics \citep{l2rclip2023}. Rank-N-Contrast generalises ranking objectives to continuous regression by defining a contrastive loss that pulls together embeddings of similar-label samples and pushes apart dissimilar-label samples proportionally to their label differences, yielding continuous representations where distances encode both order and magnitude \citep{zha2023ranknc}. 

\paragraph{IQA datasets and classical FR/NR metrics.}
IQA has a long history of benchmark datasets and hand-crafted metrics. LIVE, TID2013, KADID-10k, KonIQ-10k, SPAQ, and AVA are widely used datasets that span synthetic distortions, authentic in-the-wild degradations, smartphone photography, and aesthetic quality \citep{sheikh2006live,ponomarenko2013tid2013,lin2019kadid10k,hosu2020koniq10k,fang2020spaq,murray2012ava}. Classical full-reference metrics such as SSIM and MS-SSIM measure structural similarities between reference and distorted images across luminance, contrast, and structure, and remain standard baselines for evaluating image processing algorithms \citep{wang2004ssim,wang2003msssim}. Reduced-reference methods like RRED use entropic differences of subband coefficients to quantify distortion while only partially accessing the reference \citep{soundararajan2011rred}. Blind/no-reference IQA developed through natural scene statistics models, including BRISQUE and BLIINDS, which rely on distributions of locally normalized luminance or DCT coefficients to produce distortion-generic quality scores without a reference \citep{mittal2012brisque,saad2012bliinds}. NIMA shifts toward learned perceptual metrics by training deep networks to predict opinion score distributions on AVA and TID2013, demonstrating that deep models can capture subjective quality beyond hand-crafted indices \citep{talebi2018nima}. Opinion-unaware NSS-based metrics such as NIQE provide further baselines that operate without MOS labels, and recent work on global statistical and global awareness features extends NSS ideas to coarser-scale descriptors \citep{mittal2013niqe,varga2021globalstat_iqa,hu2024global_awareness_iqa}. 

\paragraph{Deep NR-IQA architectures.}
Deep learning has produced a wide range of NR-IQA architectures on the above datasets. Bosse et al.\ propose deep neural network approaches for NR and FR IQA, in which patch-wise CNN features and learned weights are aggregated into global scores, forming the WaDIQaM family of BIQA baselines
\citep{bosse2018deep_iqa}. Kim and Lee introduce DeepQA, a CNN-based FR-IQA framework that learns human visual sensitivity directly from IQA databases, showing the potential of end-to-end modeling of FR distortions \citep{kim2017deepqa}. Zhang et al.\ propose DBCNN, a deep bilinear CNN with two streams for synthetic and authentic distortions, fused via bilinear pooling, achieving state-of-the-art blind IQA performance across multiple synthetic and authentic datasets \citep{zhang2020blind}. MUSIQ and MANIQA use multi-scale transformers and multi-dimension attention networks respectively, yielding strong NR-IQA results on large in-the-wild benchmarks \citep{ke2021musiq,yang2022maniqa}. MetaIQA introduces a meta-learning framework to improve cross-dataset generalisation, while multimodal dense CNNs and intermediary-enhancement BIQA models explicitly target robustness on authentic distortions \citep{zhu2020metaiqa,jiang2023multimodal_dense,song2022authentic_biqa}. 

\paragraph{CLIP-based and opinion-unaware IQA.}
Pretrained vision-language encoders, especially CLIP, have recently been repurposed for NR-IQA without task-specific training. CLIP-IQA shows that carefully designed antonym prompts (e.g.\ ``good photo'' vs.\ ``bad photo'') can be used to derive zero-shot quality scores that correlate well with MOS on aesthetics and IQA datasets \citep{wang2023exploring}. Miyata's interpretable CLIP IQA method uses multiple antonym-prompt pairs targeting specific perceptual attributes (sharpness, noise, brightness), together with a prompt pairing strategy, to produce both quality scores and explanations \citep{miyata2023antonymiqa}. QualiCLIP introduces a quality-aware image-text alignment strategy that fine-tunes CLIP to rank synthetically degraded images by distortion severity using quality-related antonym prompts, while enforcing representation consistency across content and severity levels in an opinion-unaware manner \citep{agnolucci2024qualiclip}. DSMix proposes a distortion-induced sensitivity map-based pretraining that improves CLIP/ViT-based NR-IQA by emphasizing distortion-sensitive regions during training, and ATTIQA develops an attribute-aware pretraining framework that uses CLIP guidance to extract quality-related attributes and construct generalizable quality features \citep{shi2024dsmix,kwon2024attiqa}. MA-CLIP demonstrates that CLIP feature magnitude carries robust quality signal and proposes a dual-cue NR-IQA combining cosine similarity with magnitude and confidence weighting \citep{liao2026maclip}. Recent VL/LMM-based IQA methods push this further: Grounding-IQA integrates multimodal referring and grounding into IQA, introducing GIQA-DES and GIQA-VQA subtasks and a GIQA-160K dataset for fine-grained, region-aware quality assessment \citep{chen2024grounding}. SEAGULL uses a vision-language model together with SAM-generated masks and a mask-based feature extractor to assess region-of-interest quality, and constructs SEAGULL-100w and SEAGULL-3k ROI-based IQA datasets for pretraining and fine-tuning \citep{chen2024seagull}. Opinion-unaware BIQA approaches such as multi-scale deep feature statistics and adversarial convolutional variational autoencoder IQA provide alternative routes for learning quality-sensitive representations from pristine images or deep statistics rather than MOS labels \citep{shukla2024adversarial_iqa,mdfs2024}. These works show that frozen or lightly adapted embeddings already contain rich quality-relevant information. 

\paragraph{Ranking-based training objectives and ordinal attributes.}
Several IQA models explicitly incorporate ranking losses to encourage order-consistent representations. RankIQA uses synthetically generated distortion pairs to train Siamese networks on relative quality judgements, then transfers the learned ranking ability to single-image CNN regressors, thereby shaping representations so that pairwise distances track perceptual rankings \citep{liu2017rankiqa}. Rank-N-Contrast generalises this idea to continuous regression tasks by defining a contrastive objective that pulls together embeddings of similar-label samples and pushes apart dissimilar-label samples proportionally to their label distances, achieving improved robustness and generalisation \citep{zha2023ranknc}. OrdinalCLIP and L2RCLIP, mentioned above, adapt CLIP to ordinal regression tasks such as age estimation and aesthetic assessment by learning rank prompts and cross-modal ordinal losses, providing CLIP-based exemplars of rank-aware training \citep{ordinalclip2022,l2rclip2023}. HiRQA introduces higher-order ranking losses and quality-alignment terms that supervise relational ordering across multiple distortion pairs and encourage feature-space distances to reflect quality differences even without opinion labels \citep{hirqa2025}. Beyond IQA, early work on relative attributes and ordinal labels explored how continuous visual attributes could be inferred and ranked, but these efforts were limited to smaller models and datasets \citep{parikh2011relative}. 

\paragraph{AI-generated image quality assessment.}
The rise of GANs and diffusion models has motivated IQA benchmarks and methods tailored to AI-generated images. AGIQA-3K introduces an open database of AI-generated images from diverse text-to-image and image-to-image models, with human scores for perceptual quality and text-image alignment, providing a fine-grained testbed for AGIQA models \citep{li2023agiqa3k}. PKU-AIGIQA-4K extends this line by establishing a large-scale perceptual quality assessment database for both text-to-image and image-to-image AIGIs, and proposes a partial-reference AIGIQA method for joint quality evaluation of prompts and images \citep{yuan2025pkuaigiqa4k}. CLIP-based AGIQA methods adapt prompt strategies and CLIP-based regressors to score both quality and alignment, leveraging CLIP's joint image-text space to detect subtle failures such as semantic mismatch or artifacts \citep{clip_agqa2024}. Opinion-unaware BIQA approaches like multi-scale deep feature statistics and adversarial CVAE-based IQA provide alternative routes for assessing AI-generated images when MOS labels are scarce, focusing on deep feature statistics or latent distribution properties correlated with distortion or artifact severity \citep{shukla2024adversarial_iqa,mdfs2024}. More recent works such as Grounding-IQA and SEAGULL, discussed above, use multimodal grounding and ROI-based reasoning to provide fine-grained, region-level quality judgements in generative contexts \citep{chen2024grounding,chen2024seagull}. In our experiments, AGIQA-3K is the testbed for AI-generated images: rank-axes recovered on the non-generative IQA datasets are evaluated on it, which allows us to study cross-regime axis transfer.

\paragraph{Representational similarity and distance alignment.}
Comparing dissimilarity structures via correlation has long been used to evaluate alignment between representations and behavioural or semantic spaces. The Mantel test correlates two distance matrices (e.g.\ geographic vs.\ genetic distances) under permutation-based null hypotheses \citep{mantel1967mantel}. Representational Similarity Analysis (RSA) computes representational dissimilarity matrices from neural or model activations and compares them to RDMs derived from behavioural or semantic labels, linking embedding geometry to perception or semantics \citep{kriegeskorte2008rsa}. In high-dimensional visual embeddings, however, raw Euclidean distance can be dominated by semantic content variation, and Mantel or RSA-style correlations computed directly on full-space distances can then conflate content and quality (Section~\ref{sec:res_structure}). Our RAIS metric can be viewed as a constrained RSA: we first recover a one-dimensional quality rank-axis using the rankability framework and then compute Spearman correlation between projected distances along that axis and MOS/DMOS gaps, thereby isolating the quality-relevant component of the embedding. Recent BIQA models with explicit distance-consistency or covariance-pooling losses similarly emphasise the importance of aligning feature-space geometry with perceptual differences, but typically evaluate this via prediction metrics rather than a dedicated alignment score \citep{zhang2020blind,hu2024global_awareness_iqa}. Work such as A-FINE, which relaxes the assumption that FR reference images are perfect and models a more general perceptual quality geometry, provides further evidence that the structure of representation space matters beyond scalar correlation alone \citep{chen2025afine}.

\paragraph{Cross-dataset generalisation and universal quality axes.}
Deep IQA models are often evaluated on their ability to generalise across datasets with different distortion regimes and label scales. WaDIQaM and related BIQA models report performance across LIVE, TID2013, KADID-10k, KonIQ-10k, and SPAQ, highlighting the difficulty of transferring from synthetic to authentic distortions and from laboratory settings to in-the-wild images \citep{bosse2018deep_iqa}. DBCNN explicitly addresses cross-regime generalisation by training separate streams for synthetic and authentic distortions and evaluating robustness across multiple datasets \citep{zhang2020blind}. MetaIQA uses meta-learning to improve NR-IQA cross-dataset generalisation and is widely used as a strong baseline for cross-dataset evaluation on KonIQ-10k, SPAQ, and other benchmarks \citep{zhu2020metaiqa}. Survey papers on deep IQA conclude that cross-dataset generalisation remains a major challenge, particularly when distortion compositions and MOS scales differ \citep{liu2023dl_iqa_survey}. Sonthalia et al.\ show that rank-axes for attributes like age and aesthetics can transfer across datasets \citep{sonthalia2025rankability}, and our work adopts a similar lens for image quality: we fit a quality rank-axis on one IQA dataset and measure its transfer to other datasets, providing a representational perspective on cross-dataset generalisation that complements standard SRCC/PLCC metrics.

\bibliographystyle{aaai2027}
\bibliography{references,references_additions}

@inproceedings{sonthalia2025rankability,
 author = {Sonthalia, Ankit and Uselis, Arnas and Oh, Seong Joon},
 booktitle = {Advances in Neural Information Processing Systems},
 pages = {66169--66203},
 title = {On the rankability of visual embeddings},
 year = {2025}
}

@ARTICLE{sheikh2006live,
  author={Sheikh, H.R. and Sabir, M.F. and Bovik, A.C.},
  journal={IEEE Transactions on Image Processing}, 
  title={A Statistical Evaluation of Recent Full Reference Image Quality Assessment Algorithms}, 
  year={2006},
  volume={15},
  number={11},
  pages={3440-3451},
 }

@INPROCEEDINGS{ponomarenko2013tid2013,
  author={Ponomarenko, Nikolay and Ieremeiev, Oleg and Lukin, Vladimir and Egiazarian, Karen and Jin, Lina and Astola, Jaakko and Vozel, Benoit and Chehdi, Kacem and Carli, Marco and Battisti, Federica and Kuo, C.-C. Jay},
  booktitle={European Workshop on Visual Information Processing}, 
  title={{Color image database TID2013: Peculiarities and preliminary results}}, 
  year={2013},
  volume={},
  number={},
  pages={106-111},
 }

@INPROCEEDINGS{lin2019kadid10k,
  author={Lin, Hanhe and Hosu, Vlad and Saupe, Dietmar},
  booktitle={International Conference on Quality of Multimedia Experience}, 
  title={{KADID-10k: A large-scale artificially distorted IQA database}}, 
  year={2019},
  volume={},
  number={},
  pages={1-3},
 }

@ARTICLE{hosu2020koniq10k,
  author={Hosu, Vlad and Lin, Hanhe and Sziranyi, Tamas and Saupe, Dietmar},
  journal={IEEE Transactions on Image Processing}, 
  title={{KonIQ-10k: An} Ecologically Valid Database for Deep Learning of Blind Image Quality Assessment}, 
  year={2020},
  volume={29},
  number={},
  pages={4041-4056},
 }

@INPROCEEDINGS{fang2020spaq,
  author={Fang, Yuming and Zhu, Hanwei and Zeng, Yan and Ma, Kede and Wang, Zhou},
  booktitle={Conference on Computer Vision and Pattern Recognition}, 
  title={Perceptual Quality Assessment of Smartphone Photography}, 
  year={2020},
  volume={},
  number={},
  pages={3674-3683},
}

@INPROCEEDINGS{murray2012ava,
  author={Murray, Naila and Marchesotti, Luca and Perronnin, Florent},
  booktitle={Conference on Computer Vision and Pattern Recognition}, 
  title={AVA: A large-scale database for aesthetic visual analysis}, 
  year={2012},
  volume={},
  number={},
  pages={2408-2415},
}

@ARTICLE{wang2004ssim,
  author={Zhou Wang and Bovik, A.C. and Sheikh, H.R. and Simoncelli, E.P.},
  journal={IEEE Transactions on Image Processing}, 
  title={{Image quality assessment: F}rom error visibility to structural similarity}, 
  year={2004},
  volume={13},
  number={4},
  pages={600-612}
  }

@INPROCEEDINGS{wang2003msssim,
  author={Wang, Z. and Simoncelli, E.P. and Bovik, A.C.},
  booktitle={Asilomar Conference on Signals, Systems \& Computers, 2003}, 
  title={Multiscale structural similarity for image quality assessment}, 
  year={2003},
  volume={2},
  number={},
  pages={1398-1402 Vol.2},
 }

@ARTICLE{soundararajan2011rred,
  author={Soundararajan, Rajiv and Bovik, Alan C.},
  journal={IEEE Transactions on Image Processing}, 
  title={{RRED indices: R}educed Reference Entropic Differencing for Image Quality Assessment}, 
  year={2012},
  volume={21},
  number={2},
  pages={517-526}
  }

@ARTICLE{mittal2012brisque,
  author={Mittal, Anish and Moorthy, Anush Krishna and Bovik, Alan Conrad},
  journal={IEEE Transactions on Image Processing}, 
  title={No-Reference Image Quality Assessment in the Spatial Domain}, 
  year={2012},
  volume={21},
  number={12}
  }

@ARTICLE{talebi2018nima,
  author={Talebi, Hossein and Milanfar, Peyman},
  journal={IEEE Transactions on Image Processing}, 
  title={{NIMA: N}eural Image Assessment}, 
  year={2018},
  volume={27},
  number={8},
  pages={3998-4011},
}

@ARTICLE{mittal2013niqe,
  author={Mittal, Anish and Soundararajan, Rajiv and Bovik, Alan C.},
  journal={IEEE Signal Processing Letters}, 
  title={{Making a ``completely blind'' image quality analyzer}}, 
  year={2013},
  volume={20},
  number={3},
  pages={209-212}
  }

@INPROCEEDINGS{ke2021musiq,
  author={Ke, Junjie and Wang, Qifei and Wang, Yilin and Milanfar, Peyman and Yang, Feng},
  booktitle={IEEE/CVF International Conference on Computer Vision}, 
  title={{MUSIQ: M}ulti-scale Image Quality Transformer}, 
  year={2021},
  volume={},
  number={},
  pages={5128-5137}
  }

@INPROCEEDINGS{yang2022maniqa,
  author={Yang, Sidi and Wu, Tianhe and Shi, Shuwei and Lao, Shanshan and Gong, Yuan and Cao, Mingdeng and Wang, Jiahao and Yang, Yujiu},
  booktitle={IEEE/CVF Conference on Computer Vision and Pattern Recognition Workshops}, 
  title={{MANIQA: M}ulti-dimension Attention Network for No-Reference Image Quality Assessment}, 
  year={2022},
  volume={},
  number={},
  pages={1190-1199}
  }

@ARTICLE{bosse2018deep_iqa,
  author={Bosse, Sebastian and Maniry, Dominique and M{\"u}ller, Klaus-Robert and Wiegand, Thomas and Samek, Wojciech},
  journal={IEEE Transactions on Image Processing}, 
  title={Deep Neural Networks for No-Reference and Full-Reference Image Quality Assessment}, 
  year={2018},
  volume={27},
  number={1},
  pages={206-219}
  }

@ARTICLE{zhang2020blind,
  author={Zhang, Weixia and Ma, Kede and Yan, Jia and Deng, Dexiang and Wang, Zhou},
  journal={IEEE Transactions on Circuits and Systems for Video Technology}, 
  title={Blind Image Quality Assessment Using a Deep Bilinear Convolutional Neural Network}, 
  year={2020},
  volume={30},
  number={1},
  pages={36-47}
  }

@INPROCEEDINGS{kim2017deepqa,
  author={Kim, Jongyoo and Lee, Sanghoon},
  booktitle={IEEE Conference on Computer Vision and Pattern Recognition}, 
  title={Deep Learning of Human Visual Sensitivity in Image Quality Assessment Framework}, 
  year={2017},
  volume={},
  number={},
  pages={1969-1977},
}

@ARTICLE{saad2012bliinds,
  author={Saad, Michele A. and Bovik, Alan C. and Charrier, Christophe},
  journal={IEEE Transactions on Image Processing}, 
  title={Blind Image Quality Assessment: A Natural Scene Statistics Approach in the {DCT} Domain}, 
  year={2012},
  volume={21},
  number={8},
  pages={3339-3352},
 }

@Article{varga2021globalstat_iqa,
AUTHOR = {Varga, Domonkos},
TITLE = {No-Reference Image Quality Assessment with Global Statistical Features},
JOURNAL = {Journal of Imaging},
VOLUME = {7},
YEAR = {2021},
NUMBER = {2},
ARTICLE-NUMBER = {29}
}

@article{hu2024global_awareness_iqa,
  title={No-reference image quality assessment based on global awareness},
  author={Hu, Zhigang and Yang, Gege and Du, Zhe and Huang, Xiaodong and Zhang, Pujing and Liu, Dechun},
  journal={Plos one},
  volume={19},
  number={10},
  pages={e0310206},
  year={2024}
}

@INPROCEEDINGS{zhu2020metaiqa,
  author={Zhu, Hancheng and Li, Leida and Wu, Jinjian and Dong, Weisheng and Shi, Guangming},
  booktitle={IEEE/CVF Conference on Computer Vision and Pattern Recognition}, 
  title={{MetaIQA: D}eep Meta-Learning for No-Reference Image Quality Assessment}, 
  year={2020},
  volume={},
  number={},
  pages={14131-14140}
  }

@inproceedings{wang2023exploring,
  title={Exploring {CLIP} for assessing the look and feel of images},
  author={Wang, Jianyi and Chan, Kelvin CK and Loy, Chen Change},
  booktitle={AAAI Conference on Artificial Intelligence},
  volume={37},
  number={2},
  pages={2555--2563},
  year={2023}
}

@INPROCEEDINGS{miyata2023antonymiqa,
  author={Miyata, Takamichi},
  booktitle={International Conference on Consumer Electronics - Berlin}, 
  title={Interpretable Image Quality Assessment via {CLIP} with Multiple Antonym-Prompt Pairs}, 
  year={2023},
  volume={},
  number={},
  pages={39-40}
  }

@InProceedings{shi2024dsmix,
author="Shi, Jinsong
and Gao, Pan
and Peng, Xiaojiang
and Qin, Jie",
title="DSMix: Distortion-Induced Sensitivity Map Based Pre-training for No-Reference Image Quality Assessment",
booktitle="European Conference on Computer Vision",
year="2024",
pages="1--17"
}

@article{agnolucci2024qualiclip,
  title={Quality-aware image-text alignment for opinion-unaware image quality assessment},
  author={Agnolucci, Lorenzo and Galteri, Leonardo and Bertini, Marco},
  journal={arXiv preprint arXiv:2403.11176},
  year={2024}
}

@InProceedings{kwon2024attiqa,
author="Kwon, Daekyu
and Kim, Dongyoung
and Ki, Sehwan
and Jo, Younghyun
and Lee, Hyong-Euk
and Kim, Seon Joo",
title="{ATTIQA}: Generalizable Image Quality Feature Extractor Using Attribute-Aware Pretraining",
booktitle="Asian Conference on Computer Vision",
year="2024"
}

@inproceedings{liao2026maclip,
  title={Beyond cosine similarity: Magnitude-aware {CLIP} for no-reference image quality assessment},
  author={Liao, Zhicheng and Wu, Dongxu and Shi, Zhenshan and Mai, Sijie and Zhu, Hanwei and Zhu, Lingyu and Jiang, Yuncheng and Chen, Baoliang},
  booktitle={AAAI Conference on Artificial Intelligence},
  volume={40},
  number={9},
  pages={6934--6942},
  year={2026}
}

@INPROCEEDINGS{liu2017rankiqa,
  author={Liu, Xialei and Van De Weijer, Joost and Bagdanov, Andrew D.},
  booktitle={IEEE International Conference on Computer Vision}, 
  title={{RankIQA}: Learning from Rankings for No-Reference Image Quality Assessment}, 
  year={2017},
  volume={},
  number={},
  pages={1040-1049}
  }

@inproceedings{zha2023ranknc,
 author = {Zha, Kaiwen and Cao, Peng and Son, Jeany and Yang, Yuzhe and Katabi, Dina},
 booktitle = {Advances in Neural Information Processing Systems},
 pages = {17882--17903},
 title = {Rank-N-Contrast: Learning Continuous Representations for Regression},
 volume = {36},
 year = {2023}
}

@article{mantel1967mantel,
  title={The detection of disease clustering and a generalized regression approach},
  author={Mantel, Nathan},
  journal={Cancer research},
  volume={27},
  number={2\_Part\_1},
  pages={209--220},
  year={1967},
  publisher={The American Association for Cancer Research}
}

@article{kriegeskorte2008rsa,
  title={Representational similarity analysis-connecting the branches of systems neuroscience},
  author={Kriegeskorte, Nikolaus and Mur, Marieke and Bandettini, Peter A},
  journal={Frontiers in systems neuroscience},
  volume={2},
  pages={249},
  year={2008},
  publisher={Frontiers}
}

@ARTICLE{li2023agiqa3k,
  author={Li, Chunyi and Zhang, Zicheng and Wu, Haoning and Sun, Wei and Min, Xiongkuo and Liu, Xiaohong and Zhai, Guangtao and Lin, Weisi},
  journal={IEEE Transactions on Circuits and Systems for Video Technology}, 
  title={{AGIQA-3K: A}n Open Database for AI-Generated Image Quality Assessment}, 
  year={2024},
  volume={34},
  number={8},
  pages={6833-6846}
  }

@article{liu2023dl_iqa_survey,
  title={Deep learning based image quality assessment: A survey},
  author={Yang, Jie and Lyu, Mengjin and Qi, Zhiquan and Shi, Yong},
  journal={Procedia Computer Science},
  volume={221},
  pages={1000--1005},
  year={2023},
  publisher={Elsevier}
}

@inproceedings{ordinalclip2022,
 author = {Li, Wanhua and Huang, Xiaoke and Zhu, Zheng and Tang, Yansong and Li, Xiu and Zhou, Jie and Lu, Jiwen},
 booktitle = {Advances in Neural Information Processing Systems},
 pages = {35313--35325},
 title = {OrdinalCLIP: Learning Rank Prompts for Language-Guided Ordinal Regression},
 volume = {35},
 year = {2022}
}

@inproceedings{chen2024grounding,
 author = {Chen, Zheng and Zhang, Xun and Li, Wenbo and Pei, Renjing and Song, Fenglong and Min, Xiongkuo and Liu, Xiaohong and Yuan, Xin and Guo, Yong and Zhang, Yulun},
 booktitle = {International Conference on Learning Representations},
 pages = {39839--39851},
 title = {Grounding-IQA: Grounding Multimodal Language Model for Image Quality Assessment},
 volume = {2026},
 year = {2026}
}

@article{chen2024seagull,
  title={{SEAGULL: N}o-reference image quality assessment for regions of interest via vision-language instruction tuning},
  author={Chen, Zewen and Wang, Juan and Wang, Wen and Xu, Sunhan and Xiong, Hang and Zeng, Yun and Guo, Jian and Wang, Shuxun and Yuan, Chunfeng and Li, Bing and others},
  journal={arXiv preprint arXiv:2411.10161},
  year={2024}
}

@INPROCEEDINGS{yuan2025pkuaigiqa4k,
  author={Yuan, Jiquan and Li, Jihe and Yang, Fanyi and Cao, Xinyan and Che, Jinming and Lin, Jinlong and Cao, Xixin},
  booktitle={IEEE/CVF International Conference on Computer Vision Workshops}, 
  title={{PKU-AIGIQA-4K: A} Perceptual Quality Assessment Database for Both Text-to-Image and Image-to-Image AI-Generated Images}, 
  year={2025},
  volume={},
  number={},
  pages={3362-3371}
  }

@INPROCEEDINGS{shukla2024adversarial_iqa,
  author={Shukla, Ankit and Upadhyay, Avinash and Bhugra, Swati and Sharma, Manoj},
  booktitle={IEEE/CVF Winter Conference on Applications of Computer Vision}, 
  title={Opinion Unaware Image Quality Assessment via Adversarial Convolutional Variational Autoencoder}, 
  year={2024},
  volume={},
  number={},
  pages={2142-2152}
  }

@InProceedings{clip_agqa2024,
author="Tang, Zhenchen
and Wang, Zichuan
and Peng, Bo
and Dong, Jing",
title="CLIP-AGIQA: Boosting the Performance of AI-Generated Image Quality Assessment with CLIP",
booktitle="International Conference on Pattern Recognition",
year="2025",
pages="48--61"
}

@article{hirqa2025,
  title={{HiRQA: H}ierarchical ranking and quality alignment for opinion-unaware image quality assessment},
  author={Ramesh, Vaishnav and Wang, Haining and Islam, Md Jahidul},
  journal={Machine Vision and Applications},
  volume={37},
  number={5},
  pages={110},
  year={2026},
  publisher={Springer}
}

@article{jiang2023multimodal_dense,
  title={A multimodal dense convolution network for blind image quality assessment},
  author={Chockalingam, Nandhini and Murugan, Brindha},
  journal={Frontiers of Information Technology \& Electronic Engineering},
  volume={24},
  number={11},
  pages={1601--1615},
  year={2023},
  publisher={Springer}
}

@inproceedings{l2rclip2023,
 author = {Wang, Rui and Li, Peipei and Huang, Huaibo and Cao, Chunshui and He, Ran and He, Zhaofeng},
 booktitle = {Advances in Neural Information Processing Systems},
 pages = {76908--76922},
 title = {Learning-to-Rank Meets Language: Boosting Language-Driven Ordering Alignment for Ordinal Classification},
 volume = {36},
 year = {2023}
}

@ARTICLE{mdfs2024,
  author={Ni, Zhangkai and Liu, Yue and Ding, Keyan and Yang, Wenhan and Wang, Hanli and Wang, Shiqi},
  journal={IEEE Transactions on Multimedia}, 
  title={Opinion-Unaware Blind Image Quality Assessment Using Multi-Scale Deep Feature Statistics}, 
  year={2024},
  volume={26},
  number={},
  pages={10211-10224}
  }

@INPROCEEDINGS{parikh2011relative,
  author={Parikh, Devi and Grauman, Kristen},
  booktitle={2011 International Conference on Computer Vision}, 
  title={Relative attributes}, 
  year={2011},
  volume={},
  number={},
  pages={503-510},
  doi={10.1109/ICCV.2011.6126281}}

@ARTICLE{song2022authentic_biqa,
  author={Song, Tianshu and Li, Leida and Chen, Pengfei and Liu, Hantao and Qian, Jiansheng},
  journal={IEEE Transactions on Circuits and Systems for Video Technology}, 
  title={Blind Image Quality Assessment for Authentic Distortions by Intermediary Enhancement and Iterative Training}, 
  year={2022},
  volume={32},
  number={11},
  pages={7592-7604},
}

@INPROCEEDINGS{chen2025afine,
  author={Chen, Du and Wu, Tianhe and Ma, Kede and Zhang, Lei},
  booktitle={2025 IEEE/CVF Conference on Computer Vision and Pattern Recognition (CVPR)}, 
  title={Toward Generalized Image Quality Assessment: Relaxing the Perfect Reference Quality Assumption}, 
  year={2025},
  volume={},
  number={},
  pages={12742-12752},
}

@InProceedings{pipal,
author="Jinjin, Gu
and Haoming, Cai
and Haoyu, Chen
and Xiaoxing, Ye
and Ren, Jimmy S.
and Chao, Dong",
title={{PIPAL: A} Large-Scale Image Quality Assessment Dataset for Perceptual Image Restoration},
booktitle="European Conference on Computer Vision",
year="2020",
pages="633--651",
}

@article{livec,
  author={Ghadiyaram, Deepti and Bovik, Alan C.},
  journal={IEEE Transactions on Image Processing}, 
  title={Massive Online Crowdsourced Study of Subjective and Objective Picture Quality}, 
  year={2016},
  volume={25},
  number={1},
  pages={372-387},
}

@inproceedings{arniqa,
  author={Agnolucci, Lorenzo and Galteri, Leonardo and Bertini, Marco and Del Bimbo, Alberto},
  booktitle={IEEE Winter Conference on Applications of Computer Vision (WACV)}, 
  title={ARNIQA: Learning Distortion Manifold for Image Quality Assessment}, 
  year={2024},
  volume={},
  number={},
  pages={188-197}
  }

@inproceedings{liqe,
  author={Zhang, Weixia and Zhai, Guangtao and Wei, Ying and Yang, Xiaokang and Ma, Kede},
  booktitle={ IEEE/CVF Conference on Computer Vision and Pattern Recognition (CVPR)}, 
  title={Blind Image Quality Assessment via Vision-Language Correspondence: A Multitask Learning Perspective}, 
  year={2023},
  volume={},
  number={},
  pages={14071-14081},
  }

@inproceedings{fgresq,
  title={Fine-grained image quality assessment for perceptual image restoration},
  author={Sheng, Xiangfei and Pan, Xiaofeng and Yang, Zhichao and Chen, Pengfei and Li, Leida},
  booktitle={Proceedings of the AAAI Conference on Artificial Intelligence},
  volume={40},
  number={11},
  pages={8914--8922},
  year={2026}
}

@inproceedings{qalign,
title={Q-Align: Teaching {LMM}s for Visual Scoring via Discrete Text-Defined Levels},
author={Wu, Haoning and others},
booktitle={International Conference on Machine Learning},
year={2024}
}

@misc{qrealign,
  title        = {Q-ReAlign: Lightweight Human-Aligned Multimodal Judges Built on Modern Vision-Language Models},
  author  = {Q-Future Team},
  howpublished = {\url{https://github.com/Q-Future/Q-ReAlign}},
  year         = {2026}
}

@inproceedings{qinsight,
 author = {Li, Weiqi and Zhang, Xuanyu and Zhao, Shijie and ZHANG, Yabin and Li, Junlin and zhang, Li and Zhang, Jian},
 booktitle = {Advances in Neural Information Processing Systems},
 pages = {36802--36827},
 title = {Q-Insight: Understanding Image Quality via Visual Reinforcement Learning},
 year = {2025}
}

@inproceedings{visualqualityr1,
 author = {Wu, Tianhe and Zou, Jian and Liang, Jie and Zhang, Lei and Ma, Kede},
 booktitle = {Advances in Neural Information Processing Systems},
 doi = {10.52202/085713-2947},
 pages = {88167--88190},
 title = {VisualQuality-R1: Reasoning-Induced Image Quality Assessment via Reinforcement Learning to Rank},
 volume = {38},
 year = {2025}
}

@article{ridge,
  title={Ridge regression: Biased estimation for nonorthogonal problems},
  author={Hoerl, Arthur E and Kennard, Robert W},
  journal={Technometrics},
  volume={12},
  number={1},
  pages={55--67},
  year={1970},
}

@inproceedings{radford2021clip,
  title={Learning transferable visual models from natural language supervision},
  author={Radford, Alec and Kim, Jong Wook and Hallacy, Chris and Ramesh, Aditya and Goh, Gabriel and Agarwal, Sandhini and Sastry, Girish and Askell, Amanda and Mishkin, Pamela and Clark, Jack and others},
  booktitle={International Conference on Machine Learning },
  pages={8748--8763},
  year={2021}
}

@article{ oquab2024dinov2,
title={{DINO}v2: Learning Robust Visual Features without Supervision},
author={Maxime Oquab and Timoth{\'e}e Darcet and Th{\'e}o Moutakanni and Huy V. Vo and Marc Szafraniec and Vasil Khalidov and Pierre Fernandez and Daniel HAZIZA and Francisco Massa and Alaaeldin El-Nouby and Mido Assran and Nicolas Ballas and Wojciech Galuba and Russell Howes and Po-Yao Huang and Shang-Wen Li and Ishan Misra and Michael Rabbat and Vasu Sharma and Gabriel Synnaeve and Hu Xu and Herve Jegou and Julien Mairal and Patrick Labatut and Armand Joulin and Piotr Bojanowski},
journal={Transactions on Machine Learning Research},
year={2024}
}

@inproceedings{zhang2018lpips,
  title={The unreasonable effectiveness of deep features as a perceptual metric},
  author={Zhang, Richard and Isola, Phillip and Efros, Alexei A and Shechtman, Eli and Wang, Oliver},
  booktitle={IEEE Conference on computer vision and pattern recognition},
  pages={586--595},
  year={2018},
  organization={IEEE}
}

@article{ding2022dists,
  author={Ding, Keyan and Ma, Kede and Wang, Shiqi and Simoncelli, Eero P.},
  journal={IEEE Transactions on Pattern Analysis and Machine Intelligence}, 
  title={Image Quality Assessment: {U}nifying Structure and Texture Similarity}, 
  year={2022},
  volume={44},
  number={5},
  pages={2567-2581},
 }

@article{zhu2023deepdc,
  author={Zhu, Hanwei and Chen, Baoliang and Zhu, Lingyu and Wang, Shiqi and Lin, Weisi},
  journal={IEEE Transactions on Image Processing}, 
  title={{DeepDC: D}eep Distance Correlation as a Perceptual Image Quality Evaluator}, 
  year={2025},
  volume={34},
  number={},
  pages={7859-7873}
  }

\end{document}